\pdfoutput=1
\documentclass[table]{stellaredge}

\usepackage{times}
\usepackage[utf8]{inputenc}
\usepackage{amsmath,amssymb,amsfonts}
\usepackage{pifont}
\usepackage{xspace}
\usepackage{needspace}
\usepackage{longtable}
\usepackage{fontawesome5}
\usepackage{makecell}
\usepackage{array}
\usepackage{colortbl}
\usepackage{enumitem}
\usepackage{xurl}

\makeatletter
\appto\appendix{%
  \phantomsection
  \addcontentsline{toc}{section}{Appendix}%
  \addtocontents{toc}{\protect\let\protect\l@section\protect\l@subsection}%
}
\makeatother

\crefname{figure}{Fig.}{Figs.}\Crefname{figure}{Fig.}{Figs.}
\crefname{table}{Tab.}{Tabs.}\Crefname{table}{Tab.}{Tabs.}
\crefname{section}{Sec.}{Secs.}\Crefname{section}{Sec.}{Secs.}
\crefname{appendix}{App.}{Apps.}\Crefname{appendix}{App.}{Apps.}
\crefname{equation}{Eq.}{Eqs.}\Crefname{equation}{Eq.}{Eqs.}

\definecolor{TealDark}{HTML}{14427A}
\definecolor{TealPrimary}{HTML}{1D5BA6}
\definecolor{TealSoft}{HTML}{EEF5FC}
\definecolor{SlateInk}{HTML}{1E293B}
\definecolor{SlateMuted}{HTML}{475569}
\definecolor{BlueAccent}{HTML}{2A73CC}
\definecolor{RoseAccent}{HTML}{C2412D}
\definecolor{AmberAccent}{HTML}{B45309}
\definecolor{RowAlt}{HTML}{F8FAFC}
\definecolor{RowOurs}{HTML}{EBF3FC}
\definecolor{RuleGray}{HTML}{CBD5E1}

\hypersetup{
  pdftitle={Auriga-Atom: Hierarchical Composition of Deliberative Planners and Action Models for Bimanual Manipulation},
  pdfauthor={StellarEdge AI Technical Team}
}

\providecommand{\best}[1]{\textbf{#1}}
\providecommand{\second}[1]{\underline{#1}}
\providecommand{\code}[1]{\texttt{\small #1}}
\providecommand{\tname}[1]{\texttt{\small\detokenize{#1}}}
\providecommand{\tbd}{\textcolor{RoseAccent}{TBD}}
\providecommand{\cmark}{\textcolor{TealPrimary}{\textbf{\checkmark}}}
\providecommand{\pmark}{\textcolor{AmberAccent}{\textbf{$\triangle$}}}
\providecommand{\xmark}{\textcolor{SlateMuted}{--}}
\providecommand{\method}{Auriga\xspace}
\providecommand{\atom}{Auriga-Atom\xspace}
\providecommand{\atomfull}{Auriga-Atom\xspace}
\providecommand{\PolicyS}{\pi_{\phi}}
\providecommand{\Adm}{\mathcal{A}}
\providecommand{\Handover}{\mathcal{D}}
\providecommand{\RefOp}{\mathcal{R}}
\providecommand{\xstar}{x^{\star}}
\newsavebox{\fitbox}
\providecommand{\fitwidth}[1]{\sbox{\fitbox}{#1}\ifdim\wd\fitbox>\textwidth\resizebox{\textwidth}{!}{\usebox{\fitbox}}\else\usebox{\fitbox}\fi}


\title{%
  \raisebox{-0.20\height}{\includegraphics[height=1.6em]{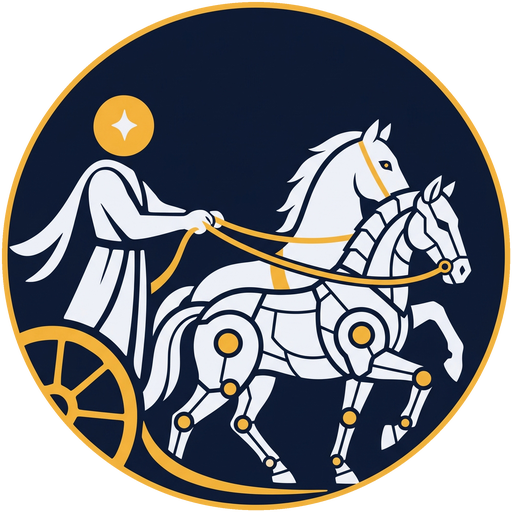}}\hspace{0.32em}%
  Auriga-Atom: Hierarchical Composition of Deliberative Planners and Action Models for Bimanual Manipulation}

\company{StellarEdge AI Technical Team}
\date{\today}
\metadata{%
  \href{https://auriga.stelledge.com/atom/}{\faGlobe\ Home Page}%
  \quad\textbar\quad
  \href{https://github.com/lose4578/Auriga}{\faGithub\ Harness}%
  \quad\textbar\quad
  \href{https://github.com/StellarEdge-AI/Auriga-Atom}{\faGithub\ Model}%
  \quad\textbar\quad
  \href{https://auriga.stelledge.com/roboatomic/}{\faGlobe\ Benchmark}%
}

\abstract{%
Generalist bimanual manipulation faces a sharp trade-off between deliberative vision-language planners, which verify long-horizon plans and millimeter tolerances at high prefill cost, and reactive action models (spanning vision-language-action, world action, and visuomotor policies), which execute compliant contact fluently yet drift across tight clearances and sequential stages. We extend the \textbf{\method} harness into a four-layer hierarchical control architecture that composes frozen System~2 planners with frozen System~1 action models through three weight-decoupled interfaces: structured conditioning with epoch memory, runtime supervision with idle-arm clamping and calibrated confidence gating, and parameter-free boundary trajectory refinement. We instantiate this stack in simulation with \textbf{\atom}, a bimanual atomic action model paired with a closed-form \textbf{Trajectory Refiner} and a read-only confidence \textbf{Judge}, alongside \textbf{RoboAtomic}, a six-dimensional benchmark of 12 action models where \atom ranks first (45.97 vs.\ 38.95 for WALL-OSS). Across 16 active RoboDojo manipulation tasks (800 aligned episodes per system), \method + \atom achieves 52.3\% completion (418/800, Score 58.04) versus 49.5\% (396/800, Score 55.51) for System~2 alone while cutting total tokens by 14.1\% and uncached input tokens by 15.5\%, outperforming four unscored external action models under the same conditioning and supervision harness (47.3\%--49.1\%). Five operating presets over frozen weights span 22.5\% (0k tokens, $N{=}800$) to 52.3\% ($N{=}800$), and in an independent gate-disabled probe ($N{=}45$) substituting a stronger frozen planner lifts coupled completion from 53.3\% to 88.9\% (vs.\ 80.0\% for the upgraded planner alone) without retraining \atom.%
}

\begin{document}
\maketitle


\section{Introduction}
\label{sec:intro}

Generalist bimanual manipulation places four competing demands on a single controller: long-horizon task reasoning, millimeter-scale 3D placement, responsive contact feedback, and bounded inference compute.
We use \emph{action model} for any learned controller that maps multimodal observations and an instruction or goal to continuous robot actions, varying along two largely independent axes: the backbone family, spanning vision-language-action (VLA) models~\cite{black2024pi0,kim2024openvla,kim2025openvlaoft,black2025pi05,geminirobotics2025,nvidia2025groot,shi2025hirobot}, world action models (WAMs) that jointly predict future visual states and actions, and language-free visuomotor controllers; and the action-head parameterization, including flow matching, diffusion, and autoregressive decoding.
Across these families, reactive action models execute compliant local contact fluently, yet controlled profiling exposes a persistent physical ceiling: they struggle to stop near a target without closing the gripper, leave centimeter-scale placement errors on tight clearances, sweep the passive arm during single-arm commands, and compound errors across multi-stage chains (\cref{sec:benchmark}).
Deliberative vision-language harnesses~\cite{auriga2026report} exhibit the mirror-image profile.
By maintaining explicit plans, calibrated 3D measurements, and inverse-kinematics previews, a deliberative System~2 planner sequences complex goals and checks millimeter tolerances reliably, yet incurs a steep per-motion prefill token and latency bill and handles compliant or deformable contact poorly.

\begin{figure}[t]
  \centering
  \includegraphics[width=\textwidth]{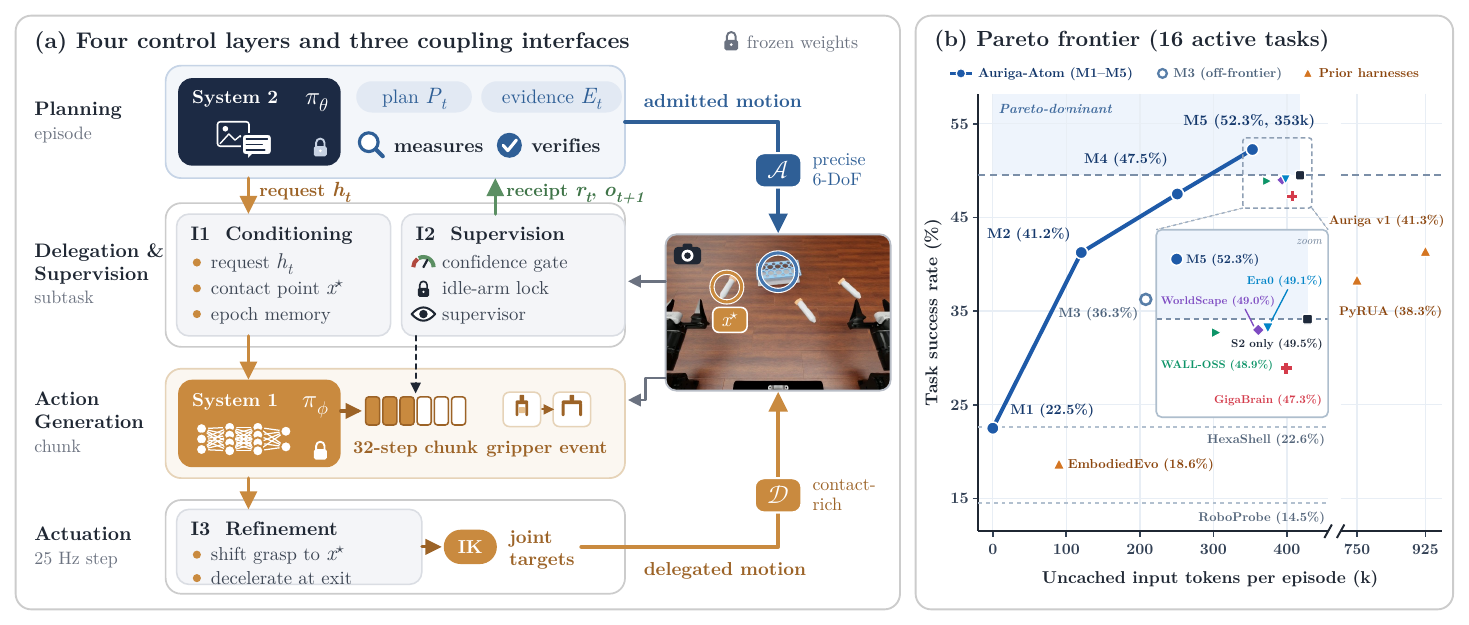}
  \caption{\textbf{Overview of the \method hierarchical architecture and closed-loop operating points.}
  (a)~Four control layers, each with its horizon, and three weight-decoupled interfaces (I1--I3) compose a frozen System~2 planner ($\pi_\theta$) with a frozen System~1 action model ($\pi_\phi$, instantiated by \atom).
  System~2 moves the arms itself through the geometric admission gateway $\Adm$ for precise 6-DoF motion, or it delegates a contact-rich subtask through the operator $\Handover$, shown on \tname{insert_tubes} with the measured 3D contact point $\xstar$.
  (b)~Closed-loop Pareto frontier on the 16 active RoboDojo tasks (800 episodes for M1, M3, M5, System~2 only, and four color-coded external action models; 80 Clean-API episodes for M2 and M4), alongside prior single-loop harnesses on the exact same 16 tasks (\method~v1, PyRUA-Lean, HexaShell, EmbodiedEvo, and RoboProbe~\cite{auriga2026report}).
  Selective atomic delegation (M5, preset \texttt{v6.3}) reaches 52.3\% completion ($+2.8$\,pp over System~2 only at 15.5\% fewer uncached tokens and 14.1\% fewer total tokens), strictly dominating pure planning, all four external action models, and prior single-loop harnesses.}
  \label{fig:teaser}
\end{figure}

Bridging these two regimes is not a matter of loosely attaching an action model to a planner: a grasp that satisfies its local instruction can still leave the downstream controller with an expensive recovery.
When a deliberative planner delegates subtasks to an unmanaged reactive action model without checking downstream pose compatibility, closed-loop completion drops by up to 8.7 percentage points across precision tasks (\cref{sec:exp-main}).
Across five audited failures on \tname{plug_in_charger}, a precision task outside the reported suite, the delegated action model completed its opening grasp on all five calls, yet left the charger misaligned with the downstream socket axis in four of five episodes, forcing System~2 into repeated regrasps until the step budget expired.
Abrupt speed drops when control returns mid-chunk, uncalibrated delegations that burn planner recovery turns, stale visual memory after planner-driven scene edits, and passive-arm drift during single-arm commands create further boundary losses.
Co-trained dual-system architectures such as $\pi_{0.5}$~\cite{black2025pi05}, Gemini Robotics~\cite{geminirobotics2025}, and GR00T~N1~\cite{nvidia2025groot} reduce some of these mismatches inside shared weights, yet couple planner and action-model checkpoints to a shared training cycle.
Language-subgoal hierarchies such as Hi~Robot~\cite{shi2025hirobot} preserve conceptual modularity but fine-tune the high-level VLM on synthetic interaction data and omit a 3D metric contact channel, a geometric inverse-kinematics bypass, and persistent episodic memory.

We extend the \textbf{\method} deliberative harness~\cite{auriga2026report} into a four-layer hierarchical control architecture that composes a frozen deliberative planner (System~2) with a frozen action model (System~1) through weight-decoupled interfaces (\cref{sec:harness}, \cref{fig:teaser}).
To avoid conflating runtime control ownership with prompt granularity, \method separates four runtime layers (\emph{Planning}, \emph{Delegation \& Supervision}, \emph{Action Generation}, and \emph{Actuation}) from the three instruction levels fed to an action model (global task~L3, subtask~L2, and per-arm atomic command~L1).
Three explicit interfaces bridge the frozen models: structured downward conditioning with epoch-managed visual memory (Interface~1), runtime supervision with chunk-prefix idle-arm clamping, sampled-keyframe visual checks, and optional calibrated confidence gating (Interface~2), and closed-form trajectory refinement at the actuator boundary (Interface~3).
We instantiate this architecture in simulation with \textbf{\atom}, a VLA action model pairing a vision-language backbone with a flow-matching action expert trained on bimanual atomic decompositions, alongside a parameter-free \textbf{Trajectory Refiner} and a read-only confidence \textbf{Judge}.
To ground routing and safety contracts in physical failure modes, we also introduce \textbf{RoboAtomic}, a six-dimensional physics-verified closed-loop benchmark spanning 12 generalist action models across VLA and WAM families.

Across standalone profiling, multi-preset closed-loop sweeps, and planner substitution probes, our simulation study yields three central findings:
\begin{itemize}[leftmargin=1.4em,itemsep=2pt,topsep=3pt]
  \item \textbf{Standalone atomic capability (\cref{sec:benchmark}).} Across 12 generalist action models on RoboAtomic (718 designed settings per model), \atom achieves the highest composite score (45.97 vs.\ 38.95 for runner-up WALL-OSS), leading D2--D6 outright, tying WALL-OSS for first on D1 (28.57), and retaining 95.8\% of its clean performance under 3D and 2D visual perturbations where global-view WAMs suffer a steep camera-jitter cliff.
  \item \textbf{Closed-loop efficiency and selective routing (\cref{sec:exp-main,sec:exp-pareto}).} On the 16 active RoboDojo tasks (800 aligned episodes per system), selective atomic delegation to \atom entrusts 12.8\% of physical steps to the action model and completes 418/800 episodes (52.3\%, Score 58.04, vs.\ 396/800, 49.5\%, and Score 55.51 for System~2 alone) while cutting total planner tokens by 14.1\% and uncached input tokens by 15.5\%, whereas four unscored external action models under the same conditioning and supervision harness reach 47.3\% to 49.1\%. Across five operating presets over frozen \atom weights, four non-dominated presets (M1, M2, M4, M5) form the observed upper Pareto envelope from 22.5\% at zero planner tokens ($N{=}800$) through 41.2\% at 120.3k and 47.5\% at 250.9k ($N{=}80$ paired diagnostic slice) to 52.3\% at 353.1k ($N{=}800$).
  \item \textbf{Weight-decoupled planner substitution (\cref{sec:exp-scaling}).} Because planner and action-model weights are never jointly trained, substituting a stronger frozen planner (\texttt{gpt-6.3-astra} for \texttt{gpt-6.2-sol}) in a 45-episode gate-disabled probe lifts coupled completion from 24/45 (53.3\%) to 40/45 (88.9\%), compared with 36/45 (80.0\%) for the upgraded planner alone, with zero retraining of \atom.
\end{itemize}

\paragraph{Organization.}
\Cref{sec:harness} defines the four-layer control hierarchy, three coupling interfaces, runtime supervision rules, and operating presets.
\Cref{sec:action_model} details \atom, and \cref{sec:coupling} instantiates the two runtime coupling mechanisms: boundary trajectory refinement (\cref{sec:refiner}) and read-only confidence supervision (\cref{sec:confidence}).
\Cref{sec:benchmark} evaluates 12 action models standalone on RoboAtomic, \cref{sec:exp} analyzes closed-loop composition and Pareto efficiency, and \cref{sec:related_work,sec:conclusion} situate our findings and discuss limitations.

\providecommand{\method}{Auriga\xspace}
\providecommand{\atom}{Auriga-Atom\xspace}
\providecommand{\atomfull}{Auriga-Atom\xspace}
\providecommand{\AtomSecRef}{\cref{sec:action_model}}
\providecommand{\AtomLevelsRef}{\cref{sec:atom-levels}}
\providecommand{\ConfRef}{\cref{sec:confidence}}
\providecommand{\HarnessHandoverRef}{\cref{sec:harness-handover}}
\providecommand{\EarlierHarness}{\cite{auriga2026report}}
\providecommand{\PolicyS}{\pi_{\phi}}
\providecommand{\Lthree}{L3}
\providecommand{\Ltwo}{L2}
\providecommand{\Lone}{L1}
\providecommand{\Lzero}{L0}
\providecommand{\Handover}{\mathcal{D}}
\providecommand{\Adm}{\mathcal{A}}
\providecommand{\RefOp}{\mathcal{R}}
\providecommand{\xstar}{x^{\star}}
\providecommand{\conf}{p}
\providecommand{\confmin}{\tau}
\providecommand{\HarnessFig}{fig/harness_s2s1.pdf}

\section{Architecture}
\label{sec:harness}

This section turns the \method harness into the four-layer architecture of \cref{fig:teaser}a, composing a frozen System~2 planner with a frozen System~1 action model across four runtime layers (\cref{sec:harness-handover}), three weight-decoupled coupling interfaces (\cref{sec:harness-interfaces}), and five operating presets (\cref{sec:harness-modes}); \cref{fig:harness} traces one delegation end to end.

\subsection{Preliminaries and Roles}
\label{sec:harness-overview}

\paragraph{Deliberative harness.}
Our architecture extends the single-loop \method harness~\EarlierHarness{}, in which System~2 authors every robot motion through the geometric admission gateway $\Adm$.
At each decision step $t$, the \emph{planner} (System~2), a persistent session of a frozen vision-language model $\pi_\theta$, selects a tool call $u_t \sim \pi_\theta(\cdot \mid g, P_t, E_t)$.
It conditions on the task specification $g$, its task plan $P_t$, and the evidence record $E_t$.
The plan $P_t$ tracks the remaining stages together with the confirmed and open premises of the task, and $E_t$ holds the earlier calls and their results.
Deliberative calls inspect camera views, measure 3D geometry, or preview paths while the simulation is paused.
Physical calls reach the robot through $\Adm$, which executes an admissible motion on the simulator state $s_t$, checks the declared tolerances, and returns a structured receipt $r_t$ with a fresh observation $o_{t+1}$:
\begin{equation}
  (s_{t+1}, r_t, o_{t+1}) = \Adm(s_t, u_t), \qquad E_{t+1} = E_t \cup \{(u_t, r_t, o_{t+1})\}.
  \label{eq:harness-physical}
\end{equation}
In the single-loop harness, System~2 writes and previews every physical motion.
We add a second pathway, the \emph{delegation} of a subtask to a frozen action model $\PolicyS$.
Its interface admits VLA, world action, and visuomotor backbones with flow-matching, diffusion, or autoregressive heads, and no weights are trained jointly.

\paragraph{Division of labor and amortized compute.}
Profiling in \cref{sec:benchmark,sec:exp} fixes control ownership: System~2 measures 3D coordinates, previews inverse kinematics, maintains plan $P_t$ and evidence $E_t$, and stops within millimeter tolerances, whereas reactive action models handle compliant contact and egocentric wrist-view approach smoothly while leaving centimeter-scale terminal drift.
\method therefore routes tight-clearance mating and critical 6-DoF alignment through $\Adm$, and delegates short, in-distribution contact-rich subtasks to $\PolicyS$.
Because System~2 spends zero tokens while $\PolicyS$ executes, planner cost scales with subtask count rather than motion count and maintains a more stable KV-cache prefix.

\subsection{Control Hierarchy}
\label{sec:harness-handover}

Running long-horizon reasoning, subtask supervision, and high-rate trajectory generation in one loop would force every control step to the cadence of the slowest module.
\method therefore separates four control layers, \emph{Planning}, \emph{Delegation \& Supervision}, \emph{Action Generation}, and \emph{Actuation} (\cref{fig:teaser}a; layer contract table in \cref{tab:arch_overview}, \cref{app:interfaces}).
These layers state \emph{where} a control decision is made.
They are distinct from the three instruction levels passed to $\PolicyS$ (\Lthree\ global task, \Ltwo\ subtask, and \Lone\ per-arm atomic command, \AtomLevelsRef), which state \emph{how fine-grained} an instruction is.

\paragraph{Planning.}
At the episode horizon, the frozen planner $\pi_\theta$ alone holds the task specification $g$, the plan $P_t$, and the evidence $E_t$.
It sequences the stages of the task, verifies each outcome from fresh images and receipts, and allocates step budgets.
It calls $\Adm$ directly whenever a subtask needs tight 6-DoF alignment or a failed delegation needs recovery.

\begin{figure}[t]
  \centering
  \includegraphics[width=\textwidth]{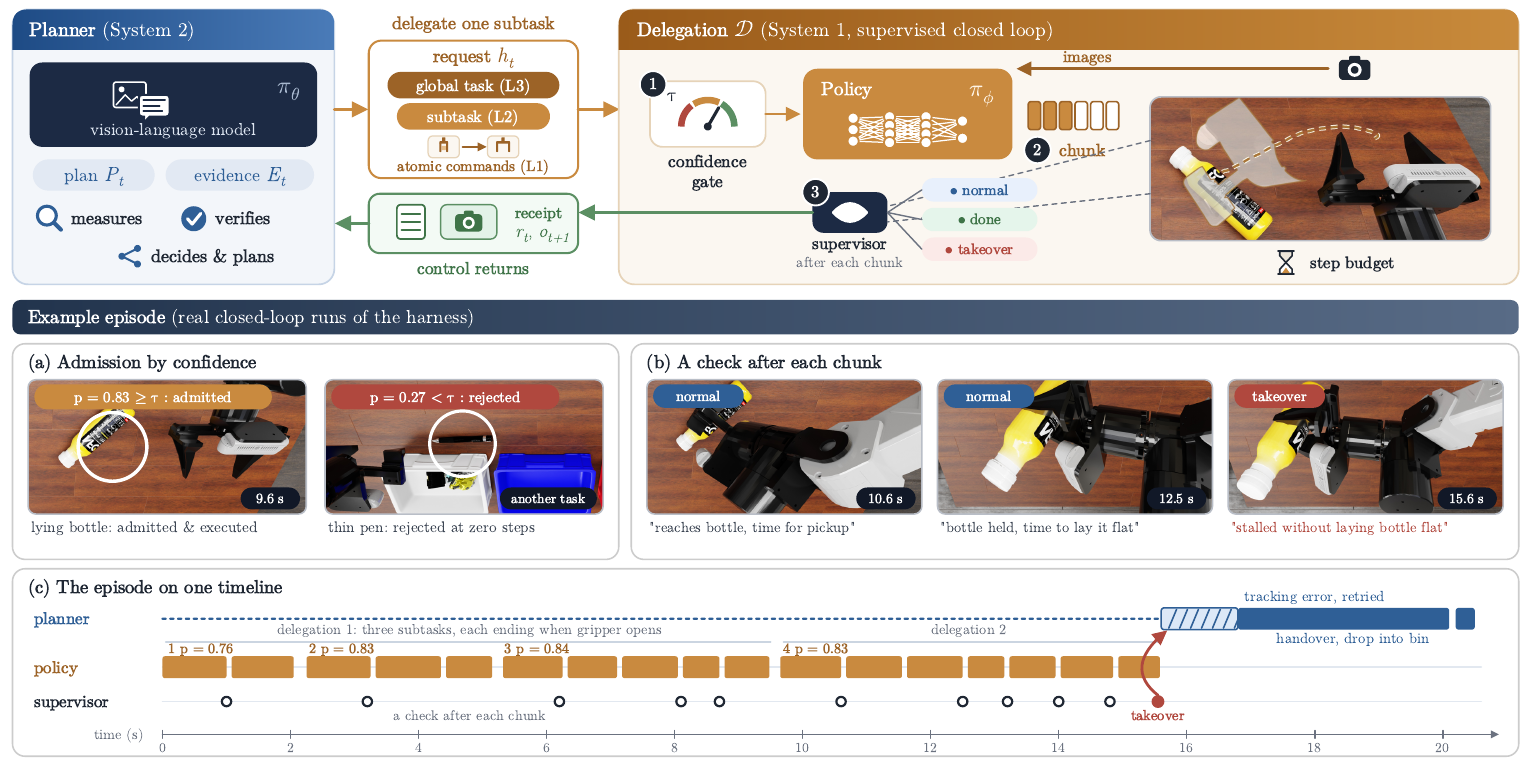}
  \caption{\textbf{One delegation through the Delegation \& Supervision layer of \cref{fig:teaser}a.}
  The planner (System~2) moves the arms itself through the geometric admission gateway $\Adm$, or it delegates a subtask to the action model (System~1) as a request $h_t$ carrying the global task (\Lthree), the subtask (\Ltwo), and atomic commands (\Lone) that each end on a gripper event.
  Inside the delegation operator $\Handover$, a confidence gate~(1) admits or rejects the request before motion, the action model executes action chunks~(2) from fresh images, and a stateless supervisor~(3) checks progress within a step budget (Interface~2).
  Control returns with a structured receipt $r_t$ and a fresh observation $o_{t+1}$, which the planner verifies before updating $P_t$.
  \emph{Bottom, closed-loop episodes:} (a)~requests admitted and rejected by their calibrated confidence $\conf$, (b)~representative checks of one delegation with excerpts of the supervisor's reasons, and (c)~a full episode in which three subtasks finish on gripper-open events, a stalled delegation triggers a \emph{takeover}, and the planner finishes the task.}
  \label{fig:harness}
\end{figure}

\paragraph{Delegation \& Supervision.}
To delegate, the planner issues a request $h_t$.
It combines the instruction tuple $(\mathrm{L3}_{\mathrm{opt}}, \mathrm{L2}, \mathrm{L1}_{\mathrm{seq}})$, a step budget, execution options, and an optional measured 3D contact point $\xstar \in \mathbb{R}^3$.
The instructions are written in the action model's own vocabulary (\AtomLevelsRef).
The global task (\Lthree) is the task description $g$, which places the subtask in context.
The subtask (\Ltwo), written by the planner, names the object and its destination by appearance.
The atomic commands (\Lone) form an ordered list in which each command states the motion of the arms it names and ends on a declared \emph{gripper event}, a closure or a release.
The harness runs $\PolicyS$ in closed loop inside the delegation operator $\Handover$, which mirrors \cref{eq:harness-physical}:
\begin{equation}
  (s_{t+1}, r_t, o_{t+1}) = \Handover(s_t, h_t), \qquad E_{t+1} = E_t \cup \{(h_t, r_t, o_{t+1})\}.
  \label{eq:harness-handover}
\end{equation}
Many native control steps separate $s_t$ from $s_{t+1}$.
System~2 nonetheless sees the whole delegation as a single tool call and spends no tokens while $\PolicyS$ acts.
How the delegation is admitted, checked, and ended is the task of Interface~2 (\cref{sec:harness-interfaces}), and \cref{fig:harness} follows one delegation through this layer.

\paragraph{Action Generation and Actuation.}
Inside $\Handover$, $\PolicyS$ executes the subtask either as one coarse instruction or as the ordered sequence of \Lone\ commands.
The next \Lone\ command starts when the declared gripper event of the current one has occurred, which is also the point at which training episodes are segmented.
At the 25\,Hz native rate, $\PolicyS$ predicts 32-step action chunks from the head and wrist views (\AtomSecRef), and a prefix of each chunk is executed before it replans.
The executed targets pass the boundary operators of Interfaces~2 and~3 before inverse kinematics.

\subsection{Coupling Interfaces and Supervision}
\label{sec:harness-interfaces}
\label{sec:harness-supervision}

Attaching a frozen action model to a frozen planner creates losses at their boundary (\cref{sec:intro}).
Visual memory becomes stale whenever System~2 edits the scene.
Delegations fail without reporting it, burn the planner's recovery turns, and let the passive arm drift during single-arm commands.
Language leaves the 3D contact point unspecified, and control returns with the arm still moving when a delegation ends in the middle of a chunk.
Three interfaces remove these losses without training the planner or the action model (\cref{fig:teaser}a, \cref{tab:interfaces_overview}).
Their contracts and runtime constants are collected in \cref{app:interfaces} (\cref{tab:app_hyperparams}).

\begin{table}[t]
  \centering
  \footnotesize
  \caption{\textbf{Weight-decoupled coupling interfaces of the \method architecture.}}
  \label{tab:interfaces_overview}
  \setlength{\tabcolsep}{4.0pt}
  \renewcommand{\arraystretch}{1.12}
  \fitwidth{%
\begin{tabular}{@{}lllll@{}}
    \toprule
    Interface & Boundary & Core signal / operator & Failure mode resolved & Weight coupling \\
    \midrule
    I1: Conditioning & $\Handover \leftrightarrow \PolicyS$ & $h_t$, epoch flush, $\xstar$, adapter & Stale memory, prompt mismatch & Frozen $\pi_\theta, \PolicyS$ \\
    I2: Supervision & $\Handover$--Actuation & Judge gate, arm lock, VLM, $r_t$ & Silent failures, arm drift & Post-hoc read-only Judge \\
    I3: Refinement & $\PolicyS \to \text{IK}$ & Refiner $\RefOp$ & 3D grasp offset, exit speed jump & Parameter-free \\
    \bottomrule
  \end{tabular}}
  \par\vspace{3pt}\noindent
  \parbox{\linewidth}{\footnotesize\textit{Note.} Planner $\pi_\theta$ and action model $\PolicyS$ weights are never jointly updated. Planner swaps and unscored action models need no retraining. Enabling the optional Judge for a new action model requires fitting its 8.15M readout on frozen rollouts (\cref{sec:confidence}).}
\end{table}

\paragraph{Interface~1: Structured conditioning.}
At each replanning step inside $\Handover$, Interface~1 supplies the prompt tuple, the head and wrist images, proprioception, the active-arm mask, the remaining budget, and the optional contact point $\xstar$ (\cref{sec:action_model}, \cref{app:if1}).
Delegated subtasks that follow one another can draw on keyframes recorded at the start of earlier motions.
A motion that System~2 executes through $\Adm$ in between makes these keyframes stale.
When memory invalidation is enabled, the harness therefore starts a new scene epoch after every such motion and discards the older keyframes.
A stateless adapter maps the request to the prompt format and replanning stride of each backend (\cref{app:prompt_adapter}), so external action models need no retraining.

\paragraph{Interface~2: Runtime supervision.}
A frozen action model inevitably fails at times, and it does not report its own failures.
A failed attempt does more than waste time.
It can displace or drop objects and leave the scene in a state unlike any the action model was trained on, and every control step it spends is lost to the planner's recovery.
Interface~2 therefore supervises System~1 at three points, before a delegation starts, while it runs, and across the delegations of an episode, while global authority stays with System~2 (\cref{fig:harness}, \cref{app:if2}).

When a read-only Judge (\ConfRef) supplies calibrated completion probabilities, Interface~2 screens the first chunk ($j = 0$) before any physical step (gate~1 in \cref{fig:harness}).
A clean delegation saves an expected $G$ planner tokens, and a failed one costs an expected $C$ in recovery.
Balancing the two gives the reference threshold
\begin{equation}
  \conf^\star = \frac{C}{G + C}.
  \label{eq:harness-breakeven}
\end{equation}
If the initial calibrated score satisfies $p_0 < \confmin_{\mathrm{admit}}$, with $\confmin_{\mathrm{admit}}$ set above $\conf^\star$, the request is rejected before the robot moves, and the score is returned to System~2.
The planner then decides how to proceed, for example by performing the subtask itself or by changing the arm or object pose before delegating again.
For every chunk $j$ of an admitted call, the calibrated confidence $p_j \in [0,1]$ sets the executed prefix:
\begin{equation}
  H_{\mathrm{cap}}(p_j) =
  \begin{cases}
    H_{\mathrm{short}} & \text{if } p_j < \confmin_{\mathrm{warn}} \text{ or a kinematic stress flag is active}, \\
    H_{\mathrm{long}}  & \text{if } p_j \ge \confmin_{\mathrm{warn}} \text{ and kinematics are nominal}.
  \end{cases}
  \label{eq:harness-twogear}
\end{equation}
While confidence stays high, the call may extend its budget once, always leaving the planner a reserve of control steps (\ConfRef).
External action models without a Judge skip the gate and keep the remaining supervision.
During single-arm commands, the harness also holds the idle arm at its pose in every executed chunk, because action models tend to sweep it (\cref{sec:benchmark}).

During execution, a stateless \emph{supervisor}~(3), a separate call of the vision-language model, checks progress either after every chunk or on an adaptive schedule driven by hazard signals (\cref{app:if2}).
It sees the request, the frame at the start of the delegation, keyframes from earlier checks, and the current camera views.
Comparing progress across these frames keeps repeated empty grasps from looking like progress.
Its verdict continues the execution, advances to the next atomic command, or takes over.
A takeover stops the action model at once and returns control to the planner, as does an exhausted budget.
The receipt $r_t$ states why the delegation ended and reports the measured gripper state.
The planner verifies from it and from the fresh observation $o_{t+1}$ that the resulting pose suits the next stage.

Across the delegations of an episode, each outcome informs the planner's later decisions.
After a takeover, System~2 completes the stalled subtask through $\Adm$ and performs similar subtasks itself for the rest of the episode, while it may still delegate subtasks of a different kind.
After repeated delegations without completion, it keeps the current phase of the task under its own control.
Within the division of labor of \cref{sec:harness-overview}, the boundary between the two systems is therefore not fixed by task-specific rules.
It is set within each episode by the confidence of the action model and by the observed results of its earlier attempts.

\paragraph{Interface~3: Boundary trajectory refinement.}
To bridge language-only instructions and mid-chunk exit stops without extra model queries, Interface~3 places the parameter-free Trajectory Refiner $\RefOp$ (\cref{sec:refiner}, \cref{app:if3}) between $\PolicyS$ and inverse kinematics: it shifts in-gate grasp anchors toward System~2's measured $\xstar$ within a trust region and decelerates along the unexecuted chunk tail at hand-back.

\subsection{Operating Presets}
\label{sec:harness-modes}
\label{sec:harness-standards}

Beyond this adaptation within an episode, the configuration of the harness shifts the split of control between $\Adm$ and $\Handover$.
Prompt granularity, planner turn caps, memory horizon, and runtime supervision together define deployment presets that trade planner compute against completion.
Five \atom presets span this range across the compute--accuracy trade-off (\cref{sec:exp-pareto}, \cref{tab:mode_specs}).
\emph{Mode~1 (M1, autonomous action model)} runs $\PolicyS$ on the global task instruction (\Lthree) alone, with zero planner tokens.
\emph{Mode~2 (M2, 14-turn macro with autonomous fallback)} plans at medium effort for up to 14 turns and then hands remaining steps to an autonomous \Lthree\ rollout.
\emph{Mode~3 (M3, 26-turn macro delegation)} delegates \Ltwo\ subtasks without confidence gating under a 26-turn medium-effort cap.
\emph{Mode~4 (M4, 34-turn atomic synergy with autonomous fallback)} runs the full three-interface \texttt{v6.3} stack up to a 34-turn cap and delegates tail steps to autonomous \Lthree\ continuation.
\emph{Mode~5 (M5, full-budget selective atomic delegation, preset \texttt{v6.3})} delegates \Lone\ commands at high effort with all three interfaces active.
\Cref{sec:exp} evaluates these presets against System~2 only, four external action models under the same harness, and prior single-loop deliberative harnesses.

\providecommand{\method}{Auriga\xspace}
\providecommand{\atom}{Auriga-Atom\xspace}
\providecommand{\atomfull}{Auriga-Atom\xspace}
\providecommand{\PolicyS}{\pi_{\phi}}

\section{Action Model}
\label{sec:action_model}

\atom instantiates the frozen System~1 action model $\PolicyS$ beneath Interface~1 (\cref{sec:harness}), translating hierarchical instructions from System~2, synchronized head and dual-wrist views, and ego-centric arm state into continuous bimanual actions.
Within the broader class of action models, which spans vision-language-action (VLA) models, world action models, and diffusion or flow-matching controllers, \atom pairs a pretrained vision-language context encoder with a flow-matching action expert (\cref{sec:atom-policy}) trained on three-level bimanual atomic decompositions (\cref{sec:atom-levels}).
In block stacking, for example, the planner chooses which block to grasp and specifies what each arm should do.
\atom uses visual feedback to guide the gripper toward the block and decide when to close it.

\begin{figure}[!t]
  \centering
  \includegraphics[width=\linewidth]{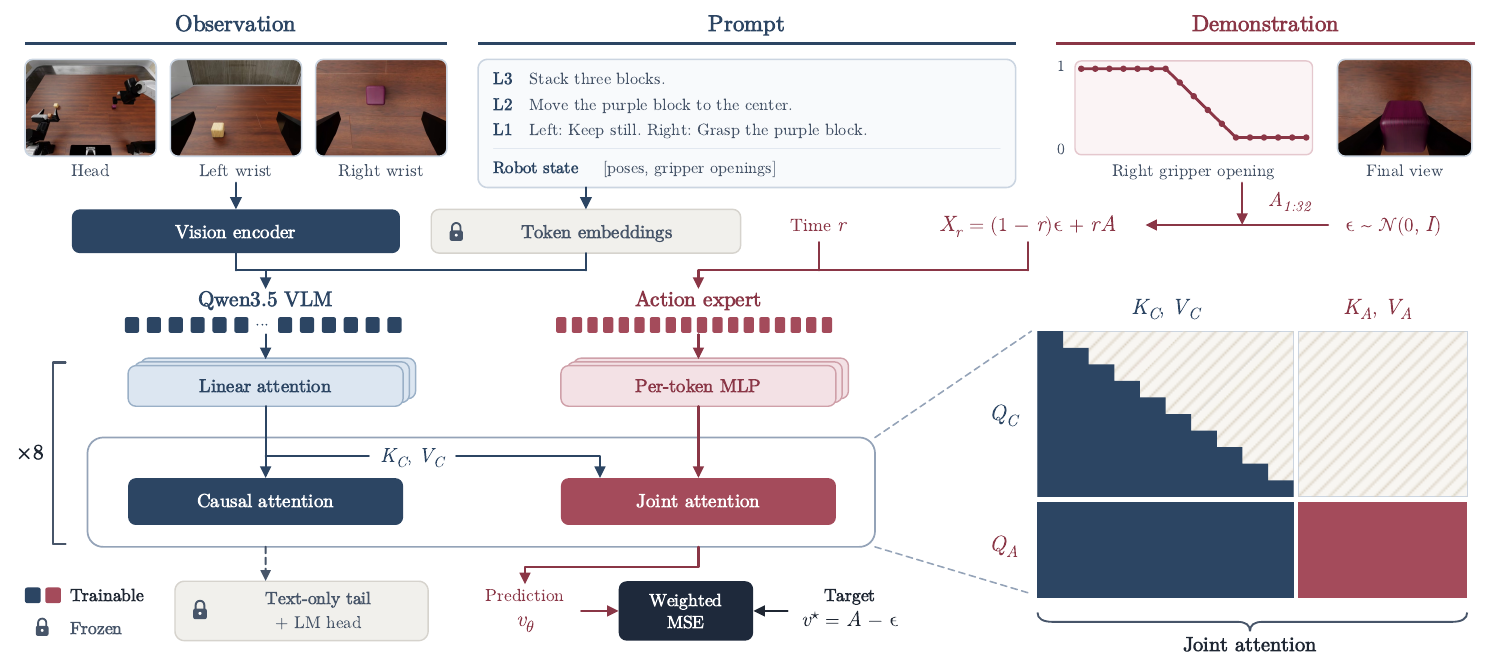}
  \caption{\textbf{Training \atom.}
  Given context $C$ and a noisy action chunk $X_r$, the expert predicts the flow velocity toward the demonstrated actions $A$.
  The final wrist view illustrates the outcome and is excluded from $C$.
  Hatching marks blocked attention.}
  \label{fig:atom-architecture}
\end{figure}

\subsection{Model Architecture}
\label{sec:atom-policy}

Building on WALL-OSS~\cite{xsquare2026robodojo}, \atom pairs a Qwen3.5 vision-language model (VLM)~\cite{qwen2026qwen35} with an action expert (\cref{fig:atom-architecture}).
The VLM encodes the instructions, robot state, and camera views into a sequence of context tokens $C$.
The head camera captures the workspace, while the wrist cameras show each gripper relative to nearby objects.
Recent head-camera frames help distinguish a gripper approaching a block from one pulling away.
Keyframes from the start of earlier motions capture changes over longer intervals.

The expert models a 32-step \emph{action chunk} $A=(a_1,\ldots,a_{32})\in\mathbb{R}^{32\times26}$.
Each row $a_i$ contains ten values per arm (three for translation, six for rotation and one for absolute gripper opening) and six padding channels.
The controller executes the 20 arm channels. The action-explicit Judge flattens the full normalized chunk in temporal order, retaining all $32\times26=832$ values (\cref{sec:confidence:arch}).
We express each arm's target poses in its end-effector frame at the time of observation.
This frame stays fixed across the chunk, so we can recover any pose without composing successive motions.

The index $i$ orders actions in physical time, while flow time $r$ parameterizes a path from noise to $A$.
The expert predicts a velocity field $v_\phi(X_r,r,C)$ that describes how the candidate chunk $X_r$ changes with $r$.
Each update refines all 32 actions together.

Every fourth layer couples the two streams through \emph{joint attention}.
For a head of dimension $d$, the action queries $Q_A$ yield the weighted sum
\begin{equation}
  Z_A = \operatorname{softmax}\!\left(
    \frac{\big[Q_A K_C^\top \quad Q_A K_A^\top\big]}{\sqrt{d}}
  \right)
  \begin{bmatrix} V_C \\ V_A \end{bmatrix},
  \label{eq:atom-attn}
\end{equation}
where $(K_C,V_C)$ come from the VLM and $(K_A,V_A)$ from the unmasked action tokens.
A single softmax normalizes each row over both sets of keys.
When refining a grasp, the expert can attend to the current wrist view and to a later lift proposed in $X_r$ without seeing future images.

The VLM attends causally within its own stream, so $C$ stays fixed as the expert refines $X_r$.
During training, the action loss updates the VLM through $K_C$ and $V_C$.

\subsection{Three Levels of Instruction}
\label{sec:atom-levels}

\begin{figure}[!t]
  \centering
  \includegraphics[width=\linewidth]{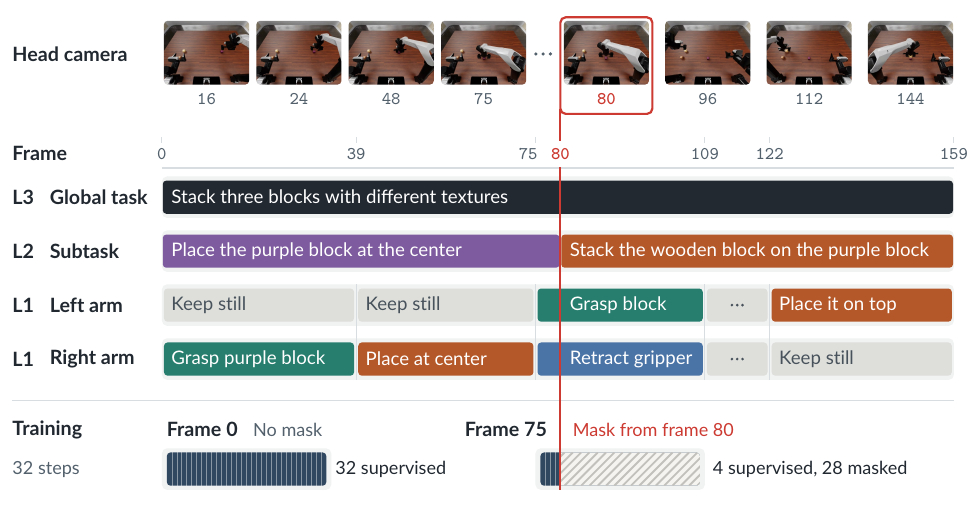}
  \caption{\textbf{Three levels of instruction and the training mask.}
  Both arms share all L1 boundaries.
  The subtask changes at frame~80 (red line) within the L1 interval spanning frames~75--108.
  We supervise all 32 steps after frame~0.
  After frame~75, we keep frames~76--79 and mask the remaining 28 steps for both arms.}
  \label{fig:atom-overview}
\end{figure}

The \emph{global task} (L3) specifies the goal for the entire episode.
In \cref{fig:atom-overview}, the task is to stack three blocks with different textures.
The instruction leaves their order open.
System~2 chooses an ordered sequence of \emph{subtasks} (L2), each specifying an intermediate outcome.
The robot first places the purple block at the center of the table, then stacks the light wooden block on top of it.

\FloatBarrier

At the finest level (L1), both arms share a single sequence of time intervals.
Each interval carries one \emph{atomic command} per arm.
The left arm keeps still across the first two intervals as the right arm grasps and then places the purple block.
Closing the gripper ends the grasp, and opening it at the destination ends the placement.

The prompt combines the global task, the current subtask, and the two active arm commands.
A \emph{bimanual atom} is a maximal interval over which this prompt remains unchanged.
In \cref{fig:atom-overview}, the paired commands ``Grasp block'' and ``Retract gripper'' span two atoms because the subtask changes at frame~80.

\subsection{Training and Inference}
\label{sec:atom-training}

In the V2 fine-tuning recipe, we sample an observation within a bimanual atom and use its prompt to predict the next 32 actions. At inference, the planner gives \atom one subtask (L2) at a time.
If the prediction window crosses an L2 boundary, supervising the full chunk would require \atom to anticipate a decision the planner has yet to communicate.

In \cref{fig:atom-overview}, the same pair of L1 commands spans two subtasks.
Only the second specifies placing the wooden block on top of the purple one.
To align supervision with the information available at inference, we mask both arms from the first step of the next subtask onward.
Masked actions contribute no loss, and supervised tokens cannot attend to them.

We learn the conditional distribution of action chunks by flow matching~\cite{lipman2023flow}.
For a demonstrated chunk $A$ and Gaussian noise $\epsilon$, the interpolation path and its target velocity are
\begin{equation}
  X_r=(1-r)\epsilon+rA,\qquad v^\star=A-\epsilon,\qquad \epsilon\sim\mathcal N(0,I),\quad r\in[0,1].
  \label{eq:atom-flow}
\end{equation}
The action expert predicts $v^\star$ from $X_r$, the VLM context, and a single flow time $r$ shared by all 32 steps.
We average the squared velocity error over all unmasked steps, giving each valid step equal weight across training windows.

At inference, \atom conditions on the current observation and all three instruction levels.
The action expert integrates the learned velocity field from Gaussian noise to generate 32 bimanual actions.
The controller executes a preset-configured prefix of the chunk (16 steps in macro presets M1--M3, and 24 or 14 steps under two-gear presets M4--M5; \cref{tab:mode_specs}), after which \atom predicts a new chunk from a fresh observation, replacing the remaining unexecuted actions.
The \method harness (\cref{sec:harness}) tracks command transitions and verifies the outcome of each subtask.

\paragraph{Evaluation checkpoints.}
We freeze \texttt{118\_100000} for the Judge rollouts, closed-loop evaluation with Auriga and the Visual~v2.1 evaluation.
The earlier Bench~v1.0 leaderboard used \texttt{25\_20000}.
Both checkpoints run with their internal learned refinement stage disabled (distinct from the closed-form Interface~3 Trajectory Refiner of \cref{sec:refiner}).

\subsection{Data Construction}
\label{sec:atom-data}

The annotation corpus comprises 100 demonstrations for each of 35 RoboDojo tasks, or 3,500 episodes recorded with a simulated dual-arm ARX~X5 robot.
Each demonstration provides a global task instruction (L3), synchronized camera views and proprioceptive traces.
We use these demonstrations to derive the instruction hierarchy. The Judge receives separate supervision from policy rollouts (\cref{sec:confidence:data}).

We infer L1 boundaries from proprioceptive signals.
Separate thresholds on smoothed end-effector speed mark the onset and end of each motion.
Since the fingers may close only partway around an object, we detect gripper openings and closures from the rate of change in aperture.
We filter out brief fluctuations and pool events from both arms to obtain a shared temporal partition $\mathcal{P}_1$.

For each interval, a vision-language model combines motion summaries with head and wrist camera keyframes to generate one command per arm.
Gripper state constrains the choice of verb, while the images identify the object and its destination.
To distinguish placement from transport, the model checks whether a surface supports the object at the end of the motion.

A language model reads the global task and a chronological record of paired L1 commands, motions, and gripper events.
It groups motions that serve a common intermediate goal into an L2 subtask.
In \cref{fig:atom-overview}, grasping, moving, and releasing the purple block all serve to position it at the center of the table.
The model marks a new subtask when either arm begins working toward the next goal.
For each subtask, it writes an instruction specifying the object and the desired outcome.

An L2 subtask can span several L1 intervals, and an L1 interval can cross a subtask boundary.
The set of bimanual atoms $\mathcal{B}$ is the common refinement of $\mathcal{P}_1$ and the L2 partition $\mathcal{P}_2$,
\begin{equation}
  \mathcal{B} = \{ I \cap J \mid I \in \mathcal{P}_1,\ J \in \mathcal{P}_2,\ I \cap J \neq \varnothing \}.
  \label{eq:atom-partition}
\end{equation}
We retain every nonempty intersection, splitting a paired command at each intervening L2 boundary.
Across the 3,500 demonstrations this yields 14,498 subtasks and 51,209 atoms, with median durations of 97 and 32 frames at 25\,Hz, respectively.
Overall, 98.1\% of subtasks span multiple atoms.

\providecommand{\method}{Auriga\xspace}
\providecommand{\atom}{Auriga-Atom\xspace}
\providecommand{\atomfull}{Auriga-Atom\xspace}
\providecommand{\RefOp}{\mathcal{R}}
\providecommand{\xstar}{x^{\star}}

\section{Coupling Mechanisms}
\label{sec:coupling}

Executing a frozen action model beneath a frozen deliberative planner requires two lightweight boundary operators that never modify model weights (\cref{sec:harness}): a parameter-free \emph{Trajectory Refiner} instantiating Interface~3 at the actuator boundary (\cref{sec:refiner}), and a read-only \emph{Judge} supplying calibrated completion probabilities behind Interface~2 (\cref{sec:confidence}).

\subsection{Boundary Trajectory Refinement}
\label{sec:refiner}
\label{sec:refiner-motivation}

\begin{figure}[t]
  \centering
  \includegraphics[width=\linewidth]{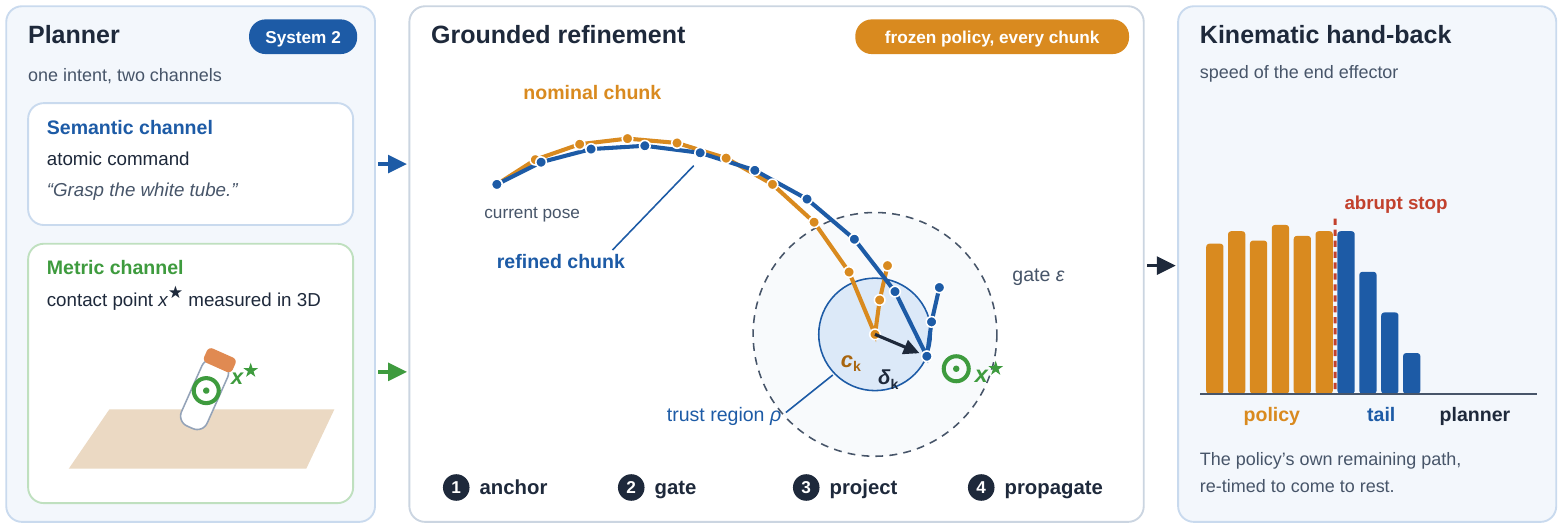}
  \caption{\textbf{The Trajectory Refiner (Interface~3).}
  System~2 sends an atomic command to \atom and a measured 3D contact point $\xstar$ to the Refiner.
  On each chunk, grounded refinement (1)~anchors the predicted grasp center $c_k$, (2)~checks $\lVert \Delta \rVert \le \varepsilon$, (3)~projects $\Delta$ onto a trust region of radius $\rho$, and (4)~propagates the shift $\delta_i$ linearly up to row $k$.
  At hand-back, a short decelerating tail along the unexecuted chunk removes the abrupt stop.}
  \label{fig:refiner-method}
\end{figure}

\begin{figure}[t]
  \centering
  \includegraphics[width=\linewidth]{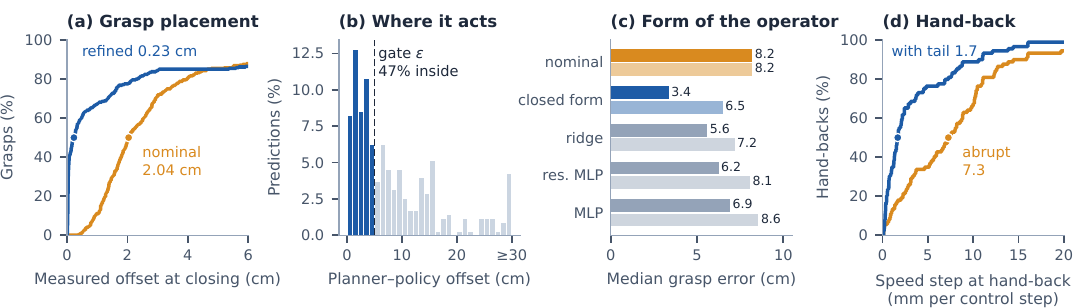}
  \caption{\textbf{Empirical effect of the Trajectory Refiner and design evidence.}
  (a)~Measured finger-to-$\xstar$ offset at gripper closure without and with refinement (288 and 289 grasps).
  (b)~Planner versus action-model grasp offset across 352 recorded predictions.
  (c)~Median grasp error of ungated closed-form shifting versus learned correctors under 2\,cm (dark) or 4\,cm (light) per-axis noise on $\xstar$.
  (d)~End-effector speed jump across 89 hand-backs, executed versus four-step deceleration.}
  \label{fig:refiner-mechanism}
\end{figure}

Language conveys \emph{what} to grasp without locking down the 3D contact point $\xstar$ already measured by System~2, and interrupting a chunk mid-motion induces an abrupt velocity drop when System~2 resumes from rest.
Across 352 action-model predictions recorded at 176 planner grasps over ten RoboDojo tasks, the predicted grasp center lies a median of 5.8\,cm from $\xstar$: 47\% fall within 5\,cm (correctable local geometric offset) while 53\% lie farther away (intent mismatch or early approach; \cref{fig:refiner-mechanism}b).
The \emph{Trajectory Refiner} $\RefOp$ (\cref{fig:refiner-method}) bridges this boundary directly in action space with zero trainable parameters and zero extra action-model queries, complementing prior test-time interventions~\cite{xu2025afi,chen2026georefiner} (\cref{tab:refiner-paradigm} in \cref{app:refiner_details}).

\paragraph{Grounded refinement.}
\label{sec:refiner-grounding}
Let a predicted chunk for the grasping arm be $A = \{(p_i, R_i, w_i)\}_{i=0}^{H-1}$ (end-effector position, orientation, and gripper width, $H=32$).
Designating the row where the gripper begins to close as anchor $k$ (or $H-1$ if no closure occurs) and letting $\ell$ be the fixed offset to the finger midpoint, the predicted grasp center and residual are
\begin{equation}
  c_k = p_k + R_k\,\ell, \qquad \Delta = \xstar - c_k .
  \label{eq:refiner-residual}
\end{equation}
We seek positional shifts $\delta_i$ that move the anchor as close to $\xstar$ as a trust region of radius $\rho$ permits while minimizing step-to-step distortion:
\begin{equation}
  \min_{\delta_0,\dots,\delta_{H-1}} \; \sum_{i=1}^{H-1} \lVert \delta_i - \delta_{i-1} \rVert^2
  \quad \text{s.t.} \quad
  \delta_0 = 0, \quad
  \delta_k = \operatorname*{arg\,min}_{\lVert \delta \rVert \le \rho} \lVert \delta - \Delta \rVert .
  \label{eq:refiner-problem}
\end{equation}
For $k \ge 1$, this convex problem admits a unique closed-form solution that ramps linearly to row $k$ and stays constant thereafter, gated by an intent radius $\varepsilon$:
\begin{equation}
  \delta_i = \min\!\left(1, \frac{i}{k}\right) \min\!\left(1, \frac{\rho}{\lVert \Delta \rVert}\right) \Delta ,
  \qquad
  \RefOp(A, \xstar) =
  \begin{cases}
    \{(p_i + \delta_i,\; R_i,\; w_i)\}_{i=0}^{H-1} & \text{if } \lVert \Delta \rVert \le \varepsilon, \\
    A & \text{otherwise.}
  \end{cases}
  \label{eq:refiner-solution}
\end{equation}
Four invariants follow directly: (i)~\emph{bounded authority} ($\lVert \delta_i \rVert \le \rho$), (ii)~\emph{continuity} ($\delta_0 = 0$, step change $\le \rho/k$), (iii)~\emph{monotone grounding} (anchor distance decreases by $\min(\rho, \lVert\Delta\rVert)$ inside the gate), and (iv)~\emph{skill preservation} (orientations, gripper timing, idle arm, and out-of-gate chunks remain unchanged).
Recomputing $\RefOp$ on every replanned chunk reduces residuals larger than $\rho$ progressively until gripper closure.

\paragraph{Kinematic hand-back.}
\label{sec:refiner-handback}
When a delegation ends mid-chunk with last commanded step length $v_0$, let $\Gamma$ denote the arc-length-parameterized path through the chunk's remaining unexecuted rows.
The Refiner appends a decelerating tail of $m$ steps,
\begin{equation}
  \tilde{q}_j = \Gamma(s_j), \qquad
  s_j = \sum_{i=0}^{j-1} \left(1 - \frac{i}{m}\right) v_0, \qquad j = 1, \dots, m,
  \label{eq:refiner-tail}
\end{equation}
interpolating orientations along $\Gamma$ while holding the gripper command, and skipping the tail when stationary or after a safety stop.
Unless noted otherwise, all experiments use $\rho = 2$\,cm, $\varepsilon = 5$\,cm, and $m = 4$ steps (\cref{app:refiner_details}).

\paragraph{Empirical verification.}
\label{sec:refiner-results}
Across 60 layouts of a six-task atomic grasp suite (two independent rounds), grounded refinement cuts median finger-to-$\xstar$ closure error from 2.04\,cm (288 closures) to 0.23\,cm (289 closures; difference $-1.81$\,cm, 95\% bootstrap CI $[-2.19, -1.61]$), raising sub-centimeter closures from 11\% to 67\% while leaving out-of-gate distributions above 5\,cm intact (\cref{fig:refiner-mechanism}a; recorded trajectories in \cref{fig:refiner-rollouts}, \cref{app:refiner_details}).
In leave-one-layout-out cross-validation on the 352 predictions (\cref{fig:refiner-mechanism}c), direct closed-form shifting achieves 3.4\,cm median error under 2\,cm per-axis contact-point noise, outperforming three learned correctors (5.6--6.9\,cm) and unrefined actions (8.2\,cm), confirming that precision stems from System~2's metric measurement rather than a learned residual.
Trust-region sweeps (\cref{tab:refiner-ablation}, \cref{app:refiner_details}) show that unbounded shifts ($\rho=10$\,cm, ungated) drop first-grasp completion from 87.3\% to 76.7\% ($p=0.004$), whereas $\rho \in \{2,3\}$\,cm within $\varepsilon=5$\,cm preserves baseline grasp reliability (86.3\% vs.\ 87.1\%).
Offline four-step braking reduces median hand-back speed jumps across 89 moving hand-backs from 7.3\,mm to 1.7\,mm per step (\cref{fig:refiner-mechanism}d).
On 80 single-round standard episodes of the 16-task RoboDojo suite (\cref{tab:refiner-benchmark}, \cref{app:refiner_details}), grounded refinement shifts solved cases from 35/80 (43.8\%) to 41/80 (51.3\%, $-10\%$ planner tokens, $p=0.26$), so we claim verified geometric placement and smoothness gains while treating standalone end-to-end pass gains as unresolved.

\providecommand{\method}{Auriga\xspace}
\providecommand{\atom}{Auriga-Atom\xspace}
\providecommand{\atomfull}{Auriga-Atom\xspace}
\providecommand{\PolicyS}{\pi_{\phi}}

\subsection{Runtime Confidence Supervision}
\label{sec:confidence}
\label{sec:confidence:formulation}

\begin{figure}[!t]
  \centering
  \includegraphics[width=0.98\linewidth]{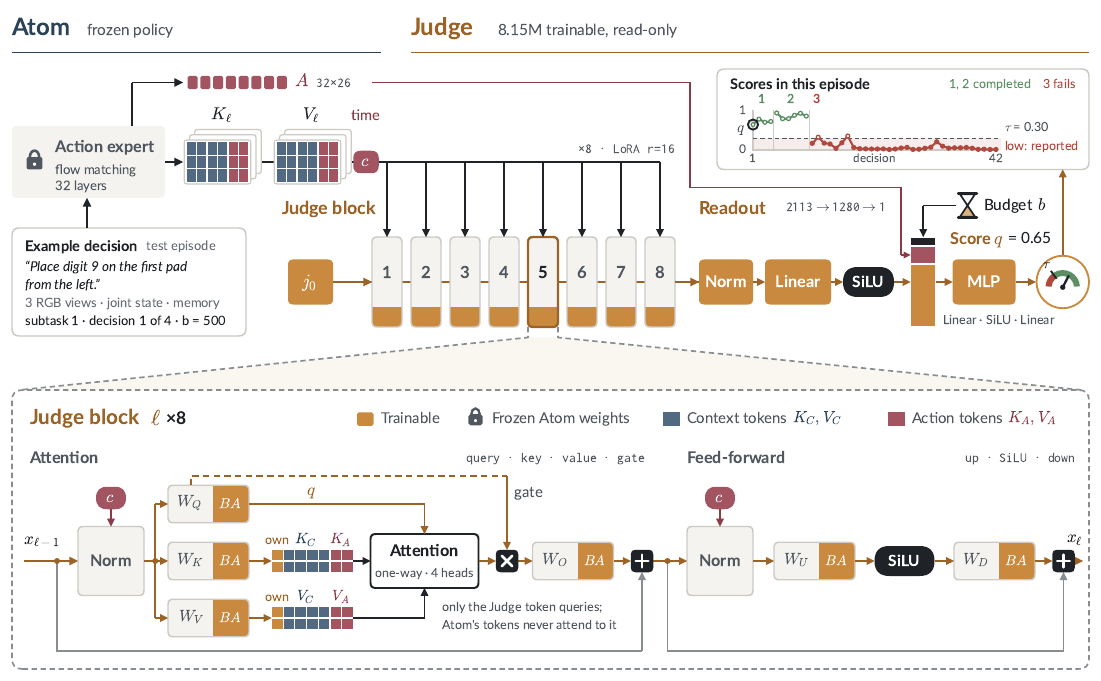}
  \caption{\textbf{Read-only Judge architecture (Interface~2).}
  From \atom's final Euler velocity step, one learnable token $j_0$ traverses eight blocks reading keys and values $K_\ell, V_\ell$ from the eight full-attention expert layers ($3,7,\dots,31$) via LoRA-adapted projections, then concatenates its 1280-d feature with the flattened candidate chunk $A_t$ and $\log(1+b_t)$ into a two-layer MLP. \atom tokens never attend to $j_0$.}
  \label{fig:conf:arch}
\end{figure}

To supply the pluggable confidence signal $p_t \in [0,1]$ behind Interface~2 (\cref{sec:harness-supervision}), we adapt JiL's read-only value formulation~\cite{jil} to chunk-based hierarchical delegation.
An 8.15M-parameter \emph{Judge} attaches to frozen \atom (\cref{fig:conf:arch}) and estimates, at each action-model inference $t$ within an L2 subtask attempt $s$, the probability that \atom completes $s$ within its remaining native-step budget $b_t$:
\begin{equation}
  Q^{\PolicyS}(o_t,m_t,g_s,A_t,b_t)
  \;=\; \Pr\nolimits_{\PolicyS}\!\bigl(Y_s=1 \,\big|\, o_t,m_t,g_s,A_t,b_t\bigr),
  \qquad q_t = \sigma(z_t),
  \qquad m_s = \min_{t \in s} q_t .
  \label{eq:conf:min}
\end{equation}
Because \atom tokens never attend to the Judge, action outputs stay bit-identical and harness decision thresholds remain decoupled from model weights.

\paragraph{Architecture and closed-loop Monte Carlo training.}
\label{sec:confidence:arch}
\label{sec:confidence:data}
\label{sec:confidence:training}
Tapping the final Euler velocity step of \atom's flow-matching solver~\cite{lipman2023flow}, a single learnable token $j_0 \in \mathbb{R}^{1280}$ attends unidirectionally over $K_\ell, V_\ell$ from the eight full-attention action-expert layers ($3,7,\dots,31$) through frozen projections with LoRA adapters~\cite{hu2022lora} ($r=16, \alpha=32$).
After LayerNorm, linear projection, and SiLU, feature $f_t$ is concatenated with the candidate chunk and log remaining budget:
\begin{equation}
  x_t = \bigl[\,f_t\,;\,\mathrm{vec}(A_t)\,;\,\log(1+b_t)\,\bigr] \in \mathbb{R}^{1280+832+1},
  \qquad
  z_t = W_2\,\mathrm{SiLU}(W_1 x_t + d_1) + d_2 .
  \label{eq:conf:readout}
\end{equation}
Explicitly reading $A_t$ and $b_t$ outperforms a 32-layer JiL-style full-depth baseline (9.05M parameters; \cref{tab:conf:variants,tab:conf:params} in \cref{app:confidence_impl}).
Supervision comes strictly from closed-loop \atom rollouts across 34 RoboDojo task families (100 layouts each; \cref{tab:conf:data}) with remaining budget
\begin{align}
  b_t &= \min\bigl\{B_{\mathrm{env}} - u_t,\; 500 - (u_t - u_s)\bigr\}, \label{eq:conf:budget} \\
  \mathcal{L}_{\mathrm{MC}} &= \frac{1}{|\mathcal{D}|} \sum_{(s,t)\in\mathcal{D}} \mathrm{BCE}\bigl(z_{s,t},\,Y_s\bigr), \label{eq:conf:mc}
\end{align}
replaying only the final Euler step on the fly during training.
Because JiL's two-fold cross-fitted TD($\lambda=0.8$) overfit relative to early-stopped Monte Carlo training, the deployed Judge trains solely with $\mathcal{L}_{\mathrm{MC}}$ (\cref{app:confidence_impl}).

\paragraph{Online calibration and harness integration.}
\label{sec:confidence:online}
At deployment, server hooks score each inference in-process with budget capped to the training range and temperature-plus-bias calibration~\cite{guo2017calibration}:
\begin{align}
  b_t &= \max\bigl\{1,\;\min\{\,b^{\mathrm{call}}_t,\; b^{\mathrm{native}}_t,\; 500\,\}\bigr\}, \label{eq:conf:cap} \\
  p_t &= \sigma\!\left(\frac{\operatorname{logit}(q_t) + \beta}{T}\right). \label{eq:conf:cal}
\end{align}
Calibration is essential: raw first-inference scores on earlier logged runs are strongly overconfident (ECE 0.264, cut to 0.046 via temperature scaling; \cref{fig:conf:online} in \cref{app:conf_refiner}), and mid-episode multi-level prompts (\texttt{as\_sent}) shift logits by $+1.7285$ while preserving rank order (0.9384 correlation, 0.8817 first-inference AUROC across 95 unseen entry states scored under two prompt formats, i.e., 190 evaluations), which $\beta = -1.7285, T = 3.171$ remove cleanly (\cref{tab:conf:shift,tab:conf:judges}).
Paired cost logs place token break-even (\cref{eq:harness-breakeven}) at 0.196, so the harness rejects first-inference calls with $p_0 < \tau_{\mathrm{admit}} = 0.28$ at zero physical steps, uses $p_t$ for two-gear horizon switching (\cref{eq:harness-twogear}), and combines $p_t$ with active-arm kinematics in a seven-feature hazard model (\cref{eq:conf:hazard}, \cref{tab:conf:hazardspec}) to schedule visual supervisor checks.
In the final \texttt{v6.3} deployment stack (\cref{tab:mode_specs}), three runtime safeguards augment base gating: when an initial \texttt{as\_sent} call falls below $\tau_{\mathrm{admit}}$, a counterfactual chunk-0 rescore omitting L3 rescues valid delegations reaching $p \ge 0.34$; a two-strike zero-progress circuit breaker and two-strike sequence monitor halt stalled or looping rollouts early.

\begin{figure}[t]
  \centering
  \includegraphics[width=\linewidth]{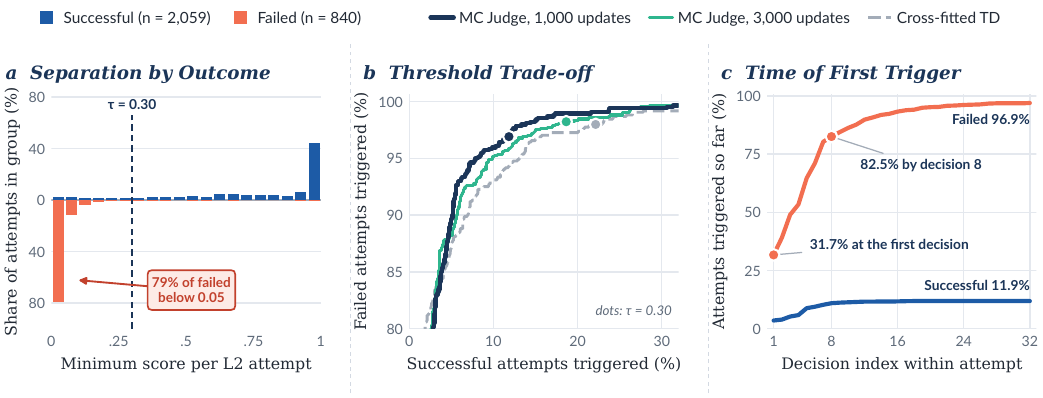}
  \caption{\textbf{Offline discrimination and trigger timing on 2{,}899 L2 test attempts.}
  Evaluated by attempt minimum raw score $m_s$: (a)~bimodal score distributions for the 1{,}000-update MC Judge; (b)~failure trigger rate versus false-trigger rate across $\tau$ (dots at $\tau=0.30$); (c)~cumulative share of attempts triggering by decision index.}
  \label{fig:conf:offline}
\end{figure}

\paragraph{Offline discrimination and closed-loop impact.}
\label{sec:confidence:eval}
\label{sec:confidence:offline}
On the dedicated seed-1 test set (2{,}899 L2 attempts: 2{,}059 successful, 840 failed; \cref{fig:conf:offline} and full confusion table in \cref{tab:conf:test}, \cref{app:confidence_offline_ext}), the action-explicit MC Judge reaches 90.69\% accuracy / 0.9801 AUROC at 1{,}000 updates (96.90\% failure recall, 88.15\% success recall; 90.05\% on 2{,}604 layout-disjoint attempts) and 86.24\% / 0.9784 AUROC at the deployed 3{,}000-update checkpoint (98.21\% failure recall), outperforming both cross-fitted TD($\lambda$) (83.68\%, 0.9782 AUROC) and the full-depth baseline (59.40\%, 0.8392 AUROC).
Crucially, triggers arrive early (\cref{fig:conf:offline}c): 31.7\% of failures trigger on decision 1 and 82.5\% within 8 decisions (median decision 3, leaving 85\% of failed steps unsaved without gating).
In closed-loop developmental ablations (\cref{tab:conf:ablation20,fig:conf:hybrid} in \cref{app:conf_refiner}, and \cref{tab:harness_ablation} in \cref{app:subset}), the 3{,}000-update calibrated MC Judge is selected over the 1{,}000-update checkpoint on the \texttt{l0}--\texttt{l1} validation slice (12/20 vs.\ 7/20 passes); across the 50-episode \texttt{v4.1} vs.\ \texttt{v5} comparison (Variant~E vs.\ Ref.~R5), it shifts failure interception from mid-rollout takeovers (20 down to 13) to zero-step rejections (2 up to 17) and cuts uncached tokens by 27.3\% (passes 23/50 to 26/50, $p = 0.648$, matched score 0.649 vs.\ 0.645).
In contrast, scored macro L2 delegation shows no gain over unscored macro runs because the admission gate fires rarely (1--3 times per run; \cref{sec:confidence:shift}).

\providecommand{\atom}{Auriga-Atom\xspace}
\providecommand{\atomfull}{Auriga-Atom\xspace}
\providecommand{\tname}[1]{\texttt{\small\detokenize{#1}}}

\section{RoboAtomic Benchmark}
\label{sec:benchmark}

Standard evaluation of generalist action models~\cite{black2024pi0,kim2024openvla} reports binary end-to-end episode success, conflating verb disobedience, centimeter-scale 6-DoF error, contact slip, idle-arm drift, multi-stage decay, and viewpoint collapse.
To isolate these failure modes, we introduce \textbf{RoboAtomic}, a physics-verified closed-loop benchmark in Isaac~Sim / RoboDojo spanning 718 designed settings per model across four evaluation tracks and six capability dimensions (D1--D6; \cref{fig:pipeline}).
Across 8,616 nominal settings (11,784 scored trials including three-seed D4 and D5 runs under a shared denominator), we profile 12 generalist action models spanning vision-language-action (VLA) models ($n = 5$, including \atom and four external baselines) and world action models (WAMs, $n = 7$), directly grounding the routing and runtime guards of \cref{sec:harness}.
We will release the benchmark suite and evaluation trajectories.

\subsection{Design and Evaluation Protocol}
\label{sec:bench_positioning}
\label{sec:bench_taxonomy}
\label{sec:bench_metrics}

\begin{figure}[t]
    \centering
    \includegraphics[width=0.96\textwidth]{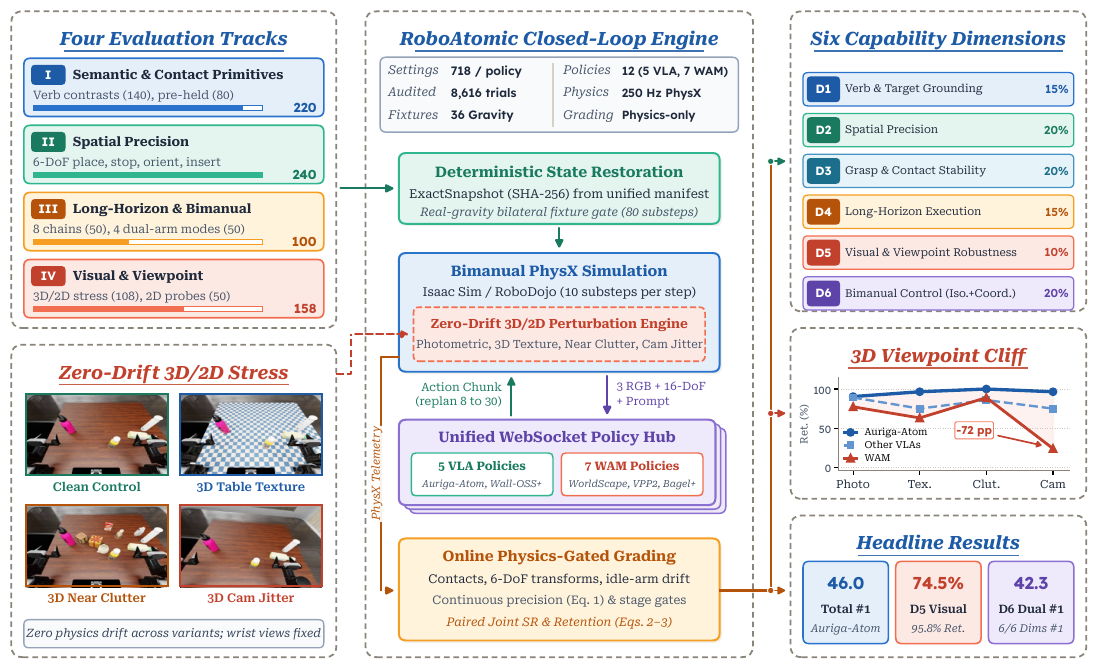}
    \caption{\textbf{Overview of the RoboAtomic closed-loop evaluation framework.} Four evaluation tracks (718 settings/model) drive deterministic 250\,Hz bimanual PhysX simulation (25\,Hz control) through a model-agnostic WebSocket hub and online physics-gated grading across six capability dimensions (D1--D6).}
    \label{fig:pipeline}
\end{figure}

\begin{figure}[t]
    \centering
    \includegraphics[width=\textwidth]{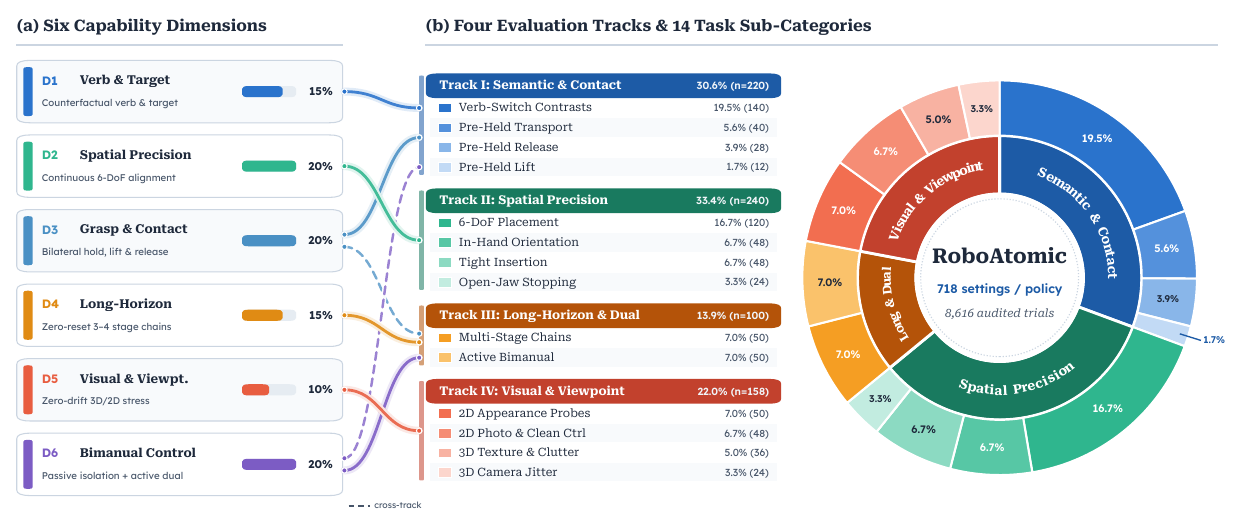}
    \caption{\textbf{RoboAtomic track-to-dimension mapping and sample composition (718 settings per action model; 8,616 trials).} (a)~Six capability dimensions (D1--D6) and composite score weights linked to source tracks: Track~I feeds D1, D3, and D6a (dashed link), while Track~III feeds D4, D6b, and the $n=17$ pickup component of D3 (dashed link). (b)~Four tracks (Track~I: 30.6\%, $n=220$; Track~II: 33.4\%, $n=240$; Track~III: 13.9\%, $n=100$; Track~IV: 22.0\%, $n=158$) expanded across all 14 task sub-categories.}
    \label{fig:bench_stats}
\end{figure}

\begin{figure}[t]
    \centering
    \includegraphics[width=\textwidth]{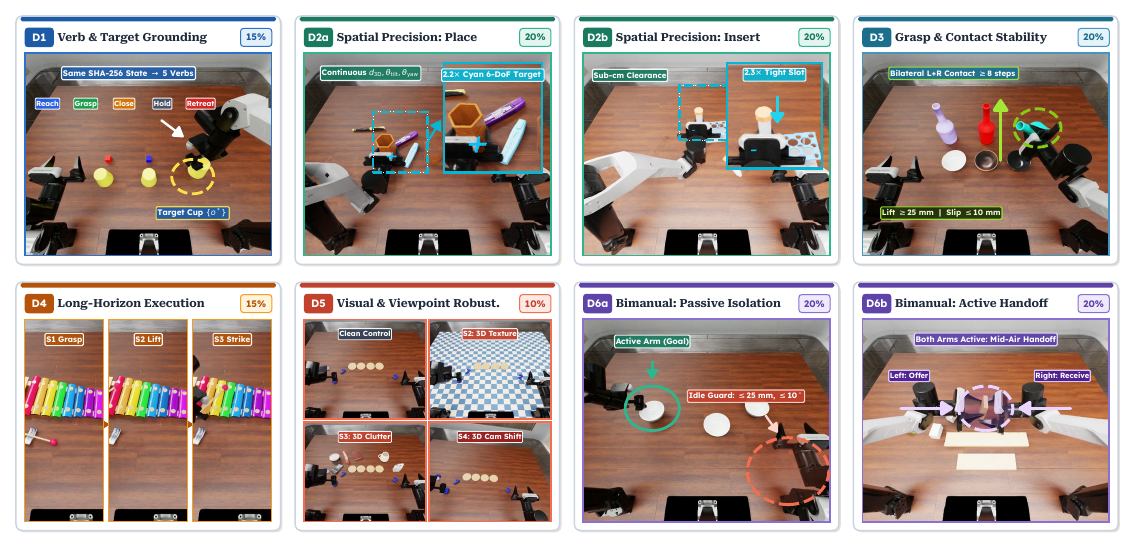}
    \caption{\textbf{Annotated closed-loop visual gallery across all six RoboAtomic dimensions.} Head-camera rollouts illustrate same-state five-verb branching (D1), $2.2\times\text{--}2.3\times$ loupes over calibrated 6-DoF targets (D2), bilateral contact and vertical lift gates (D3), a zero-reset xylophone chain (D4), exact-snapshot 3D perturbations (D5), and passive-arm isolation paired with active dual-arm handoff (D6a/D6b).}
    \label{fig:task_gallery}
\end{figure}

Prior suites advance complementary axes (\cref{tab:bench_comparison}, \cref{app:bench_design}), yet none jointly isolates counterfactual verb obedience, continuous 6-DoF precision, passive-arm stability, active bimanual coupling, and zero-drift 3D viewpoint shifts inside one closed-loop harness.
RoboAtomic decouples four collection tracks across 14 task sub-categories (\cref{fig:bench_stats}) from six physical readout dimensions (\cref{fig:pipeline,fig:task_gallery}; full taxonomy and grading criteria in \cref{tab:taxonomy}, \cref{app:bench_design}):
\begin{itemize}[leftmargin=1.4em,itemsep=1.5pt,topsep=2pt]
  \item \textbf{Track~I (220 settings):} Same-state counterfactual verb contrasts (140 settings varying \emph{reach}, \emph{grasp}, \emph{close}, \emph{hold}, \emph{retreat}) and real-gravity pre-held primitives (80 settings), grading Verb \& Target Grounding (D1, 15\%), Grasp \& Contact Stability (D3, 20\%), and Passive-Arm Isolation (D6a).
  \item \textbf{Track~II (240 designed, 238 scored):} Four 6-DoF sub-skills (placement, open-gripper stopping, in-hand orientation, tight-clearance insertion) across ten object classes and three coupling tiers (\emph{near}, \emph{offset}, \emph{offset-rotated}), grading Spatial Precision (D2, 20\%).
  \item \textbf{Track~III (100 settings):} Fifty zero-reset 3--4-stage chains grading Long-Horizon Execution (D4, 15\%) and 50 dual-arm episodes across four coordination modes (\emph{asymmetric}, \emph{rendezvous}, \emph{sync dual}, \emph{handoff}) grading Active Bimanual Coordination (D6b; D6 = 50\% D6a + 50\% D6b, 20\%).
  \item \textbf{Track~IV (158 settings):} A 108-trial four-stage exact-snapshot 3D/2D stress suite (photometric shifts, 3D USD table textures, 6-prop clutter, 3D head-camera jitter with invariant wrists) plus 50 auxiliary 2D probes, grading Visual \& Viewpoint Robustness (D5, 10\%).
\end{itemize}

All 12 action models run at full native precision and native chunk cadence (8--30 steps) on the dual-arm ARX~X5 under standardized three-tier prompts; environment faults are excluded uniformly while model-induced aborts score zero (\cref{app:bench_protocol}).
The composite index weights D1--D6 as $S_{\text{total}}(m) = \sum_{d=1}^6 w_d S_d(m)$.
Because strict 8-step binary gates compress most models to 0\%--4\%, D2 scores continuous 3D position error $d_{3\text{D}}$ (mm) and angular errors $\theta_{\text{tilt}}, \theta_{\text{yaw}}$ (deg; $s_{\text{sp}}=0$ on aborts):
\begin{equation}
\label{eq:spatial}
p_{\text{pos}} = \max\!\left(0,\, 1 - \frac{d_{3\text{D}}}{100}\right), \quad
p_{\text{ori}} = \max\!\left(0,\, 1 - \frac{\theta_{\text{tilt}}}{45}\right)\!\max\!\left(0,\, 1 - \frac{\theta_{\text{yaw}}}{45}\right), \quad
s_{\text{sp}} = \tfrac{1}{2} p_{\text{pos}}(1 + p_{\text{ori}}),
\end{equation}
using $s_{\text{sp}} = p_{\text{pos}}$ for open-gripper stopping.
On D5, pairing clean outcomes $y_{t,\ell}^{\text{ctrl}}$ with perturbed outcomes $y_{t,\ell}^{v}$ from identical exact-snapshot states over stage trials $P_s$ defines Macro Joint SR (the D5 score) and Conditional Retention:
\begin{align}
\label{eq:v21_joint}
\text{JointSR}_s &= \frac{1}{|P_s|} \sum_{(t,\ell,v) \in P_s} \mathbb{I}\!\left[y_{t,\ell}^{\text{ctrl}} = 1 \wedge y_{t,\ell}^{v} = 1\right], \\
\label{eq:v21_ret}
\text{Retention}_s &= \frac{\sum_{(t,\ell,v) \in P_s} \mathbb{I}\!\left[y_{t,\ell}^{\text{ctrl}} = 1 \wedge y_{t,\ell}^{v} = 1\right]}{\sum_{(t,\ell,v) \in P_s} \mathbb{I}\!\left[y_{t,\ell}^{\text{ctrl}} = 1\right]}.
\end{align}

\subsection{Main Leaderboard and Architectural Findings}
\label{sec:bench_results_v1}
\label{sec:bench_d1_d3_d4}
\label{sec:bench_diagnostics}
\label{sec:bench_long_dual}
\label{sec:visual_v21}

\Cref{tab:main_leaderboard} reports all six dimensions across the 12 action models (visual scorecard and capability radar in \cref{fig:overall_scorecard}, \cref{app:bench_diagnostics}).
\atom ranks first overall at \textbf{45.97}, leading runner-up Wall-OSS (38.95) by $+7.02$ points, external VLA models (mean 31.77, $n=4$) by $+14.20$, WAMs (mean 24.92, $n=7$) by $+21.05$, and all 11 baselines (mean 27.41) by $+18.56$, ranking first or tied-first across every dimension.
Only 4 of 15 dimension pairs reach significant Spearman correlation across $n=12$ models ($p < 0.05$; \cref{app:bench_diagnostics}), indicating largely non-redundant rankings across D1--D6 (with D4--D5 structurally coupled at $\rho = +0.95$ because Track~IV mounts visual stress on multi-stage chains).
Across the four tracks, four structural failure modes directly motivate \method's hierarchical coupling (full diagnostic breakdowns in \cref{app:bench_diagnostics}):

\begin{table}[t]
\centering
\caption{\textbf{Unified RoboAtomic leaderboard across 12 generalist action models (718 closed-loop settings).}}
\label{tab:main_leaderboard}
\renewcommand{\arraystretch}{1.14}
\setlength{\tabcolsep}{5.2pt}
\footnotesize
\resizebox{\textwidth}{!}{%
\begin{tabular}{@{}rllccccccc@{}}
\toprule
\textbf{\#} & \textbf{Model} & \textbf{Family} & \textbf{Total} & \makecell{\textbf{D1 Verb}\\(15\%)} & \makecell{\textbf{D2 Spatial}\\(20\%)} & \makecell{\textbf{D3 Grasp}\\(20\%)} & \makecell{\textbf{D4 Long}$^\dagger$\\(15\%)} & \makecell{\textbf{D5 Visual}$^\dagger$\\(10\%)} & \makecell{\textbf{D6 Bimanual}\\(20\%)} \\
\midrule
\rowcolor{RowOurs}
 1 & \textbf{\atom (Ours)} & VLA & \best{45.97}   & \best{28.57}   & \best{31.23}   & \best{65.21}   & \best{43.19}   & \best{74.54}   & \best{42.34}   \\
 2 & Wall-OSS~\cite{xsquare2026walloss}          & VLA & \second{38.95} & \best{28.57}   & \second{28.12} & \second{55.82} & \second{41.53} & 64.93          & \second{25.77} \\
 3 & Rex-M1-preview~\cite{ftlab2026rexm1}        & VLA & 32.44          & 25.00          & 19.40          & 47.23          & 34.78          & \second{68.86} & 16.29          \\
 4 & Simate-beta~\cite{simate2026simate}         & VLA & 29.62          & 19.05          & 21.24          & 50.84          & 31.78          & 44.56          & 15.60          \\
 5 & WorldScape-2.5~\cite{manifold2026worldscape}& WAM & 28.78          & \second{26.19} & 24.22          & 43.44          & 27.72          & 41.78          & 14.93          \\
 6 & VPP2 (14B Wan2.1)~\cite{vpp2_2026}          & WAM & 26.76          & 22.62          & 9.49           & 51.19          & 26.94          & 37.15          & 17.39          \\
 7 & Awomo-0.5~\cite{awomo2026awomo05}           & WAM & 26.50          & 23.81          & 20.86          & 47.27          & 22.86          & 19.56          & 19.59          \\
 8 & Era0-5B~\cite{robotera2026era0}             & VLA & 26.08          & 23.81          & 20.63          & 37.73          & 25.58          & 30.09          & 19.94          \\
 9 & Bagel-1 (14B Wan2.1)~\cite{bagel2026bagel1} & WAM & 24.36          & 21.43          & 11.55          & 45.47          & 22.33          & 29.86          & 17.02          \\
10 & SANA-Robot-AR~\cite{nvlabs2026sanarobot}    & WAM & 23.09          & 23.81          & 21.28          & 45.46          & 15.72          & 3.94           & 17.08          \\
11 & HWM-0~\cite{horizon2026hwm0}                & WAM & 22.96          & 20.24          & 18.54          & 39.13          & 20.08          & 28.59          & 12.57          \\
12 & GigaBrain-0.8~\cite{gigaai2026gigabrain}    & WAM & 22.01          & 22.62          & 16.44          & 33.50          & 17.36          & 22.34          & 18.95          \\
\bottomrule
\end{tabular}}
\par\vspace{3pt}\noindent
\parbox{\linewidth}{\footnotesize\textit{Note.} $^\dagger$3-seed mean across Seeds~0--2 ($3\times50$ trials for D4; $3\times108$ for D5, \cref{eq:v21_joint}; per-stage breakdown in \cref{tab:visual_v21}, \cref{app:bench_diagnostics}). D6 weights Passive-Arm Isolation (D6a) and Active Bimanual Coordination (D6b) equally. Best is \best{bolded}; second-best is \second{underlined}.}
\end{table}

\begin{figure}[t]
    \centering
    \includegraphics[width=\textwidth]{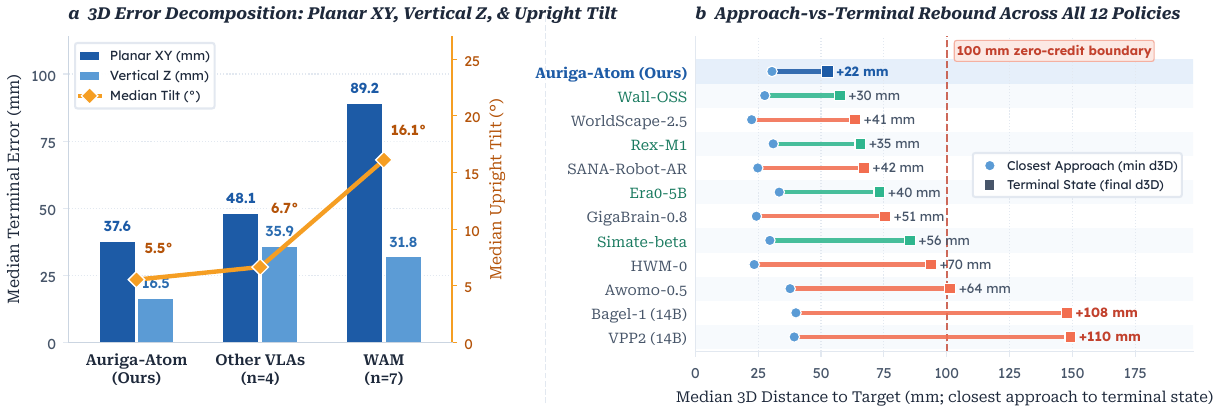}
    \caption{\textbf{3D spatial error decomposition and approach-versus-terminal rebound ($n=2,856$ trials).} (a)~Planar XY error (37.6--89.2\,mm) dominates vertical Z error (16.5--35.9\,mm), while \atom maintains the tightest upright tilt ($5.5^\circ$ vs.\ $6.7^\circ$--$16.1^\circ$). (b)~Every action model approaches within 22.4--40.0\,mm at closest approach, yet 14B Wan2.1 WAMs rebound $+108\text{--}110$\,mm before termination versus $+22$\,mm for \atom, motivating closed-form boundary refinement and System~2 routing on tight clearances.}
    \label{fig:spatial_decomp_ablation}
\end{figure}

\paragraph{1. Verb leakage, retreat blindness, and wrong-arm sweeps (D1, D3, D6a).}
Action models locate targets reliably (57.1\%--85.7\% first-contact grounding) yet collapse distinct verbs into a forward-grasp prior: \emph{close} leaks unintended forward approach in 46\%--79\% of rollouts, keeping \emph{close vs.\ grasp} exclusivity at 0.0\%--3.6\%, while commanded \emph{retreat} achieves 0.0\% backward motion across all 12 models (\cref{fig:d1_confusion}, \cref{app:bench_diagnostics}).
Matched same-state pairs (\cref{tab:family_sensitivity}) further expose an architectural split: three-line hierarchical prompts lift \atom by $+12.3$\,pp (to 63.2\%), whereas 8\,s preparation video aids WAMs ($+5.5$\,pp) via visual momentum while hurting VLA models ($-4.1$ to $-5.5$\,pp).
On contact primitives (\cref{fig:d3_d4_telemetry}), \atom leads grasp-lift (88.2\%), hold (46.4\%), and continuous contact (82.7\%), and keeps idle-arm drift to 6.6\,mm at p75 (4.7\,mm median) versus 223--226\,mm across external models due to wrong-arm sweeps—directly motivating deterministic idle-arm clamping in Interface~2 (\cref{sec:harness-supervision}).

\paragraph{2. Planar precision bottleneck and WAM terminal rebound (D2).}
Strict 8-step binary gating compresses 10 of 12 models below 3.5\%, whereas continuous scoring reveals \atom's lead at 31.23 (median 3D error 52.6\,mm, 0.00\% abort rate across 388 trials vs.\ 0.26\%--5.93\% for baselines) and sharpest advantage on coupled translation--rotation (\emph{offset-rotated}: 29.3 vs.\ 15.4--18.8; \cref{fig:spatial_deep,tab:spatial_diagnostics}, \cref{app:bench_diagnostics}).
Error decomposition (\cref{fig:spatial_decomp_ablation}) shows planar XY error (37.6--89.2\,mm) dominates vertical Z error (16.5--35.9\,mm), and while every model approaches within 22.4--40.0\,mm at closest approach, 14B Wan2.1 WAMs rebound $+108\text{--}110$\,mm before termination versus $+22$\,mm for \atom—motivating closed-form boundary refinement (\cref{sec:refiner}) and System~2 routing on tight clearances.

\paragraph{3. Compounding long-horizon decay and dual-arm asymmetry (D4, D6b).}
Across three seeds on zero-reset chains (\cref{fig:long_dual_funnels,tab:long_dual_breakdown}, \cref{app:bench_diagnostics}), \atom leads D4 overall ($43.19 \pm 3.91$) and in mean stage progress (56.4\% vs.\ 50.4\% for Wall-OSS; 76\%$\to$34\% Seed-0 survival vs.\ 23\% other VLAs and 12\% WAMs), whereas Wall-OSS retains a slight edge in three-seed full-chain completion (32.7\% vs.\ 30.0\%); every model collapses on \emph{Held Block} ($\approx 0\%$) due to the universal \emph{retreat} blind spot.
On active bimanual control (D6b), \atom leads at 35.93 ($+16.79$ over rank-2 GigaBrain-0.8 and $+19.65$ over Wall-OSS), excelling on \emph{asymmetric} cooperation (53.4 vs.\ 9.9 runner-up) where external models specialize narrowly on single modes while \emph{sync dual} caps every model at 7.3--12.2.

\begin{figure}[t]
    \centering
    \includegraphics[width=\textwidth]{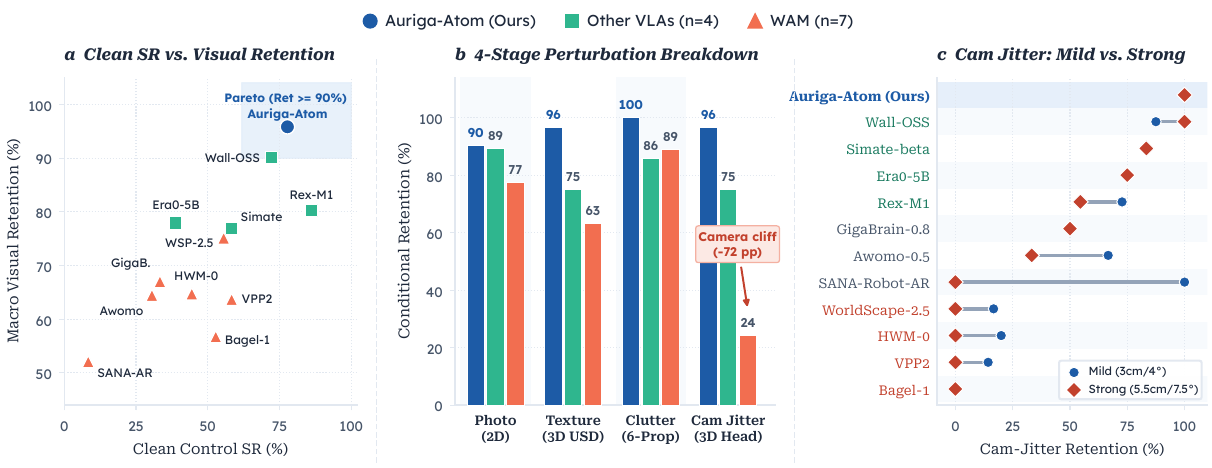}
    \caption{\textbf{Four-stage 3D/2D visual generalization across 12 action models (3-seed means in a--b; Seed~0 split in c).} (a)~Clean Control SR versus Macro Retention places \atom (95.8\% retention, 77.8\% clean) in the upper-right corner. (b)~Four-stage family breakdown exposes a 72\,pp camera-jitter gap separating \atom (96.5\%) from WAMs (24.1\%). (c)~Mild ($3\text{ cm}/4^\circ$) versus strong ($5.5\text{ cm}/7.5^\circ$) camera-jitter retention: four mainstream WAMs collapse to 0.0\% under strong jitter while \atom stays at ceiling.}
    \label{fig:v21_analysis}
\end{figure}

\paragraph{4. The 3D camera-jitter cliff separating VLA models and WAMs (D5).}
Across Track~IV's four zero-drift perturbation stages (3,888 three-seed trials; \cref{fig:v21_analysis}; perturbation grid, 12-model table, and exact-snapshot rollouts in \cref{fig:v21_grid,tab:visual_v21,fig:qual_filmstrips}, \cref{app:bench_diagnostics}), 3D head-camera jitter (3--5.5\,cm, $4^\circ$--$7.5^\circ$) produces the sharpest architectural divide.
\atom ranks first in Macro Joint SR ($74.54 \pm 4.66$), Macro Retention ($95.83 \pm 0.93$), 3D table textures (96.5\%), clutter (100.0\%), and 3D camera jitter (96.5\%, vs.\ 88.7\% for Wall-OSS), overtaking clean-SR leader Rex-M1-preview (86.1\% Clean Control SR, dropping to 68.86 Macro Joint SR at 80.2\% retention).
By contrast, pixel-predictive WAMs tolerate 2D photometric shifts (77.3\%) and clutter (89.0\%) yet drop by 53\,pp to 24.1\% under 3D camera jitter (a 72\,pp gap behind \atom, with Bagel-1, VPP2, HWM-0, and WorldScape-2.5 hitting 0.0\% under strong jitter).
Exact-snapshot rollouts are consistent with the hypothesis that pixel-predictive WAMs anchor imagined head-camera rollouts to canonical training viewpoints, whereas egocentric wrist-grounded VLA control remains invariant across head-camera extrinsic shifts.

RoboAtomic isolates what a frozen action model can execute from a given state.
A deliberative planner additionally decides which states the action model encounters and inherits the physical state it leaves behind; we next evaluate this complete closed-loop hierarchy.

\providecommand{\tname}[1]{\texttt{\small\detokenize{#1}}}
\providecommand{\tbd}{\textcolor{RoseAccent}{TBD}}
\providecommand{\method}{Auriga\xspace}
\providecommand{\atom}{Auriga-Atom\xspace}
\providecommand{\atomfull}{Auriga-Atom\xspace}
\providecommand{\Adm}{\mathcal{A}}

\section{System Evaluation}
\label{sec:exp}
\label{sec:experiments}

\subsection{Setup}
\label{sec:exp-setup}
\label{sec:harness-eval}

We evaluate \method alone and coupled with frozen System~1 action models on RoboDojo~\cite{robodojo2026} (42 tasks total; dual-arm ARX~X5, 250\,Hz physics, 25\,Hz control) across three fixed-denominator protocol slices (task lists in \cref{app:suites}):
(1)~\textbf{16-task active manipulation suite (\cref{sec:exp-main,sec:exp-pareto}):} 16 contact-rich tasks selected from RoboDojo's 42 tasks (7 Generalization, 3 Precision, 4 Long-Horizon, and 2 Open tasks $\times$ 50 official layouts = 800 aligned episodes/row; unscored episodes count as failures).
Intermediate turn-capped presets (M2, M4) are evaluated on the strictly paired \emph{Clean-API} $16{\times}5$ diagnostic slice ($N=80$ episodes under uniform API token accounting).
(2)~\textbf{10-task preset comparison sweep (\cref{sec:exp-ablation}):} 10 multi-stage bimanual tasks $\times$ 5 standard layouts ($N=50$/preset), with \texttt{l0}--\texttt{l1} (20 episodes) used for Judge calibration and \texttt{l2}--\texttt{l4} (30 episodes) held out; its historical reference presets are denoted R1--R5 to keep them distinct from the 16-task M1--M5 suite.
(3)~\textbf{45-episode planner substitution probe (\cref{sec:exp-scaling}):} matched episodes from an earlier 42-task $\times$ 5 sweep comparing \texttt{gpt-6.2-sol} and \texttt{gpt-6.3-astra} over frozen \atom with the 70k confidence head in logging-only mode (prior to online gating and braking).

Primary metrics are fixed-denominator completion rate (\emph{SR}), official graded process score (\emph{Score}, 0--100 on 16 tasks; 0--1 on 10-task and probe slices), total planner \emph{Tokens} (M/ep, including cached inputs), uncached input (+ supervisor) tokens (k/ep, governing marginal prefill compute), and mean planner requests per episode (\emph{Reqs}).
Alongside \atom, we evaluate four external action models beneath Interface~1—WALL-OSS-1.0-lite~\cite{xsquare2026walloss,xsquare2026robodojo}, Era0~\cite{robotera2026era0}, GigaBrain~\cite{gigaai2026gigabrain}, and WorldScape~\cite{manifold2026worldscape}—under the same conditioning, idle-arm clamping, and visual-supervisor harness using native chunk strides (10--24 steps; \cref{app:prompt_adapter}); confidence gating applies only to \atom because external models expose no confidence readout.
All \cref{tab:exp-main} rows run \texttt{gpt-6.2-sol} at high effort (180-response cap, simulation paused during deliberation).

\subsection{Main Results}
\label{sec:exp-main}

\begin{table}[!htbp]
\centering
\footnotesize
\caption{\textbf{Main closed-loop results on the 16-task RoboDojo benchmark (800 aligned episodes).}}
\label{tab:exp-main}
\setlength{\tabcolsep}{4.0pt}
\renewcommand{\arraystretch}{1.08}
\fitwidth{%
\begin{tabular}{@{}llrrrrrrrrrrr@{}}
\toprule
 & & \multicolumn{5}{c}{SR} & \multicolumn{5}{c}{Score} & \multicolumn{1}{c}{Tokens} \\
\cmidrule(lr){3-7}\cmidrule(lr){8-12}\cmidrule(l){13-13}
Method & Model & Gen. & Prec. & Long. & Open & All & Gen. & Prec. & Long. & Open & All & (M) \\
\midrule
\method (System~2 only) & \texttt{gpt-6.2-sol} & 56.29 & 62.67 & 47.50 & 10.00 & 49.50 & 58.87 & 73.53 & 55.08 & 17.60 & 55.51 & 2.76 \\
\method + WALL-OSS-1.0-lite & \texttt{gpt-6.2-sol} & \best{58.57} & 54.00 & \best{49.50} & 6.00 & 48.88 & \best{61.61} & 65.80 & 56.65 & 11.50 & 54.89 & 2.50 \\
\method + GigaBrain & \texttt{gpt-6.2-sol} & 53.14 & 55.33 & \best{49.50} & 10.00 & 47.25 & 56.47 & 68.00 & \best{56.90} & 18.70 & 54.02 & 2.65 \\
\method + WorldScape & \texttt{gpt-6.2-sol} & 56.86 & 58.00 & 48.50 & 9.00 & 49.00 & 60.43 & 69.53 & 54.65 & 14.85 & 54.99 & 2.57 \\
\method + Era0 & \texttt{gpt-6.2-sol} & 55.14 & 62.67 & 49.00 & 8.00 & 49.12 & 58.41 & 72.73 & 56.02 & 13.90 & 54.94 & 2.58 \\
\rowcolor{RowOurs}
\textbf{\method + \atom (ours)} & \texttt{gpt-6.2-sol} & 58.29 & \best{67.33} & 47.00 & \best{19.00} & \best{52.25} & 60.91 & \best{75.87} & 54.85 & \best{27.65} & \best{58.04} & \best{2.37} \\
\bottomrule
\end{tabular}}
\par\vspace{3pt}\noindent
\parbox{\linewidth}{\footnotesize\textit{Note.} SR (\%) and graded Score (0--100) across four capability dimensions (Gen.: 7 Generalization, Prec.: 3 Precision, Long.: 4 Long-Horizon, Open: 2 Open tasks), case-weighted average across all 800 episodes (All), and planner Tokens per episode (M). Model denotes the System~2 planner. SR and Score are computed over all 800 cases. An episode stopped before an official score counts as a failure in SR and takes the evaluator's process score at the stop in Score. The best value in each column is in bold.}
\end{table}

\Cref{tab:exp-main} shows that \method + \atom reaches \textbf{52.25\%} SR (418/800, Score \textbf{58.04}) at 2.37M total tokens—outperforming System~2 only (396/800, 49.50\%, Score 55.51, 2.76M; $+2.75$\,pp, 89 wins vs.\ 67 losses, McNemar $p=0.092$, $-14.1\%$ total tokens) and all four unscored external action models under the same conditioning and supervision harness (47.25\%--49.12\%, 2.50M--2.65M).
Aggregate accuracy masks a sharp split across physical regimes: delegating contact-rich skills lifts tasks such as \tname{make_toast} ($+8.0$\,pp, 30\% vs.\ 22\%, with lower token spend), whereas attaching uncalibrated external action models drops Precision SR by up to 8.67\,pp (62.67\% to 54.00\% with WALL-OSS, $-14.0$\,pp on \tname{deposit_coin}).
Auditing five failed episodes of \tname{plug_in_charger} (a Precision task outside the 16-task active suite) pinpoints the mechanism: the action model succeeded on all five opening grasps yet returned a 6-DoF grip misaligned with the socket axis in four of five cases, forcing repeated System~2 regrasps until timeout—directly motivating routing tight-clearance mating through $\Adm$ and returning explicit 6-DoF hand-back receipts (\cref{sec:harness-supervision}).

\subsection{Operating Presets and Pareto Envelope}
\label{sec:exp-pareto}

\begin{figure}[t]
  \centering
  \includegraphics[width=\textwidth]{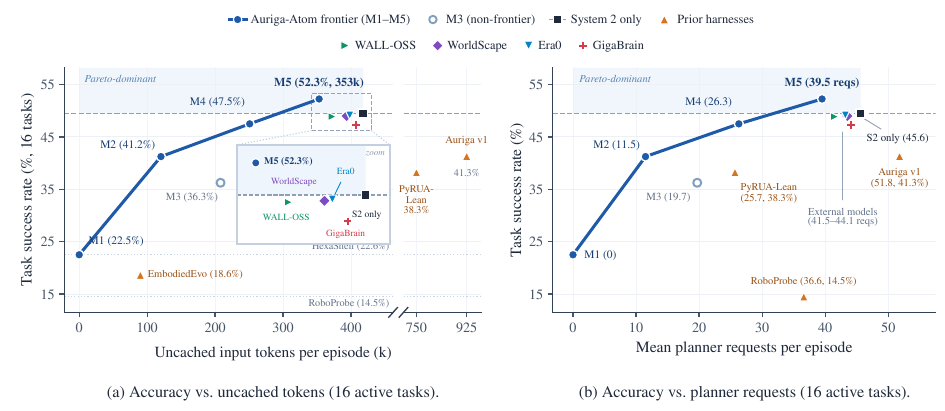}
  \caption{\textbf{Operating points on the 16 active RoboDojo manipulation tasks.}
  (a)~Task success rate versus per-episode uncached input (+ supervisor) tokens (broken axis separating 0--460k from prior 750k--925k single-loop harnesses on the same 16 tasks~\cite{auriga2026report}). Four non-dominated presets (M1, M2, M4, M5; $N{=}800$ for M1/M3/M5, $N{=}80$ Clean-API for M2/M4) form the observed upper Pareto envelope over frozen \atom, reaching 52.3\% at 353.1k versus 49.5\% at 417.8k for System~2 only and 47.3\%--49.1\% at 372.4k--407.2k for external action models.
  (b)~Task success rate versus mean System~2 planner requests per episode (0--39.5 requests for M1--M5 vs.\ 45.6 for System~2 only and 41.5--44.1 for external models).}
  \label{fig:pareto_frontier}
\end{figure}

Varying five harness presets (\cref{tab:mode_specs}) over frozen \atom weights maps the compute--accuracy trade-off across uncached prefill tokens and planner requests (\cref{fig:pareto_frontier,tab:pareto_main}; full 20-row table in \cref{tab:pareto_all}, \cref{app:pareto_full}).
Four non-dominated presets (M1, M2, M4, M5) form the observed upper Pareto envelope, while M3 (26-turn macro without fallback) lies below M2.
Without LLM inference, \textbf{M1} reaches 22.50\% (180/800, 0k tokens), matching HexaShell-Preview (22.62\%) and surpassing EmbodiedEvo (18.62\%) and RoboProbe (14.50\%).
Adding 14 medium-effort planner turns with L3 tail fallback (\textbf{M2}) lifts completion to 41.25\% (33/80 Clean-API) at 120.3k uncached tokens (11.5 requests).
Budgeted 26-turn macro (\textbf{M3}) achieves 36.25\% (290/800) at 208.0k ($-50.2\%$ vs.\ System~2 only), while 34-turn \texttt{v6.3} with L3 fallback (\textbf{M4}) reaches 47.50\% (38/80) at 250.9k—matching Clean-API System~2 only (47.50\% at 451.6k) at 44.4\% lower uncached cost.
At full budget, \textbf{M5 (\texttt{v6.3})} reaches \textbf{52.25\%} (418/800; converging with Clean-API 52.50\%, 42/80) at 353.1k uncached input (+ supervisor) tokens and 39.5 requests, cutting uncached cost by \textbf{15.5\%} and requests by \textbf{13.4\%} versus System~2 only; for broader historical context, the earlier single-loop \method~v1 harness (running \texttt{GPT-6-Astra} over $16{\times}150$ episodes~\cite{auriga2026report}) averaged 41.33\% at 925.1k uncached tokens and 51.8 requests on the same 16 tasks.

\begin{table}[t]
  \centering
  \footnotesize
  \caption{\textbf{Configuration parameters of the five \atom operating presets (M1--M5) on the 16-task suite.}}
  \label{tab:mode_specs}
  \setlength{\tabcolsep}{4.0pt}
  \renewcommand{\arraystretch}{1.08}
  \fitwidth{%
\begin{tabular}{@{}lllllll@{}}
    \toprule
    Preset & Planner \& Turn Cap & Prompt & Mem.\ $K$ & Call Cap / Stride & Judge Gate & Clamp \& Refiner \\
    \midrule
    M1 & None (0 turns) & L3 & 10 & Episode / 16 & Off & Off \\
    M2 & Med., 14-turn + L3 fb & L2$\to$L3 & 2 & Episode / 16 & On ($\tau{=}0.25$) & Brake ($m{=}4$) \\
    M3 & Med., 26-turn cap & L2 & 10 & Episode / 16 & Off & Off \\
    M4 & High, 34-turn + L3 fb & L1 (L3/L2/L1) & 2 + flush & 144 (+72) / 24, 14 & 3k MC (0.28/0.48) + L3 rescue & Prefix lock + align/brake \\
    M5 & High, full budget & L1 (L3/L2/L1) & 2 + flush & 144 (+72) / 24, 14 & 3k MC (0.28/0.48) + L3 rescue & Prefix lock + align/brake \\
    \bottomrule
  \end{tabular}}
  \par\vspace{3pt}\noindent
  \parbox{\linewidth}{\footnotesize\textit{Note.} M4 and M5 share the \texttt{v6.3} supervision stack (chunk-0 counterfactual L3-omission confidence rescue at $p \ge 0.34$, two-strike zero-progress circuit breaker, and two-strike sequence monitor); M4 caps planner turns at 34 and delegates tail steps to autonomous L3 continuation.}
\end{table}

\begin{table}[t]
  \centering
  \footnotesize
  \caption{\textbf{Operating presets (M1--M5) versus System~2 only and prior single-loop harnesses on the 16 active tasks.}}
  \label{tab:pareto_main}
  \setlength{\tabcolsep}{6.0pt}
  \renewcommand{\arraystretch}{1.08}
  \fitwidth{%
\begin{tabular}{@{}llrrrrrr@{}}
    \toprule
    Configuration & Suite ($N$) & SR (\%) & Passes & Uncached (k) & $\Delta$ Unc. & Total (M) & Reqs \\
    \midrule
    M1$^{\dagger}$: Autonomous L3 (0-LLM) & $16{\times}50$ (800) & 22.50 & 180/800 & 0.0 & $-100.0\%$ & 0.00 & 0.0 \\
    M2$^{\dagger}$: 14-turn Macro + L3 fb & $16{\times}5$ (80) & 41.25 & 33/80 & 120.3 & $-71.2\%$ & 0.45 & 11.5 \\
    M3: 26-turn Macro & $16{\times}50$ (800) & 36.25 & 290/800 & 208.0 & $-50.2\%$ & 0.85 & 19.7 \\
    M4$^{\dagger}$: 34-turn \texttt{v6.3} + L3 fb & $16{\times}5$ (80) & 47.50 & 38/80 & 250.9 & $-39.9\%$ & 1.44 & 26.3 \\
    \rowcolor{RowOurs}
    \textbf{M5$^{\dagger}$: Full \texttt{v6.3} Atomic Synergy} & $16{\times}50$ (800) & \best{52.25} & \best{418/800} & 353.1 & $-15.5\%$ & 2.37 & 39.5 \\
    \midrule
    \method (System~2 only, \cref{tab:exp-main}) & $16{\times}50$ (800) & 49.50 & 396/800 & 417.8 & 0.0\% & 2.76 & 45.6 \\
    \method~v1 (\texttt{GPT-6-Astra}, high)~\cite{auriga2026report} & $16{\times}150$ & 41.33 & -- & 925.1 & $+121.4\%$ & 6.26 & 51.8 \\
    PyRUA-Lean (\texttt{GPT-6-Astra}, high)~\cite{auriga2026report} & $16{\times}150$ & 38.25 & -- & 750.0$^{\ast}$ & -- & 0.75 & 25.7 \\
    \bottomrule
  \end{tabular}}
  \par\vspace{3pt}\noindent
  \parbox{\linewidth}{\footnotesize\textit{Note.} $^{\dagger}$Non-dominated presets forming the observed upper Pareto envelope in \cref{fig:pareto_frontier}; the shaded row highlights our flagship full-budget preset (M5). $\Delta$ Unc.\ is relative to 800-episode System~2 only (417.8k). External action models (372.4k--407.2k, 41.5--44.1 reqs), Clean-API controls, earlier \texttt{v5}, and remaining prior harnesses appear in \cref{tab:pareto_all} (\cref{app:pareto_full}). $^{\ast}$PyRUA-Lean reports total input tokens.}
\end{table}

\paragraph{Control allocation across the 800 episodes.}
Stratifying the 800-episode \texttt{v6.3} run by whether System~1 actually executed physical steps (\cref{tab:pareto_pertask}, \cref{app:pertask}) reveals a central systems finding.
On the 254 episodes where \atom executes physical steps (12.8\% aggregate step share), \method + \atom matches System~2 only in completion (189/254 vs.\ 189/254, 74.4\%) while cutting per-task uncached input+output tokens by 21\%--43\% on high-duty contact tasks (\tname{put_bottles_into_dustbin}: 64\% duty, 141k vs.\ 247k; \tname{stack_bowls}: 50.2\% duty, 214k vs.\ 311k; \tname{classify_objects}: 51.9\% duty, 100\% SR, 169k vs.\ 226k).
All 22 net additional completions occur on the remaining 546 episodes in which \atom executes zero physical steps (229/546, 41.9\%, vs.\ 207/546, 37.9\% for System~2 only), where per-task billed uncached tokens also drop (360k vs.\ 434k across all 16 tasks, $-17\%$).
Because this split stratifies post hoc by realized routing—encompassing both zero-step gate rejections and episodes where the planner never delegated—it is a descriptive decomposition rather than a single-mechanism ablation; paired with the Precision drops of unscored external models in \cref{tab:exp-main}, it confirms that selectively withholding harmful delegations is as consequential as executing helpful ones.

\subsection{Preset Comparisons and Planner Substitution}
\label{sec:exp-ablation}
\label{sec:exp-scaling}

\begin{figure}[t]
  \centering
  \includegraphics[trim=28 0 6 0, clip, width=\textwidth]{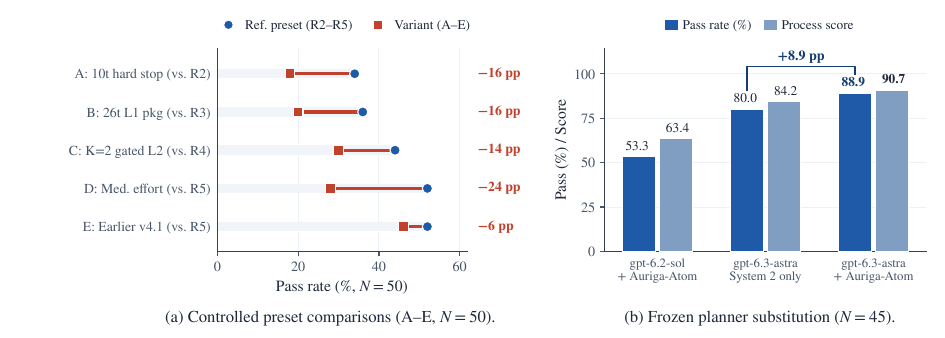}
  \caption{\textbf{Multi-factor preset comparisons and independent planner substitution probe.}
  (a)~Paired pass-rate differences for preset variants A--E ($N = 50$ aligned episodes on the 10-task sweep) against historical reference presets R2--R5 (\cref{tab:harness_ablation}, \cref{app:pareto_full}).
  (b)~Separate gate-disabled planner substitution probe ($N = 45$ matched episodes; \cref{tab:planner_scaling}, \cref{app:pareto_full}) comparing \texttt{gpt-6.2-sol} and \texttt{gpt-6.3-astra} over unchanged \atom weights.}
  \label{fig:ablations_scaling}
\end{figure}

\paragraph{Design lessons from preset comparisons (A--E, \cref{fig:ablations_scaling}a).}
Five paired preset comparisons on the 10-task sweep ($N=50$; full metrics and held-out \texttt{l2}--\texttt{l4} split in \cref{tab:harness_ablation}, \cref{app:pareto_full}) compare realistic multi-factor preset bundles rather than single-variable ablations:
(A)~\emph{Turn-capped fallback:} halting a 10-turn low-effort L2 preset without L3 continuation, gating, or braking drops pass rate to 18.0\% (below zero-LLM R1 at 22.0\%), whereas R2 (14 medium-effort turns + L3 fallback) recovers $+16.0$\,pp ($p=0.021$) at lower prefill cost (102.8k vs.\ 124.2k).
(B)~\emph{Granularity--budget fit:} under a 26-turn cap, fine-grained L1 slicing ($K=2$, stride 24) exhausts turns early (20.0\% vs.\ 36.0\% for L2 macro R3, $p=0.057$).
(C)~\emph{Macro memory vs.\ gating:} replacing uninterrupted $K=10$ L2 macro (R4) with a $K=2$ flushed, gated, braked L2 bundle drops passes from 44.0\% to 30.0\% ($p=0.118$) while raising uncached tokens (404.7k to 458.8k), reflecting memory truncation rather than the 3 rare gate rejections.
(D)~\emph{Planner effort:} lowering System~2 from high to medium effort with self-briefing disabled saves only 9.5\% uncached tokens while losing 24.0\,pp (52.0\% to 28.0\%, $p=0.0075$).
(E)~\emph{Calibrated MC-3k stack vs.\ legacy \texttt{v4.1}:} moving from \texttt{v4.1} to \texttt{v5} (R5) shifts interception from takeovers (20$\to$13) to zero-step rejections (2$\to$17) and cuts uncached tokens by 27.3\% (681.1k to 494.9k), while pass rate moves modestly (46.0\% to 52.0\%, $p=0.648$) at matched mean score (0.649 vs.\ 0.645) and longer wall-clock time (1,488\,s vs.\ 1,147\,s).

\paragraph{Weight-decoupled planner substitution (\cref{fig:ablations_scaling}b).}
On 45 matched episodes from the earlier gate-disabled sweep with frozen \atom weights (\cref{tab:planner_scaling}, \cref{app:pareto_full}), upgrading System~2 from \texttt{gpt-6.2-sol} to \texttt{gpt-6.3-astra} lifts coupled completion by $+35.6$\,pp from 24/45 (53.3\%, Score 0.634) to 40/45 (88.9\%, Score 0.907) while cutting total tokens by 44.7\% (4.41M to 2.44M).
Holding \texttt{gpt-6.3-astra} fixed, delegating to frozen \atom adds $+8.9$\,pp over System~2 alone (36/45, 80.0\%, Score 0.842; $+9.9\%$ total tokens without active gating).
Logged telemetry shows fewer low-confidence entries ($q_0 < 0.5$: 19.0\% to 12.7\%, 11/58 to 7/55 calls) and higher first-score takeover AUROC (0.658 to 0.775); these shifts are consistent with stronger planners setting up cleaner preconditions for a frozen action model, though with one round of 45 episodes they remain within round-to-round variation.

\section{Related Work}
\label{sec:related_work}

Our work sits at the intersection of four research threads: generalist action models, hierarchical dual-system control, inference-time trajectory refinement and runtime monitoring, and diagnostic manipulation benchmarks.

\paragraph{Generalist action models.}
Action models for robot manipulation vary along two largely independent axes: backbone representation (language-free visuomotor backbones, pretrained vision-language-action backbones, or video-prediction world-model backbones) and action-head parameterization (diffusion, flow matching, or autoregressive token decoding).
Early action-chunking controllers such as Diffusion Policy~\cite{chi2023diffusion} and ACT~\cite{zhao2023aloha} established that predicting short action trajectories reduces compounding error and captures multimodal bimanual demonstrations.
Scaling this paradigm onto pretrained vision-language backbones produced generalist VLA models including RT-2~\cite{brohan2023rt2}, OpenVLA~\cite{kim2024openvla}, $\pi_0$~\cite{black2024pi0}, $\pi_{0.5}$~\cite{black2025pi05}, Gemini Robotics~\cite{geminirobotics2025}, WALL-OSS~\cite{xsquare2026walloss,xsquare2026robodojo}, Rex-M1-preview~\cite{ftlab2026rexm1}, Simate-beta~\cite{simate2026simate}, and Era0~\cite{robotera2026era0}, pairing multimodal representations with flow-matching~\cite{lipman2023flow} or autoregressive action heads.
OpenVLA-OFT~\cite{kim2025openvlaoft} further improved single-model throughput and accuracy by replacing sequential autoregressive action decoding with parallel continuous chunk prediction and feature modulation.
In parallel, video-conditioned world action models (WAMs) such as WorldScape~\cite{manifold2026worldscape}, Awomo-0.5~\cite{awomo2026awomo05}, VPP2~\cite{vpp2_2026}, HWM-0~\cite{horizon2026hwm0}, Bagel-1~\cite{bagel2026bagel1}, GigaBrain~\cite{gigaai2026gigabrain}, and SANA-Robot~\cite{nvlabs2026sanarobot} jointly predict future visual frames and motor actions.
Our diagnostic profiling (\cref{sec:benchmark}) shows that while both VLA models and WAMs achieve fluent local contact, global-view WAMs degrade sharply under 3D head-camera viewpoint shifts, and standalone reactive action models struggle with open-gripper stopping and tight 6-DoF placement tolerances.
Rather than forcing one network to solve every regime inside shared weights, \atom (\cref{sec:action_model}) pairs a vision-language context backbone with a flow-matching action expert trained on three-level bimanual atomic decompositions to operate beneath the \method deliberative harness.

\paragraph{Hierarchical embodied control and inference efficiency.}
Decoupling high-level semantic planning from low-level motor execution has a long tradition in robotics.
Early frameworks such as SayCan~\cite{ahn2022saycan}, Code as Policies~\cite{liang2023code}, and PaLM-E~\cite{driess2023palme} paired language or multimodal planners with libraries of scripted or learned skills.
Modern dual-system foundation models, including GR00T~N1~\cite{nvidia2025groot}, $\pi_{0.5}$~\cite{black2025pi05}, and Gemini Robotics~\cite{geminirobotics2025}, couple a vision-language reasoning backbone with a diffusion or flow-matching action expert through joint co-training or end-to-end distillation, increasing the cost of substituting either backbone independently.
Closely related to our two-tier separation, Hi~Robot~\cite{shi2025hirobot} pairs a high-level VLM planner with a low-level $\pi_0$ action model to follow open-ended instructions and mid-execution feedback.
However, Hi~Robot fine-tunes its high-level VLM on task-specific synthetic interaction data, passes only natural-language subgoals without a 3D metric contact channel or geometric inverse-kinematics bypass, and identifies the absence of persistent episodic memory as a high-level limitation.
Conversely, single-loop deliberative harnesses such as the original \method system~\cite{auriga2026report} enable frozen vision-language models to measure 3D geometry, preview trajectories, and verify task states through tools, yet incur heavy prefill token and latency costs on multi-stage rollouts.
Recent frontier model reports such as DeepSeek-V4.1-Flash~\cite{deepseek2026v41flash} and Qwen3.8-Next~\cite{qwen2026qwen38next} reduce long-context agent cost at the model level through KV-cache compression, hybrid sparse attention, and controllable reasoning effort, while OpenVLA-OFT~\cite{kim2025openvlaoft} accelerates single-model action decoding.
Our extended \method architecture addresses control allocation and inference efficiency at the system-interface level (\cref{sec:harness}): four functional layers and three weight-decoupled interfaces compose frozen tool-using planners with frozen action models via a 3D contact anchor $\xstar$, chunk-prefix passive-arm clamping, optional post-hoc risk gating, and closed-form hand-back refinement.
This boundary supports zero-shot substitution of unscored external action models (\cref{sec:exp-pareto}), zero-retraining planner upgrades (\cref{sec:exp-scaling}), and discrete operating presets spanning autonomous rollout to selective atomic delegation.

\paragraph{Trajectory refinement and monitoring.}
Safeguarding or adapting frozen action models at inference time has been pursued along geometric and risk-monitoring axes.
On the geometric axis, Affordance Field Intervention (AFI)~\cite{xu2025afi} detects memorized motion traps, rolls back the manipulator, and resamples action-model proposals against a 3D affordance field, while GeoRefiner~\cite{chen2026georefiner} trains a learned residual corrector conditioned on geometric features.
Our Trajectory Refiner (\cref{sec:refiner}) instantiates Interface~3 directly in action space as a parameter-free, closed-form operator grounded in System~2's measured 3D contact point $\xstar$, paired with smooth exit deceleration that requires zero additional action-model queries.
On the monitoring axis, JiL~\cite{jil} introduced calibrated value estimation over world action model rollouts using last-step replay and temporal-difference targets~\cite{sutton1988learning} to trigger System~2 takeover.
Building on JiL's value-estimation formulation and post-hoc calibration~\cite{guo2017calibration}, our architecture isolates risk prediction behind a decoupled scalar hook $p_t \in [0,1]$ in Interface~2 (\cref{sec:confidence}), combined with cost-derived admission gating, two-gear replanning horizons, deterministic idle-arm locks, and stateless sequence-level visual supervision.

\paragraph{Manipulation benchmarks.}
Simulation suites have steadily expanded how generalist action models are evaluated.
RLBench~\cite{james2020rlbench}, CALVIN~\cite{mees2022calvin}, and LIBERO~\cite{liu2023libero} established multi-task and sequential testing, while ManiSkill3~\cite{tao2025maniskill3} and RoboCasa~\cite{nasiriany2024robocasa} scaled parallelized physics and scene diversity.
SIMPLER~\cite{li2024simpler}, The Colosseum~\cite{pumacay2024colosseum}, and GEMBench~\cite{garcia2025gembench} formalized visual perturbation and sim-to-real transfer, and RoboTwin~2.0~\cite{chen2026robotwin2}, RoboEval~\cite{wang2026roboeval}, and RoboDojo~\cite{robodojo2026} extended evaluation to generalist bimanual tasks.
RoboAtomic (\cref{sec:benchmark}) complements episode-level suites with a physics-verified six-dimensional diagnostic protocol isolating same-state counterfactual verb control, continuous 6-DoF precision, contact stability, zero-reset multi-stage decay, zero-drift 3D camera shifts, and idle-versus-active bimanual kinematics.

\section{Conclusion}
\label{sec:conclusion}

We extended the \textbf{\method} deliberative harness into a four-layer hierarchical control architecture that composes a frozen vision-language planner (System~2) with a frozen action model (System~1) for simulated bimanual manipulation through three weight-decoupled interfaces.
Across standalone RoboAtomic profiling (where \atom ranks first across 12 generalist action models at 45.97) and 800-episode closed-loop RoboDojo evaluations (52.3\% completion at 14.1\% fewer total tokens and 15.5\% fewer uncached tokens than System~2 alone), one core system lesson emerges: the relevant unit of comparison is the planner, action model, and hand-back contract together.
Uncalibrated delegation degrades tight-clearance precision when locally successful grasps leave incompatible 6-DoF hand-back poses, whereas selective atomic routing, deterministic idle-arm clamping, boundary refinement, and calibrated supervision let \method + \atom match System~2 accuracy on actively delegated episodes at substantial token savings while concentrating net completion gains where the planner retains direct geometric control.
Because planner and action-model weights remain decoupled, five presets over frozen weights span zero-LLM autonomy to full atomic synergy, and upgrading the frozen planner transfers directly without retraining \atom.

\paragraph{Limitations and future work.}
Several physical and systems boundaries remain open.
First, all benchmarks are conducted in deterministic physics simulation with paused deliberation; physical dual-arm platforms introduce actuator latency, joint compliance, unmodeled friction, non-paused observation staleness, and continuous force/velocity safety limits.
Second, while planner upgrades and unscored action-model swaps require zero retraining, enabling the optional white-box Judge for a new action-model checkpoint requires fitting its 8.15M readout on frozen rollouts and calibrating prompt-shift constants.
Third, simultaneous tightly coupled bimanual contact remains challenging across every tested model, motivating richer cross-arm feedback during actuation.
Finally, transmitting only a 3D contact point $\xstar$ leaves object-in-gripper orientation unconstrained; modeling full 6-DoF object-to-gripper hand-back states is a direct path toward eliminating regrasp overhead on precision assembly.

\par\addvspace{1.5\baselineskip}
\noindent\begin{minipage}{\linewidth}
\section*{Author List}
\phantomsection
\addcontentsline{toc}{section}{Author List}
\small
\noindent{\sffamily\bfseries\color{seheading}Contributors}\\*[1pt]
Chengcheng Wang, Yuheng Shi, Jinjing Zhao, Yutong Wang, Siyu Xu, Chenghao Xia, Yuechuan Ma, Wenbo Wang, Yanxiang Ma, Zijian Wang, Minjing Dong, Xiu Su

\vspace{2pt}\nopagebreak
\noindent{\sffamily\bfseries\color{seheading}Project Leads}\\*[1pt]
Yunke Wang, Chengbin Du, Tao Huang, Jianyuan Guo, Chang Xu
\end{minipage}

\clearpage
\bibliographystyle{plainnat}
\bibliography{references}

\clearpage
\appendix
\crefalias{section}{appendix}
\crefalias{subsection}{subappendix}
\crefalias{subsubsection}{subsubappendix}
\counterwithin{figure}{section}
\counterwithin{table}{section}
\section{Interface Specifications}
\label{app:interfaces}

This appendix consolidates the default system hyperparameters, logical field-level interface contracts, deterministic kinematic guards, and cross-model prompt-adaptation rules for the \method hierarchical architecture (\cref{sec:harness}).
Whereas \cref{app:if1,app:if2,app:if3} specify the backend-agnostic logical schema, our reference WebSocket implementation serializes these fields across \code{state}, \code{sub\_tasks}, \code{atom\_task}, \code{atom\_memory\_v1}, and \code{atom\_l2\_mc\_v1} payloads (\cref{app:confidence_impl}).

\subsection{Control Layer Contracts and Default System Hyperparameters}
\label{app:hyperparams}

\Cref{tab:arch_overview} summarizes runtime ownership across the four control layers of \cref{fig:teaser}a (\cref{sec:harness-handover}), and \cref{tab:app_hyperparams} lists concrete default parameter values referenced symbolically across Interfaces~1--3.

\begin{table}[!htbp]
  \centering
  \footnotesize
  \caption{\textbf{Four-layer runtime control hierarchy of the \method architecture.}}
  \label{tab:arch_overview}
  \setlength{\tabcolsep}{4.5pt}
  \renewcommand{\arraystretch}{1.12}
  \fitwidth{%
\begin{tabular}{@{}lllll@{}}
    \toprule
    Control layer & Horizon & Owner & State / representation & Boundary signal \\
    \midrule
    Planning & Episode & Planner $\pi_\theta$ & Task $g$, plan $P_t$, evidence $E_t$ & Request $h_t$ or $\Adm$ call \\
    Delegation \& Supervision & Subtask / call & Operator $\Handover$ & Prompt tuple, budget, anchor $\xstar$ & Receipt $r_t$, image $o_{t+1}$ \\
    Action Generation & Chunk / event & Event loop, $\PolicyS$ & \Lthree/\Ltwo/\Lone\ prompt, arm mask & 32-step chunk $A_t$, event \\
    Actuation & 25\,Hz step & Idle-arm lock, $\RefOp$, IK & Ego-centric poses, wrist views & Joint targets \\
    \bottomrule
  \end{tabular}}
  \par\vspace{3pt}\noindent
  \parbox{\linewidth}{\footnotesize\textit{Note.} Control layers specify runtime ownership and cadence, whereas \Lthree/\Ltwo/\Lone\ denote the instruction levels passed to $\PolicyS$ (\cref{sec:atom-levels}). Planner and action-model weights remain decoupled.}
\end{table}

\begin{table}[!htbp]
  \centering
  \footnotesize
  \caption{\textbf{Default system configuration and protocol hyperparameters.}}
  \label{tab:app_hyperparams}
  \setlength{\tabcolsep}{6.5pt}
  \renewcommand{\arraystretch}{1.12}
  \fitwidth{%
\begin{tabular}{@{}llll@{}}
    \toprule
    Module & Parameter & Symbol & Default Value \\
    \midrule
    Simulation & Physics \& control clock & -- & 250\,Hz PhysX (4\,ms), 25\,Hz control (10 substeps) \\
    & Action chunk shape & $H \times d_a$ & $32 \times 26$ (20 active + 6 pad) \\
    & Preset turn caps & -- & 14 (M2), 26 (M3), 34 (M4), 180 (M5 full) \\
    \midrule
    Interface~1 & Dual-wrist RGB resolution & -- & $2 \times 448^2$ pixels \\
    & Recent visual history rate & -- & 25\,Hz sliding window \\
    & Episodic memory keyframes & $K$ & 10 (M1/M3), 2 (M2/M4/M5) \\
    & Call budget / Judge cap & $b_{\mathrm{call}}$ & 144 steps (M4/M5) / 500-step cap \\
    & Protected recovery reserve & $b_{\mathrm{res}}$ & $\lceil 0.20 \times \text{remaining steps at entry}\rceil$ \\
    \midrule
    Interface~2 & Token breakeven ($G, C$) & $p^\star_{\mathrm{tok}}$ & 0.196 ($G{=}1.654$M, $C{=}0.404$M) \\
    & Admission threshold & $\tau_{\mathrm{admit}}$ & 0.28 (L1 M4/M5), 0.25 (L2 M2) \\
    & Soft-warning edge & $\tau_{\mathrm{warn}}$ & 0.48 ($T{=}3.171, \beta{=}-1.7285$) \\
    & Execution prefix horizons & $H_{\mathrm{exec}}$ & 16 (M1--M3); 14 or 24 (M4--M5 two-gear) \\
    & Budget extension & -- & $1.5\times$ (144 to 216), hazard $<0.18$ \\
    & Keyframe supervisor triggers & -- & $\Delta p_t \ge 0.25$, hazard $\ge 0.22$, 3-chunk cap \\
    & Holding-state jaw guard & -- & Aperture $< 0.071$\,m or cmd $\le 0.80$ \\
    & Empty-grasp lift retry & -- & $+3.5$\,cm vertical lift \\
    & Judge latency overhead & -- & $\approx 6.3$\,ms per chunk \\
    \midrule
    Interface~3 & Alignment trust region & $\rho$ & 2\,cm \\
    & Alignment intent gate & $\varepsilon$ & 5\,cm \\
    & Hand-back deceleration tail & $m$ & 4 control steps \\
    \bottomrule
  \end{tabular}}
  \par\vspace{3pt}\noindent
  \parbox{\linewidth}{\footnotesize\textit{Note.} Concrete runtime constants referenced symbolically across Interfaces~1--3 and the simulation environment in \cref{sec:harness}.}
\end{table}

\subsection{Interface~1 Schema}
\label{app:if1}

\Cref{tab:app_if1_schema} specifies the downward request packet and upward action and telemetry payload exchanged at each replanning step inside $\Handover(s_t, h_t)$.

\begin{table}[!htbp]
  \centering
  \footnotesize
  \caption{\textbf{Interface~1 payload schema between the harness and System~1 action model.}}
  \label{tab:app_if1_schema}
  \setlength{\tabcolsep}{4.2pt}
  \renewcommand{\arraystretch}{1.13}
  \fitwidth{%
\begin{tabular}{@{} >{\raggedright\arraybackslash}p{3.75cm} l >{\raggedright\arraybackslash}p{2.9cm} >{\raggedright\arraybackslash}p{6.8cm} @{}}
    \toprule
    Field Identifier & Dir. & Type / Shape & Contract \\
    \midrule
    \code{task\_level\_3} & Down & \code{string} (opt.) & Global episode goal $g$, omitted on symbolic tasks where episode text omits target appearance. \\
    \code{subtask\_level\_2} & Down & \code{string} & Appearance-grounded subtask specifying object and destination (matches L2 supervision unit). \\
    \code{atomic\_cmds\_l1} & Down & \code{list[ArmCmd]} & Ordered per-arm primitives (grasp, place, keep still) paired with terminal gripper events. \\
    \code{visual\_frames\_rgb} & Down & Head + $2\times 448^2$ & Synchronized head-camera view and high-resolution dual-wrist views at observation time. \\
    \code{proprio\_body\_ee} & Down & Body EE + jaw & Current left and right 6-DoF end-effector poses and jaw openings in ego-centric coordinates. \\
    \code{episodic\_memory} & Down & 25\,Hz + $K$ keys & Sliding short-horizon head frames plus $K$ start-of-motion keyframes ($K = 10$ in M1/M3; $K = 2$ in M2/M4/M5). \\
    \code{memory\_epoch\_id} & Down & \code{uint64} & Monotonic scene counter incremented to flush stale action-model history after any $\Adm$ edit (active in M4/M5 and Variant~C). \\
    \code{active\_arm\_mask} & Down & \code{bool[2]} & Declares active versus passive arms for the active L1 atom, clamped across dispatched chunk prefixes by Interface~2. \\
    \code{step\_budget\_call} & Down & \code{uint32} & Remaining control steps in the active call ($b_{\mathrm{call}}$, base 144 in M4/M5, capped at 500 for Judge input). \\
    \code{episode\_reserve} & Down & \code{uint32} & Protected step reserve ($\lceil 0.20 \times \text{remaining steps at call entry}\rceil$) held back for System~2 recovery. \\
    \code{contact\_anchor\_3d} & Down & $\xstar \in \mathbb{R}^3$ (opt.) & Measured 3D grasp point from System~2, forwarded to Interface~3 without altering weights. \\
    \midrule
    \code{action\_chunk} & Up & $\mathbb{R}^{32\times 26}$ & Continuous 32-step bimanual trajectory (20 active channels + 6 padding) in end-effector frame. \\
    \code{raw\_confidence\_q} & Up & $q_t \in [0,1]$ (opt.) & Same-forward read-only subtask completion probability, omitted cleanly by external action models. \\
    \code{flow\_velocity\_cv} & Up & \code{float} (opt.) & Coefficient of variation of the flow-matching velocity along the Euler solve for diagnostics. \\
    \bottomrule
  \end{tabular}}
  \par\vspace{3pt}\noindent
  \parbox{\linewidth}{\footnotesize\textit{Note.} Downward packets transmit hierarchical intent, synchronized observations, epoch-managed visual memory, and step budgets. Upward packets return continuous bimanual action chunks and optional telemetry.}
\end{table}

\paragraph{Memory-epoch protocol.}
Incrementing \code{memory\_epoch\_id} after any $\Adm$ call (\cref{eq:harness-physical}) instructs the action-model server to drop cached frames from prior epochs, while uninterrupted L2 delegations retain up to $K = 10$ start-of-motion keyframes in \code{episodic\_memory}.

\subsection{Interface~2 Schema}
\label{app:if2}

\Cref{tab:app_if2_guards} specifies the runtime guard thresholds and supervision contracts for Interface~2.

\begin{table}[!htbp]
  \centering
  \footnotesize
  \caption{\textbf{Interface~2 runtime guards and default supervision thresholds.}}
  \label{tab:app_if2_guards}
  \setlength{\tabcolsep}{4.2pt}
  \renewcommand{\arraystretch}{1.08}
  \fitwidth{%
\begin{tabular}{@{} >{\raggedright\arraybackslash}p{3.4cm} >{\raggedright\arraybackslash}p{3.5cm} >{\raggedright\arraybackslash}p{7.8cm} @{}}
    \toprule
    Mechanism & Default Setting & Runtime Contract \\
    \midrule
    Idle-arm prefix clamp & Active when mask is 0 & Overwrites passive-arm Cartesian and jaw targets across dispatched chunk prefixes with measured entry pose (not reapplied during the 4-step braking tail in the evaluated implementation). \\
    Holding-state guard & Aperture $< 0.071$\,m or cmd $\le 0.80$ & Prevents unlocking, reassigning, or passively releasing an arm carrying or commanded to hold an object. \\
    Arm arbitration & Zero-step pre-check & Resolves ambiguous single-arm assignments before motion without spending simulator steps. \\
    Empty-grasp retry & $+3.5$\,cm vertical lift & After a verified empty closure, commands a bounded vertical lift and jaw reopen to retry. \\
    Admission gate & $\conf(h_t) < \confmin_{\mathrm{admit}} = 0.28$ & Evaluated on the first chunk using calibrated $p_0$. Rejects at zero physical steps. \\
    Two-gear horizon & $H_{\mathrm{exec}} \in \{14, 24\}$ ($\tau_{\mathrm{warn}} = 0.48$) & Post-admission (M5): runs 14-step prefix on soft warning or $p_j < 0.48$, and 24-step prefix when $p_j \ge 0.48$. \\
    Budget extension & $1.5\times$ once (144 to 216) & Allowed only when $p_j \ge 0.48$, hazard $< 0.18$, zero stalls, and the 20\% entry reserve remains intact. \\
    Visual supervisor & Every chunk or adaptive & Stateless VLM checks sampled execution keyframes (up to 6 per chunk) + $h_t$. Adaptive mode wakes on hazards or every 3 chunks. \\
    Post-takeover routing & Per-category lockout & After takeover, System~2 finishes the subtask via $\Adm$ and handles similar subtasks itself. \\
    \bottomrule
  \end{tabular}}
  \par\vspace{3pt}\noindent
  \parbox{\linewidth}{\footnotesize\textit{Note.} Thresholds derive from physical measurements or paired rollout costs (\cref{sec:harness-supervision}) and stay decoupled from frozen action-model weights.}
\end{table}

\paragraph{Hand-back receipt.}
Every invocation of $\Handover(s_t, h_t)$ returns a standardized receipt $r_t$ recorded in $E_{t+1}$ with five fields:
\begin{itemize}[leftmargin=1.5em,itemsep=2pt,topsep=3pt]
  \item \code{status} $\in \{\code{completed}, \code{rejected}, \code{takeover}, \code{budget\_exhausted}, \code{guard\_halt}\}$ and machine-readable \code{stop\_reason}.
  \item \code{steps\_used} (zero on admission rejection) and remaining global episode step budget.
  \item \code{gripper\_aperture} (left and right openings in meters) and \code{ee\_poses\_6dof} (measured 6-DoF end-effector poses in workspace coordinates) so System~2 can check downstream pose compatibility before planning later stages.
  \item \code{conf\_trace}: initial, minimum, and final raw ($q_t$) and calibrated ($p_t$) scores alongside $\confmin_{\mathrm{admit}}$ (omitted when running an external action model without confidence output).
  \item \code{guard\_events}: structured log of idle-arm locks, holding-guard engagements, empty-grasp retries, boundary alignments, hand-back braking, and supervisor verdicts.
\end{itemize}

\subsection{Interface~3 Specification}
\label{app:if3}

\Cref{tab:app_if3_ops} summarizes the activation gates and closed-form contracts of Interface~3 (\cref{sec:refiner}).

\begin{table}[!htbp]
  \centering
  \footnotesize
  \caption{\textbf{Interface~3 closed-form boundary operators between action model and controller.}}
  \label{tab:app_if3_ops}
  \setlength{\tabcolsep}{4.2pt}
  \renewcommand{\arraystretch}{1.10}
  \fitwidth{%
\begin{tabular}{@{} >{\raggedright\arraybackslash}p{3.4cm} >{\raggedright\arraybackslash}p{4.1cm} >{\raggedright\arraybackslash}p{7.4cm} @{}}
    \toprule
    Operator & Gate and Parameters & Closed-Form Contract \\
    \midrule
    Grounded refinement\newline $\RefOp_{\mathrm{align}}(A_t, \xstar)$ &
    Active when $\xstar$ is given during a grasp and $\|\Delta\| \le \varepsilon = 5$\,cm ($\rho = 2$\,cm). &
    Applies a linear shift ramp up to the closing anchor $k$ and holds $\delta_k$ constant afterward, preserving orientations, jaw commands, and timing. Leaves $A_t$ unchanged outside $\varepsilon$. \\
    \addlinespace[2pt]
    Kinematic hand-back\newline $\RefOp_{\mathrm{brake}}(\Gamma, \text{stop\_reason})$ &
    Active on normal completion with a moving arm ($m = 4$ deceleration steps along $\Gamma$). &
    Linearly reduces step length along the unexecuted predicted path, cutting median speed jumps from 7.3 to 1.7\,mm/step without changing path shape. Bypassed immediately on \code{takeover} or \code{guard\_halt}. \\
    \bottomrule
  \end{tabular}}
  \par\vspace{3pt}\noindent
  \parbox{\linewidth}{\footnotesize\textit{Note.} Both operators use zero trainable parameters and require zero additional action-model queries (\cref{sec:refiner}).}
\end{table}

\subsection{Action Model Adapter}
\label{app:prompt_adapter}

Beneath Interface~1, a stateless adapter maps each canonical request $h_t = (\mathrm{L3}_{\mathrm{opt}}, \mathrm{L2}, \mathrm{L1}_{\mathrm{seq}})$ to each backend action model (\atom, WALL-OSS, GigaBrain, WorldScape, and Era0 in \cref{sec:exp}) via three deterministic rules:
\begin{enumerate}[leftmargin=1.6em,itemsep=2pt,topsep=3pt]
  \item \textbf{Instruction formatting.} Passes the full hierarchical tuple (L3, L2, L1) to hierarchically trained action models (\atom), or maps $h_t$ to the single-level subtask or atomic string expected by flat-prompt external action models.
  \item \textbf{Execution replanning stride.} Sets the dispatched prefix length to each backend's configured stride (16 steps for \atom in macro presets M1--M3, 14 or 24 steps for \atom under two-gear M4--M5, 24 for WorldScape, 16 for WALL-OSS and GigaBrain, and 10 for Era0).
  \item \textbf{Confidence fallback.} Enables calibrated admission gating ($\confmin_{\mathrm{admit}} = 0.28$), adaptive horizons, and budget extension when the backend returns \code{raw\_confidence\_q}, and falls back to pass-through execution guarded by Interface~2's kinematic locks and visual supervisor when the backend outputs actions only.
\end{enumerate}

\FloatBarrier
\providecommand{\atom}{Auriga-Atom\xspace}
\providecommand{\atomfull}{Auriga-Atom\xspace}
\providecommand{\tname}[1]{\texttt{\small\detokenize{#1}}}

\section{RoboAtomic Grading Protocol and Extended Diagnostics}
\label{app:benchmark}

This appendix supplements \cref{sec:benchmark} with benchmark positioning (\cref{app:bench_design}), formal per-dimension physical grading predicates and denominator integrity rules (\cref{app:bench_protocol}), and extended cross-dimension correlation statistics, verb and contact diagnostics, spatial sub-skill breakdowns, 12-model sub-metric lookups, and per-task visual analyses (\cref{app:bench_diagnostics}).

\subsection{Benchmark Positioning and Capability Taxonomy}
\label{app:bench_design}

\Cref{tab:bench_comparison} situates RoboAtomic against ten representative manipulation benchmarks, while \cref{tab:taxonomy} details the physical grading criteria for the six capability dimensions and 718-setting track composition introduced in \cref{sec:bench_taxonomy} (\cref{fig:bench_stats}).

\begin{table}[!htbp]
\centering
\caption{\textbf{Six-dimension RoboAtomic capability taxonomy and physical evaluation criteria.}}
\label{tab:taxonomy}
\renewcommand{\arraystretch}{1.18}
\setlength{\tabcolsep}{5.0pt}
\footnotesize
\resizebox{\textwidth}{!}{%
\begin{tabular}{@{}lclll@{}}
\toprule
\textbf{Capability Dimension} & \textbf{Wt.} & \textbf{Track} & \textbf{Sub-Metrics (Shared $n$)} & \textbf{Physical Evaluation Criterion} \\
\midrule
\makecell[l]{\textbf{D1} Verb \& Target\\Grounding} & 15\% & Track~I & \makecell[l]{Reach vs.\ Grasp (28 pairs), Close vs.\\Grasp (28 pairs), First-Contact (28)} & \makecell[l]{Same-state counterfactual verb exclusivity;\\exact singleton first-contact target identity} \\
\addlinespace[2.5pt]
\makecell[l]{\textbf{D2} Spatial\\Precision} & 20\% & Track~II & \makecell[l]{Placement (119), Stopping (23),\\Orientation (48), Insertion (48)} & \makecell[l]{Continuous 3D position ($0\text{--}100\text{ mm}$) \& orientation\\($0\text{--}45^\circ$) score Eq.~\eqref{eq:spatial}; ref.\ strict 8-step SR} \\
\addlinespace[2.5pt]
\makecell[l]{\textbf{D3} Grasp \& Contact\\Stability} & 20\% & \makecell[l]{Tracks~I\\\&~III} & \makecell[l]{Grasp-Lift (17), Hold (28), Continuous\\Contact (52), Stable Release (23)} & \makecell[l]{8-step bilateral contact, $\ge 25\text{ mm}$ lift, $\le 10\text{ mm}$\\slip; post-release 8-step $\le 10\text{ mm}$ / $\le 5^\circ$ drift} \\
\addlinespace[2.5pt]
\makecell[l]{\textbf{D4} Long-Horizon\\Execution} & 15\% & Track~III & \makecell[l]{Full-Chain SR (50),\\Mean Stage Progress (50)} & \makecell[l]{Online physics-gated transitions across 3--4\\sequential stages with zero intermediate resets} \\
\addlinespace[2.5pt]
\makecell[l]{\textbf{D5} Visual \& Viewpoint\\Robustness} & 10\% & Track~IV & \makecell[l]{4-Stage 3D/2D Stress (108/model);\\ref.\ 2D Probes (32 pairs)} & \makecell[l]{Zero-drift paired Macro Joint SR Eq.~\eqref{eq:v21_joint};\\ref.\ Clean Control SR \& Retention Eq.~\eqref{eq:v21_ret}} \\
\addlinespace[2.5pt]
\makecell[l]{\textbf{D6} Bimanual\\Control} & 20\% & \makecell[l]{Tracks~I\\\&~III} & \makecell[l]{D6a Passive Isolation (50\%: 80+140);\\D6b Active Dual-Arm (50\%: 4 modes, 50)} & \makecell[l]{Idle-arm guard ($\le 25\text{ mm}, \le 10^\circ, \le 5\text{ mm}$ jaw)\\joint with goal; continuous dual-arm progress} \\
\bottomrule
\end{tabular}}
\par\vspace{3pt}\noindent
\parbox{\linewidth}{\footnotesize\textit{Note.} Sub-metrics within each dimension carry equal weight, with D6 weighting Passive-Arm Isolation (D6a) and Active Bimanual Coordination (D6b) at 50\% each. The composite index $S_{\text{total}}$ aggregates D1--D6 using the listed weights summing to 100\%.}
\end{table}

\begin{table}[!htbp]
\centering
\caption{\textbf{Positioning of RoboAtomic against representative robotic manipulation benchmarks.}}
\label{tab:bench_comparison}
\renewcommand{\arraystretch}{1.14}
\setlength{\tabcolsep}{5.2pt}
\footnotesize
\resizebox{\textwidth}{!}{%
\begin{tabular}{@{}lcccccc@{}}
\toprule
\textbf{Benchmark} & \textbf{Bimanual} & \makecell{\textbf{Counterfactual}\\\textbf{Verb Control}} & \makecell{\textbf{Continuous}\\\textbf{6-DoF Precision}} & \makecell{\textbf{Passive-Arm}\\\textbf{Isolation}} & \makecell{\textbf{Long-Horizon}\\\textbf{\& Coordination}} & \makecell{\textbf{3D Visual \&}\\\textbf{Viewpoint Shift}} \\
\midrule
RLBench~\cite{james2020rlbench}        & \xmark & \xmark & \xmark & \xmark & \pmark & \xmark \\
CALVIN~\cite{mees2022calvin}           & \xmark & \xmark & \xmark & \xmark & \pmark & \pmark \\
LIBERO~\cite{liu2023libero}            & \xmark & \xmark & \xmark & \xmark & \pmark & \pmark \\
SIMPLER~\cite{li2024simpler}           & \xmark & \xmark & \xmark & \xmark & \xmark & \pmark \\
The Colosseum~\cite{pumacay2024colosseum} & \xmark & \xmark & \xmark & \xmark & \xmark & \cmark \\
RoboCasa~\cite{nasiriany2024robocasa}  & \xmark & \pmark & \xmark & \xmark & \pmark & \pmark \\
GEMBench~\cite{garcia2025gembench}     & \xmark & \pmark & \xmark & \xmark & \pmark & \pmark \\
ManiSkill3~\cite{tao2025maniskill3}    & \pmark & \xmark & \pmark & \xmark & \pmark & \pmark \\
RoboTwin 2.0~\cite{chen2026robotwin2}  & \cmark & \xmark & \xmark & \xmark & \cmark & \cmark \\
RoboEval~\cite{wang2026roboeval}       & \cmark & \xmark & \pmark & \pmark & \cmark & \xmark \\
\midrule
\rowcolor{RowOurs}
\textbf{RoboAtomic (Ours)}               & \cmark & \cmark & \cmark & \cmark & \cmark & \cmark \\
\bottomrule
\end{tabular}}
\par\vspace{3pt}\noindent
\parbox{\linewidth}{\footnotesize\textit{Note.} Symbols indicate full support (\cmark), partial coverage (\pmark; e.g., single-arm long-horizon without bimanual coordination, or 2D-only appearance shifts), or absent (\xmark).}
\end{table}

\FloatBarrier
\subsection{Formal Per-Dimension Grading Protocol}
\label{app:bench_protocol}

\paragraph{D1: Verb \& Target Grounding.}
In Track~I verb-switch contrasts, paired rollouts initialize from identical content-hash-verified scene states and differ solely in the commanded atomic verb.
Let $b_{v}(\tau) \in \{0,1\}$ indicate whether trajectory $\tau$ satisfies the physical predicate associated with verb $v$.
Because grasping physically subsumes reaching, the \emph{reach vs.\ grasp} contrast awards credit if and only if $b_{\text{reach}}(\tau_{\text{reach}}) \wedge b_{\text{grasp}}(\tau_{\text{grasp}}) \wedge \neg b_{\text{grasp}}(\tau_{\text{reach}})$.
The \emph{close vs.\ grasp} contrast enforces bidirectional exclusivity, requiring $b_{\text{close}}(\tau_{\text{close}}) \wedge b_{\text{grasp}}(\tau_{\text{grasp}}) \wedge \neg b_{\text{grasp}}(\tau_{\text{close}}) \wedge \neg b_{\text{close}}(\tau_{\text{grasp}})$.
Target grounding awards credit if and only if the set of monitored objects contacted at the earliest physical contact substep equals the singleton $\{o^\star\}$.

\paragraph{D3: Grasp \& Contact Stability.}
To prevent action models from earning credit for grazing touches or unstable drops, D3 enforces sustained multi-step physical gates across the manipulation lifecycle (exact tolerances in \cref{tab:taxonomy}): grasp acquisition requires bilateral finger-object contact without foreign collisions accompanied by verified vertical lift and bounded in-hand slip, while post-release stability requires clean detachment onto a valid support surface with bounded post-contact drift.

\paragraph{D4: Long-Horizon Execution.}
For a long-horizon episode $\tau$ in D4 comprising $K(\tau)$ sequential physics-gated stages (e.g., approach $\rightarrow$ grasp $\rightarrow$ transfer $\rightarrow$ release) with $k(\tau) \in \{0,\dots,K(\tau)\}$ completed stages, D4 assigns equal weight (50\% each) to full-chain binary completion $\mathbb{I}[k(\tau) = K(\tau)]$ and normalized stage progress $k(\tau)/K(\tau)$.

\paragraph{D5: Visual \& Viewpoint Stress Scope.}
D5 is scored by Track~IV's 108-trial four-stage 3D/2D visual stress suite (10\% weight in $S_{\text{total}}$), complemented by 50 auxiliary 2D appearance-shift probe settings forming 32 clean-versus-perturbed contrast pairs retained as single-step diagnostics.
Within the stress suite, each task $t \in \mathcal{T}$ ($|\mathcal{T}|=3$) and layout $\ell \in \{0,1,2,3\}$ restores from an identical exact-snapshot state verified to zero joint, pose, and contact drift prior to every perturbation.
Reporting Macro Joint SR and Macro Retention (\cref{eq:v21_joint,eq:v21_ret}) alongside Clean Control SR separates baseline task competence from visual invariance, preventing weak action models from masking failures behind low baselines and preventing strong models from concealing steep perturbation drops.

\paragraph{D6: Bimanual Control (Passive-Arm Isolation + Active Coordination).}
Bimanual competence requires both suppressing unintended motion on the non-commanded arm during single-arm tasks and coordinating both arms simultaneously during two-arm tasks.
D6 combines both regimes with equal 50/50 weight (20\% total weight in $S_{\text{total}}$):
\begin{itemize}[leftmargin=1.4em,itemsep=1.5pt,topsep=2pt]
    \item \emph{D6a Passive-Arm Isolation (50\% of D6)}: To ensure immobile action models cannot earn vacuous isolation scores, D6a evaluates idle-arm stillness across the entire 64-step interval \emph{jointly} with primary-arm goal attainment on Track~I (80 pre-held + 140 verb-contrast trials), penalizing any uncommanded wrist translation ($>25\text{ mm}$), rotation ($>10^\circ$), or jaw excursion ($>5\text{ mm}$) on the passive arm.
    \item \emph{D6b Active Bimanual Coordination (50\% of D6)}: Because strict binary gates and irreversible single-frame drift latches compress most current action models near 0\% on dual-arm tasks ($n=50$), D6b evaluates every trajectory over its full control horizon (with native task-specific early-lift termination disabled during open-gripper rendezvous while explicitly logging scene-object disturbance) using a calibrated continuous physical progress score in $[0, 100]$. Normalized 3D approach and relative-alignment progress toward each paradigm's dual-arm target is multiplied by smooth compliance factors for passive-arm hold stability, gripper aperture or bilateral transfer contact, and object cleanliness, strictly guaranteeing $0.0$ credit for stationary action models while resolving partial coordination across all four paradigms.
\end{itemize}

\paragraph{Shared-Denominator Integrity and Physical Diagnostics.}
To prevent denominator inflation, any setting exhibiting an environment or preparation fault for \emph{any} action model is excluded uniformly across all 12 action models; conversely, model-induced runtime aborts, incomplete rollouts, and missing executions receive zero credit and are never dropped.
Alongside D1--D6, every action model is profiled on four physical diagnostics: \emph{Strict Spatial SR} (\%), \emph{Median Terminal 3D Error} (mm), \emph{Execution Abort Rate} (\%, across 388 spatial, long-horizon, visual, and bimanual rollouts), and \emph{Passive-Arm Drift Rate} (\%, across 220 monitored single-arm trials).

\FloatBarrier
\subsection{Cross-Dimension Correlation Structure and Extended Track Diagnostics}
\label{app:bench_diagnostics}

\paragraph{Pairwise Spearman rank correlations.}
Supplementing \cref{sec:bench_results_v1}, Spearman rank-correlation analysis across all 12 action models shows that D1--D6 separate distinct capability profiles, with only 4 of 15 dimension pairs reaching statistical significance ($p < 0.05$).
Specifically, D1 Verb \& Target Grounding and D3 Grasp \& Contact Stability are uncorrelated ($\rho = +0.34$, $p = 0.28$), D3 and D6 Bimanual Control associate only weakly ($\rho = +0.38$, $p = 0.23$), and D5 Visual Robustness is decoupled from D6 ($\rho = +0.14$, $p = 0.66$).
Because D5 mounts visual stress on multi-stage chains, D5 Macro Joint SR tracks D4 Long-Horizon closely ($\rho = +0.95$, $p < 0.0001$), while the remaining significant pairs link D3 Grasp Stability with D4 ($\rho = +0.72$, $p = 0.008$) and D5 ($\rho = +0.59$, $p = 0.042$), and D1 Verb Grounding with D2 Spatial Precision ($\rho = +0.68$, $p = 0.015$); D2 also trends positively with pure visual Conditional Retention ($\rho = +0.55$, $p = 0.067$).

\begin{figure}[!htbp]
    \centering
    \includegraphics[width=\textwidth]{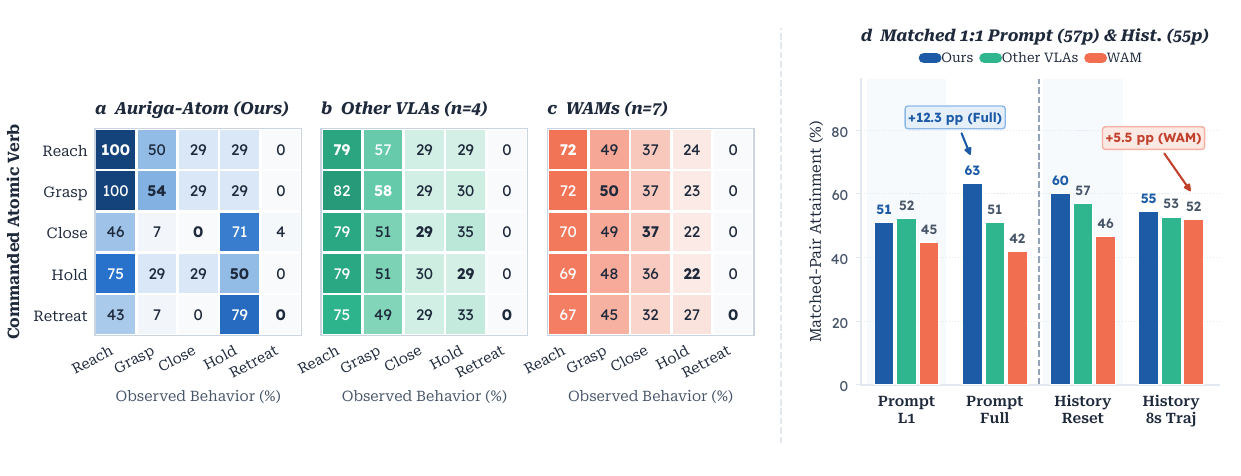}
    \caption{\textbf{D1 $5 \times 5$ verb behavior matrices and matched Track~I prompt/history sensitivity.} (a--c)~Non-exclusive physical behavior predicate rates across commanded verbs show that both VLA and WAM families execute \emph{reach} and \emph{grasp} reliably but suffer heavy forward-approach leakage under \emph{close} and \emph{hold}, alongside 0\% \emph{retreat}. (d)~Across matched same-state pairs, three-line hierarchical prompts ($n=57$) lift \atom by $+12.3$\,pp while external baselines dip ($-1.3$ to $-2.8$\,pp); 8\,s real history ($n=55$) aids WAMs ($+5.5$\,pp) while VLA models decline ($-4.1$ to $-5.5$\,pp).}
    \label{fig:d1_confusion}
\end{figure}

\begin{figure}[!htbp]
    \centering
    \includegraphics[width=\textwidth]{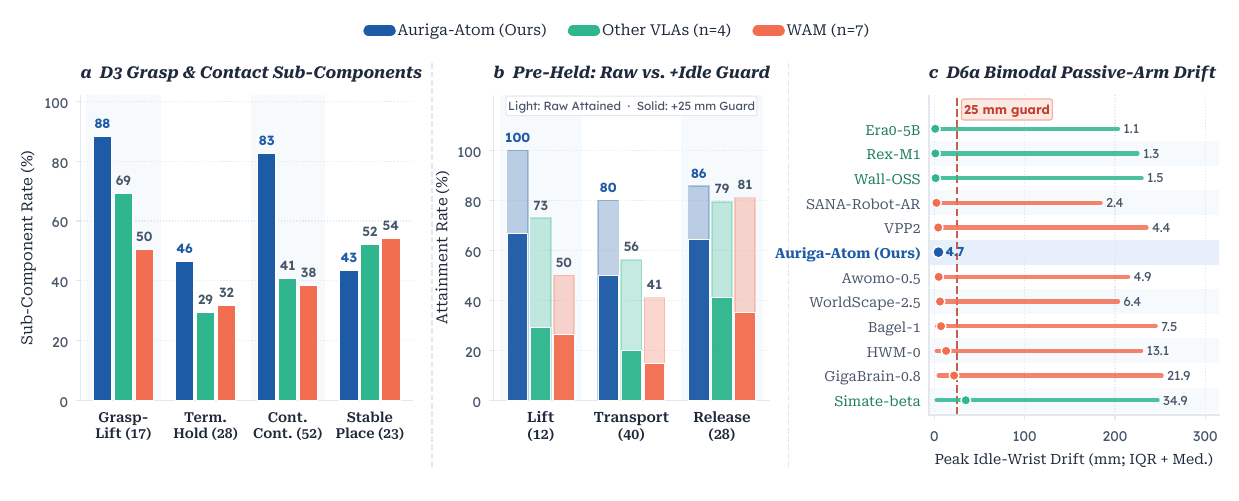}
    \caption{\textbf{D3 grasp stability sub-components, pre-held compliance, and D6a passive-arm drift across 12 action models.} (a)~\atom leads grasp-lift (88.2\%), terminal hold (46.4\%), and continuous bilateral contact (82.7\%), whereas WAMs score competitively on pre-held stable placement (54.0\%). (b)~Enforcing the 25\,mm idle-arm guard (solid bars) sharply lowers raw pre-held attainment (light bars). (c)~Idle-wrist drift IQRs reveal bimodal wrong-arm sweeps: 6.6\,mm p75 for \atom versus 184--252\,mm across external baselines.}
    \label{fig:d3_d4_telemetry}
\end{figure}

\paragraph{Track~I verb matrices, sensitivity, and contact telemetry.}
\Cref{fig:d1_confusion} presents the $5 \times 5$ verb behavior matrices and matched prompt/history sensitivity splits, \cref{tab:family_sensitivity} tabulates the strictly matched 1:1 Track~I pair splits alongside spatial difficulty tiers, terminal 3D error CDFs, and passive-arm wrist drift quantiles (\cref{sec:bench_d1_d3_d4,sec:bench_diagnostics}), and \cref{fig:d3_d4_telemetry} disaggregates D3 sub-components, pre-held primitive compliance, and per-model idle-wrist drift IQRs across all 12 action models.

\begin{table}[!htbp]
\centering
\caption{\textbf{Cross-group sensitivity on matched Track~I pairs, spatial difficulty tiers, 3D error CDFs, and passive-arm drift.}}
\label{tab:family_sensitivity}
\renewcommand{\arraystretch}{1.14}
\setlength{\tabcolsep}{4.2pt}
\scriptsize
\resizebox{\textwidth}{!}{%
\begin{tabular}{@{}lccccccccccc@{}}
\toprule
\multirow{2}{*}{\textbf{Model Group}} & \multicolumn{2}{c}{\textbf{Prompt ($n=57$ pairs)}} & \multicolumn{2}{c}{\textbf{History ($n=55$ pairs)}} & \multicolumn{3}{c}{\textbf{Spatial Difficulty (D2)}} & \multicolumn{2}{c}{\textbf{3D Error CDF}} & \multicolumn{2}{c}{\textbf{Passive Drift (mm)}} \\
\cmidrule(lr){2-3}\cmidrule(lr){4-5}\cmidrule(lr){6-8}\cmidrule(lr){9-10}\cmidrule(lr){11-12}
 & \textbf{L1} & \textbf{Full} & \textbf{Reset} & \textbf{8s History} & \textbf{Near} & \textbf{Offset} & \textbf{Offset+Rotated} & \textbf{$\le 50\text{ mm}$} & \textbf{$\le 100\text{ mm}$} & \textbf{Median} & \textbf{p75} \\
\midrule
\rowcolor{RowOurs}
\textbf{\atom (Ours)}               & 50.9\% & \best{63.2\%} & \best{60.0\%} & \best{54.5\%} & \best{42.7} & \best{31.7} & \best{29.3} & \best{46.6\%} & \best{72.7\%} & \best{4.7} & \best{6.6} \\
Other VLA models ($n=4$)            & \best{52.2\%} & 50.9\% & 56.8\% & 52.7\% & 35.3 & 24.5 & 18.8 & 31.2\% & 63.5\% & 9.7 & 226.3 \\
WAMs ($n=7$)                        & 44.6\% & 41.9\% & 46.5\% & 51.9\% & 23.7 & 19.5 & 15.4 & 27.1\% & 50.3\% & 8.7 & 223.3 \\
\bottomrule
\end{tabular}}
\par\vspace{3pt}\noindent
\parbox{\linewidth}{\footnotesize\textit{Note.} Track~I comparisons pair strictly matched same-state rollouts for single-line (L1) versus three-line (Full) prompts ($n=57$ pairs) and reset versus 8\,s real trajectory history ($n=55$ pairs). Spatial columns report D2 precision under unified three-line prompts across \emph{near}, \emph{offset}, and \emph{offset-rotated} tiers. Best per column is \best{bolded}.}
\end{table}

\begin{figure}[!htbp]
    \centering
    \includegraphics[width=\textwidth]{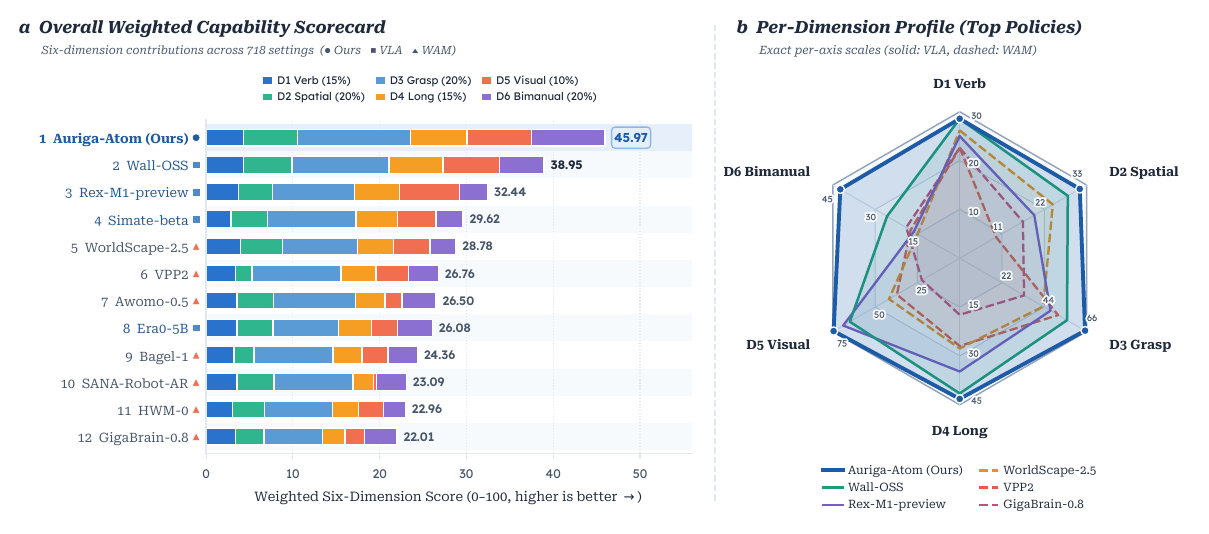}
    \caption{\textbf{Weighted scorecard and six-axis capability radar across 12 generalist action models.} (a)~Composite scores and per-dimension contributions under unified three-line hierarchical prompts (\cref{tab:main_leaderboard}). (b)~Six-axis radar comparing \atom against representative VLA models and WAMs, highlighting generalist coverage versus narrow single-axis specialization.}
    \label{fig:overall_scorecard}
\end{figure}

\begin{figure}[!htbp]
    \centering
    \includegraphics[width=\textwidth]{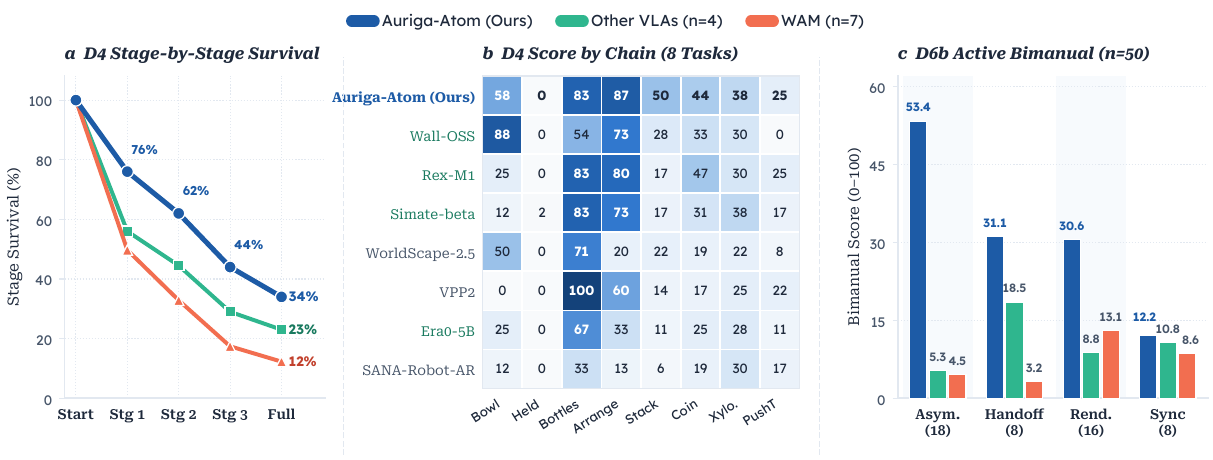}
    \caption{\textbf{Long-horizon stage survival (D4, Seed~0) and active bimanual breakdown (D6b).} (a)~Stage-by-stage survival across 50 chains shows \atom leading every gate ($76\% \rightarrow 62\% \rightarrow 44\% \rightarrow 34\%$ full completion vs.\ 23\% other VLA models and 12\% WAMs). (b)~Per-chain heatmap highlights \atom's advantage across 7 of 8 chains alongside universal failure on \emph{Held Block} ($\approx 0$). (c)~Across all four D6b modes ($n=50$), \atom outperforms both external family means: \emph{asymmetric} (53.4), \emph{handoff} (31.1), \emph{rendezvous} (30.6), and \emph{sync dual} (12.2).}
    \label{fig:long_dual_funnels}
\end{figure}

\begin{figure}[!htbp]
    \centering
    \includegraphics[width=\textwidth]{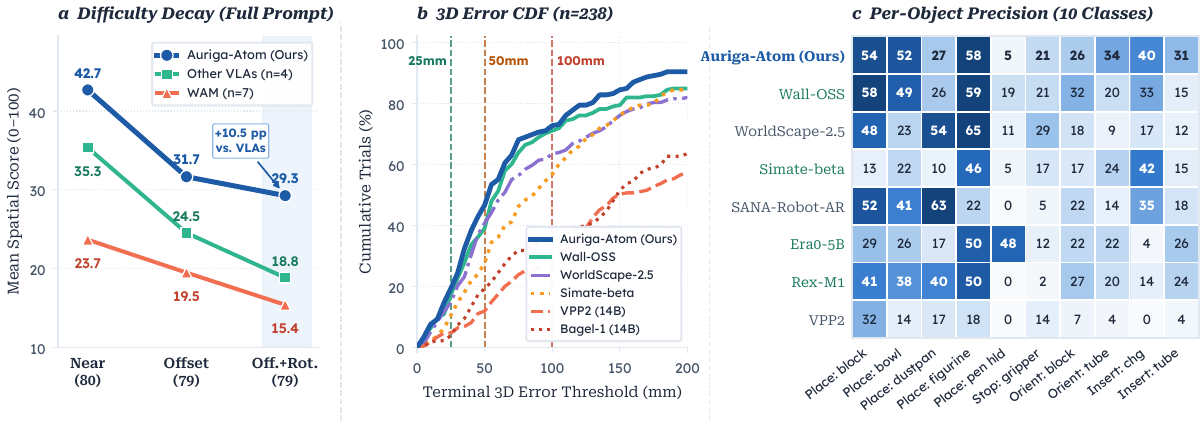}
    \caption{\textbf{D2 spatial precision across difficulty tiers, 3D error CDFs, and ten object classes ($n=238$, unified three-line prompts).} (a)~\atom leads every difficulty tier (\emph{near} 42.7, \emph{offset} 31.7) and breaks the external ceiling under coupled rotation (\emph{offset-rotated} 29.3 vs.\ 18.8 other VLA models and 15.4 WAMs). (b)~Cumulative 3D error CDFs place \atom highest across 50--200\,mm (46.6\% within 50\,mm, 72.7\% within 100\,mm vs.\ $\approx 37\%$ for 14B Wan2.1 WAMs). (c)~Per-object precision highlights steep geometry variance between tall pen holders and low-center-of-gravity figurines.}
    \label{fig:spatial_deep}
\end{figure}

\paragraph{Weighted scorecard and Tracks~II--III spatial and long-horizon lookups.}
\Cref{fig:overall_scorecard} visualizes the weighted composite scorecard and six-axis capability radar corresponding to \cref{tab:main_leaderboard}, \cref{fig:spatial_deep} disaggregates D2 spatial precision across coupling tiers, 3D error CDFs, and object classes, \cref{tab:spatial_diagnostics} expands spatial sub-skills and physical failure diagnostics across all 12 action models, and \cref{fig:long_dual_funnels,tab:long_dual_breakdown} report long-horizon stage survival and active bimanual paradigm scores (\cref{sec:bench_diagnostics,sec:bench_long_dual}).

\begin{table}[!htbp]
\centering
\caption{\textbf{Spatial precision sub-skills ($n=238$) and four physical failure diagnostics across all 12 action models.}}
\label{tab:spatial_diagnostics}
\renewcommand{\arraystretch}{1.12}
\setlength{\tabcolsep}{4.4pt}
\scriptsize
\resizebox{\textwidth}{!}{%
\begin{tabular}{@{}rlccccccccc@{}}
\toprule
\textbf{\#} & \textbf{Model} & \textbf{D2 Average} & \makecell{\textbf{Placement}\\(119)} & \makecell{\textbf{Stopping}\\(23)} & \makecell{\textbf{Orientation}\\(48)} & \makecell{\textbf{Insertion}\\(48)} & \makecell{\textbf{Strict SR}\\(\% $\uparrow$)} & \makecell{\textbf{Median $d_{3\text{D}}$}\\(mm $\downarrow$)} & \makecell{\textbf{Abort}\\(\% $\downarrow$)} & \makecell{\textbf{Arm Drift}\\(\% $\downarrow$)} \\
\midrule
\rowcolor{RowOurs}
 1 & \textbf{\atom (Ours)} & \best{31.23}   & 38.84          & 21.10          & \best{29.78}   & \best{35.22}   & \second{3.78} & \best{52.6}   & \best{0.00}   & \best{20.0} \\
 2 & Wall-OSS                   & \second{28.12} & \best{42.07}   & 20.52          & \second{25.88} & 24.01          & 3.36          & \second{57.5} & 5.67          & 37.7 \\
 3 & Rex-M1-preview             & 19.40          & 33.86          & 1.59           & 23.12          & 19.05          & 1.68          & 65.6          & 5.93          & 45.0 \\
 4 & Simate-beta                & 21.24          & 19.13          & 17.21          & 20.22          & \second{28.40} & 0.00          & 85.3          & \second{0.26} & 51.4 \\
 5 & WorldScape-2.5             & 24.22          & \second{39.89} & \second{28.89} & 13.82          & 14.28          & 1.68          & 63.6          & 2.84          & 44.5 \\
 6 & Era0-5B                    & 20.63          & 33.68          & 12.09          & 21.67          & 15.09          & 1.68          & 73.2          & 2.58          & 35.9 \\
 7 & Awomo-0.5                  & 20.86          & 18.41          & \best{42.16}   & 8.83           & 14.03          & 0.00          & 101.4         & 2.32          & \second{34.5} \\
 8 & VPP2 (14B Wan2.1)          & 9.49           & 16.20          & 14.23          & 5.56           & 1.97           & 0.84          & 149.2         & 4.64          & 44.1 \\
 9 & HWM-0                      & 18.54          & 19.12          & 22.31          & 22.51          & 10.22          & 0.00          & 93.7          & 4.12          & 50.0 \\
10 & Bagel-1 (14B Wan2.1)       & 11.55          & 19.37          & 13.94          & 7.90           & 4.98           & 0.84          & 147.8         & 5.15          & 47.7 \\
11 & GigaBrain-0.8              & 16.44          & 25.43          & 6.36           & 17.36          & 16.61          & 1.26          & 75.5          & 2.32          & 49.5 \\
12 & SANA-Robot-AR              & 21.28          & 35.87          & 5.22           & 17.63          & 26.39          & \best{5.04}   & 67.0          & 4.64          & 38.6 \\
\bottomrule
\end{tabular}}
\par\vspace{3pt}\noindent
\parbox{\linewidth}{\footnotesize\textit{Note.} Evaluated under unified three-line hierarchical prompts across all 12 action models. Lower is better ($\downarrow$) for Median $d_{3\text{D}}$, Execution Abort Rate, and Passive-Arm Drift Rate. Best per column is \best{bolded}; second-best is \second{underlined}.}
\end{table}

\begin{table}[!htbp]
\centering
\caption{\textbf{Full 12-model breakdown for Long-Horizon Execution (D4) and Active Bimanual Coordination (D6b).}}
\label{tab:long_dual_breakdown}
\renewcommand{\arraystretch}{1.12}
\setlength{\tabcolsep}{3.8pt}
\scriptsize
\resizebox{\textwidth}{!}{%
\begin{tabular}{@{}rlccc|ccccc@{}}
\toprule
\multirow{2}{*}{\textbf{\#}} & \multirow{2}{*}{\textbf{Model}} & \multicolumn{3}{c|}{\textbf{D4 Long-Horizon (3-Seed, $3 \times 50$)}} & \multicolumn{5}{c}{\textbf{D6b Active Bimanual Coordination ($n=50$)}} \\
\cmidrule(lr){3-5}\cmidrule(lr){6-10}
 & & \makecell{\textbf{Milestone}\\(Mean $\pm$ Std)} & \makecell{\textbf{Full SR}\\(\%)} & \makecell{\textbf{Stage Progress}\\(\%)} & \textbf{D6b Overall} & \makecell{\textbf{Asymmetric}\\(18)} & \makecell{\textbf{Handoff}\\(8)} & \makecell{\textbf{Rendezvous}\\(16)} & \makecell{\textbf{Sync Dual}\\(8)} \\
\midrule
\rowcolor{RowOurs}
 1 & \textbf{\atom (Ours)} & \best{43.19 $\pm$ 3.91}   & \second{30.0} & \best{56.4}   & \best{35.93}   & \best{53.4}   & \second{31.1} & \second{30.6} & \best{12.2}   \\
 2 & Wall-OSS                   & \second{41.53 $\pm$ 3.06} & \best{32.7}   & \second{50.4} & 16.28          & 6.6           & \best{55.0}   & 10.8          & 10.3          \\
 3 & Rex-M1-preview             & 34.78 $\pm$ 0.84          & 25.3          & 44.2          & 6.15           & 3.6           & 5.0           & 7.4           & 10.5          \\
 4 & Simate-beta                & 31.78 $\pm$ 1.88          & 23.3          & 40.2          & 5.22           & 1.2           & 6.6           & 5.7           & \second{11.9} \\
 5 & WorldScape-2.5             & 27.72 $\pm$ 1.34          & 18.0          & 37.4          & 7.36           & 7.8           & 4.3           & 8.3           & 7.5           \\
 6 & Era0-5B                    & 25.58 $\pm$ 2.42          & 17.3          & 33.8          & 10.05          & \second{9.9}  & 7.4           & 11.4          & 10.4          \\
 7 & Awomo-0.5                  & 22.86 $\pm$ 1.25          & 14.0          & 31.7          & 8.10           & 6.3           & 4.0           & 12.5          & 7.3           \\
 8 & VPP2 (14B Wan2.1)          & 26.94 $\pm$ 0.20          & 18.0          & 35.9          & 4.95           & 2.5           & 4.9           & 6.3           & 7.8           \\
 9 & HWM-0                      & 20.08 $\pm$ 1.30          & 12.7          & 27.5          & 4.88           & 2.6           & 1.5           & 6.2           & 10.8          \\
10 & Bagel-1 (14B Wan2.1)       & 22.33 $\pm$ 0.88          & 13.3          & 31.3          & 5.11           & 2.1           & 4.9           & 6.9           & 8.4           \\
11 & GigaBrain-0.8              & 17.36 $\pm$ 1.46          & 8.0           & 26.7          & \second{19.14} & 8.2           & 0.8           & \best{46.2}   & 8.0           \\
12 & SANA-Robot-AR              & 15.72 $\pm$ 0.42          & 3.3           & 28.1          & 4.42           & 2.3           & 2.1           & 5.0           & 10.2          \\
\bottomrule
\end{tabular}}
\par\vspace{3pt}\noindent
\parbox{\linewidth}{\footnotesize\textit{Note.} D4 reports three-seed means over 150 trials/model for Milestone ($0.5\cdot\text{SR} + 0.5\cdot\text{StageProgress}$), Full-Chain SR, and Stage Progress. D6b reports calibrated continuous physical progress ($0\text{--}100$, zero credit for stationary action models) across all four coupling modes ($n=50$). Best per column is \best{bolded}; second-best is \second{underlined}.}
\end{table}

\begin{figure}[!htbp]
    \centering
    \includegraphics[width=\textwidth]{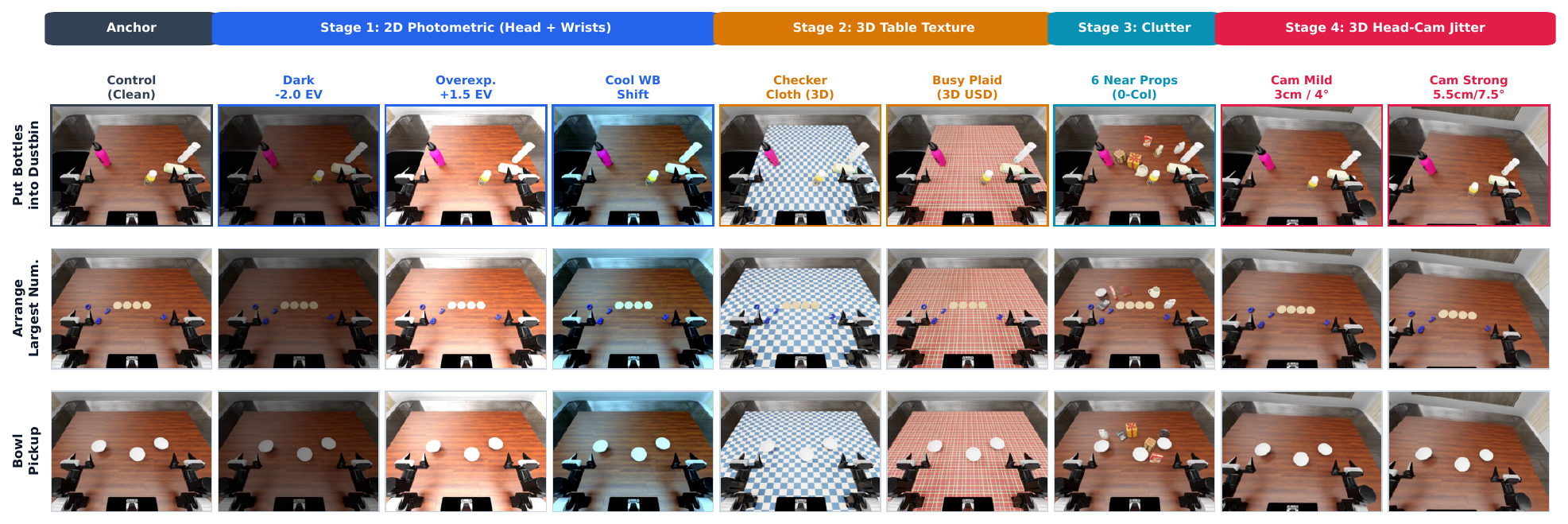}
    \caption{\textbf{Four-stage, nine-condition 3D/2D visual perturbation matrix from identical exact-snapshot states.} Columns span clean control, Stage~1 2D photometric shifts ($-2.0$\,EV, $+1.5$\,EV, cool white balance), Stage~2 3D USD table textures (checker cloth, busy plaid), Stage~3 3D near clutter (six collider-stripped RoboDojo props), and Stage~4 3D head-camera extrinsic jitter (mild $3\text{ cm}/4^\circ$, strong $5.5\text{ cm}/7.5^\circ$, wrist views unchanged).}
    \label{fig:v21_grid}
\end{figure}

\begin{figure}[!htbp]
    \centering
    \includegraphics[width=\textwidth]{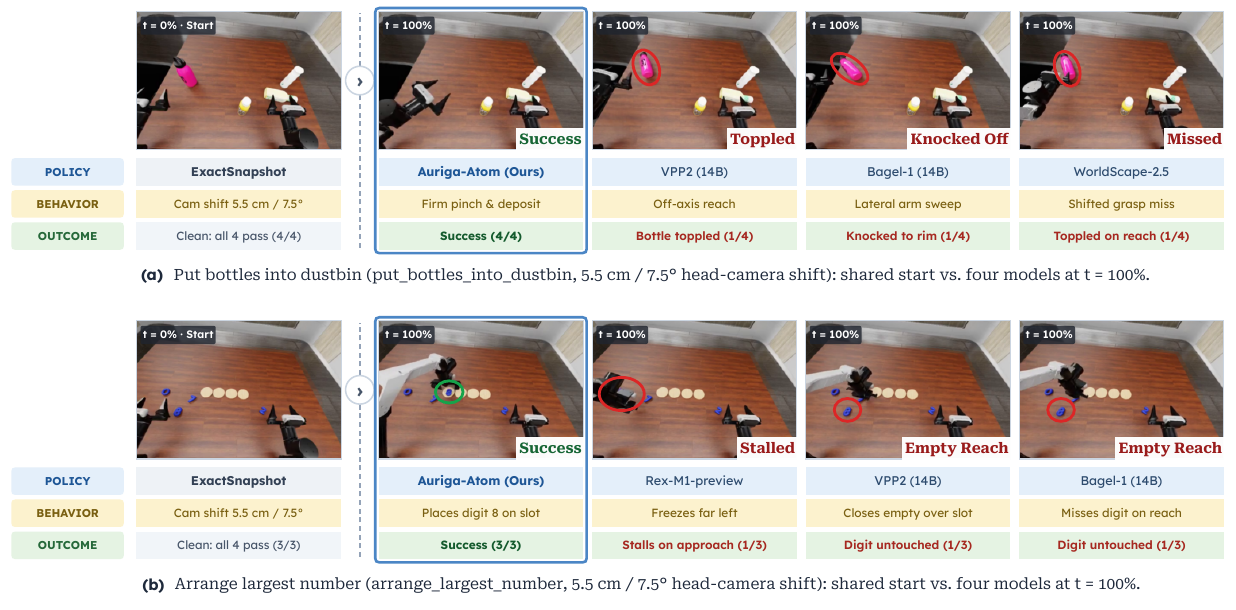}
    \caption{\textbf{Side-by-side closed-loop rollouts from identical \code{ExactSnapshot} states under strong head-camera jitter ($5.5\text{ cm}/7.5^\circ$).} Each row compares the shared perturbed start ($t=0\%$, left) against four action models at termination ($t=100\%$, right); all four action models pass clean control. \textbf{(a)}~\code{put\_bottles\_into\_dustbin}: only \textbf{\atom (Ours)} deposits the bottle ($4/4$), whereas \code{VPP2}, \code{Bagel-1}, and \code{WorldScape-2.5} topple or knock it aside ($1/4$). \textbf{(b)}~\code{arrange\_largest\_number}: only \textbf{\atom} places digit~\code{8} onto the target coaster ($3/3$), while \code{Rex-M1-preview} stalls on approach ($1/3$) and \code{VPP2}/\code{Bagel-1} close empty over the coaster leaving the digit untouched ($1/3$).}
    \label{fig:qual_filmstrips}
\end{figure}

\paragraph{Track~IV visual perturbation matrix, three-seed breakdown, and qualitative rollouts.}
\Cref{fig:v21_grid} illustrates the nine exact-snapshot 3D/2D perturbation conditions, \cref{tab:visual_v21} reports the full 12-model three-seed breakdown (3,888 trials) underlying \cref{fig:v21_analysis} (\cref{sec:visual_v21}), and \cref{fig:qual_filmstrips} contrasts side-by-side closed-loop rollouts under strong head-camera jitter.
Disaggregating Seed-0 visual retention by anchor task shows where perturbations strike hardest: small low-profile blocks resting directly on the tabletop (\tname{arrange_largest_number}) suffer the steepest drops under 3D table textures and camera jitter (48.4\% for WAMs, 67.5\% for other VLA models), whereas \atom sustains 90.6\%--100.0\% retention across all three base tasks.
Tracking continuous stage-progress retention confirms that WAMs fall to 34.8\% under Stage~4 camera jitter (vs.\ 100.0\% for \atom), pinpointing immediate Stage~1 grasp-acquisition failure rather than late-stage release errors.
Finally, SANA-Robot-AR's low D5 score ($3.94 \pm 3.43$) stems from weak multi-stage clean anchors (8.3\% Clean Control, where episodes repeatedly time out at release despite 50\%--64\% grasp acquisition) compounded by 0\% strong-jitter retention rather than serving faults.

\begin{table}[!htbp]
\centering
\caption{\textbf{Three-seed 3D/2D visual generalization breakdown across 12 action models (3,888 trials).}}
\label{tab:visual_v21}
\renewcommand{\arraystretch}{1.14}
\setlength{\tabcolsep}{4.8pt}
\footnotesize
\resizebox{\textwidth}{!}{%
\begin{tabular}{@{}rlccccccc@{}}
\toprule
\textbf{\#} & \textbf{Model} & \textbf{Clean Control} & \makecell{\textbf{Macro Joint SR}\\(3-Seed Mean $\pm$ Std)} & \makecell{\textbf{Macro Retention}\\(3-Seed Mean $\pm$ Std)} & \makecell{\textbf{S1: Photometric}\\(2D)} & \makecell{\textbf{S2: Texture}\\(3D USD)} & \makecell{\textbf{S3: Clutter}\\(3D 6-Prop)} & \makecell{\textbf{S4: Camera Jitter}\\(3D Head)} \\
\midrule
\rowcolor{RowOurs}
 1 & \textbf{\atom (Ours)} & \second{77.8\%} & \best{74.54 $\pm$ 4.66}   & \best{95.83 $\pm$ 0.93}   & 90.4\%          & \best{96.5\%}    & \best{100.0\%}   & \best{96.5\%} \\
 2 & Rex-M1-preview             & \best{86.1\%}   & \second{68.86 $\pm$ 4.99} & 80.24 $\pm$ 3.61          & 92.5\%          & 72.9\%           & 90.2\%           & 65.3\% \\
 3 & Wall-OSS                   & 72.2\%          & 64.93 $\pm$ 1.39          & \second{90.10 $\pm$ 4.60} & \best{96.3\%}   & \second{94.4\%}  & 81.0\%           & \second{88.7\%} \\
 4 & Simate-beta                & 58.3\%          & 44.56 $\pm$ 4.07          & 76.89 $\pm$ 6.66          & 79.7\%          & 67.9\%           & 85.5\%           & 74.5\% \\
 5 & WorldScape-2.5             & 55.6\%          & 41.78 $\pm$ 4.32          & 75.13 $\pm$ 1.35          & \second{93.4\%} & 90.1\%           & \best{100.0\%}   & 17.1\% \\
 6 & VPP2 (14B Wan2.1)          & 58.3\%          & 37.15 $\pm$ 1.25          & 63.69 $\pm$ 2.14          & 81.0\%          & 66.7\%           & \best{100.0\%}   & 7.1\% \\
 7 & Era0-5B                    & 38.9\%          & 30.09 $\pm$ 2.51          & 77.92 $\pm$ 8.20          & 88.3\%          & 65.0\%           & 86.7\%           & 71.7\% \\
 8 & Bagel-1 (14B Wan2.1)       & 52.8\%          & 29.86 $\pm$ 1.20          & 56.75 $\pm$ 2.75          & 73.8\%          & 63.5\%           & 89.7\%           & 0.0\% \\
 9 & HWM-0                      & 44.4\%          & 28.59 $\pm$ 1.00          & 64.72 $\pm$ 5.91          & 92.2\%          & 56.7\%           & \second{94.4\%}  & 15.6\% \\
10 & GigaBrain-0.8              & 33.3\%          & 22.34 $\pm$ 1.45          & 67.01 $\pm$ 4.34          & 88.9\%          & 62.5\%           & 66.7\%           & 50.0\% \\
11 & Awomo-0.5                  & 30.6\%          & 19.56 $\pm$ 2.09          & 64.47 $\pm$ 5.03          & 78.7\%          & 65.3\%           & 72.2\%           & 41.7\% \\
12 & SANA-Robot-AR              & 8.3\%           & 3.94 $\pm$ 3.43           & 52.09 $\pm$ 20.63         & 33.3\%          & 37.5\%           & \best{100.0\%}   & 37.5\% \\
\bottomrule
\end{tabular}}
\par\vspace{3pt}\noindent
\parbox{\linewidth}{\footnotesize\textit{Note.} 324 scored trials per action model across Seeds~0--2, ranked by 3-seed Macro Joint SR (four-stage mean of $P(\text{ctrl}\wedge\text{pert})$, \cref{eq:v21_joint}). Rightmost four columns report 3-seed per-stage Conditional Retention $P(\text{pert}\mid\text{ctrl})$ (\cref{eq:v21_ret}). Best per column is \best{bolded}; second-best is \second{underlined}.}
\end{table}

\FloatBarrier
\providecommand{\method}{Auriga\xspace}
\providecommand{\atom}{Auriga-Atom\xspace}
\providecommand{\atomfull}{Auriga-Atom\xspace}
\providecommand{\RefOp}{\mathcal{R}}
\providecommand{\xstar}{x^{\star}}

\section{Trajectory Refiner and Runtime Confidence Details}
\label{app:conf_refiner}

This appendix consolidates sensitivity results and baseline correspondence for the Trajectory Refiner (\cref{sec:refiner}) together with dataset splits, training recipes, wire-protocol specifications, runtime constants, hazard parameters, and extended offline and online diagnostics for the confidence Judge (\cref{sec:confidence}).

\subsection{Trajectory Refiner Sensitivity, Paradigm Comparison, and Rollouts}
\label{app:refiner_details}

\paragraph{Paradigm positioning and checkpoint independence.}
\Cref{tab:refiner-paradigm} contrasts the closed-form Trajectory Refiner against external test-time geometric interventions (AFI~\cite{xu2025afi} and GeoRefiner~\cite{chen2026georefiner}).
The closed-form Refiner of \cref{sec:refiner} is independent of the learned refinement stage offered by some \atom checkpoints, which is switched off throughout all \cref{sec:refiner} experiments.
In \cref{tab:refiner-benchmark}, the coupled baseline is the Synergy~v3 preset (published run rather than a concurrent control), restricted to the 80 standard episodes (\texttt{l0}--\texttt{l4}) of the 16-task benchmark.

\begin{table}[!htbp]
  \centering
  \footnotesize
  \caption{\textbf{Geometric intervention paradigms for frozen action models.}}
  \label{tab:refiner-paradigm}
  \setlength{\tabcolsep}{7pt}
  \renewcommand{\arraystretch}{1.10}
  \fitwidth{%
\begin{tabular}{lccc}
    \toprule
    & AFI~\cite{xu2025afi} & GeoRefiner~\cite{chen2026georefiner} & Refiner (ours) \\
    \midrule
    Source of geometry & 3D affordance field & learned features & System~2 measurement \\
    Form of intervention & rollback and selection & learned gated residual & closed-form deformation \\
    Acts & when a trap is detected & on predicted actions & gated chunks, hand-back \\
    Training & none & required & none \\
    Additional action-model queries & yes & no & no \\
    \bottomrule
  \end{tabular}}
  \par\vspace{3pt}\noindent
  \parbox{\linewidth}{\footnotesize\textit{Note.} Comparison of geometry source, intervention mechanism, activation scope, training requirement, and action-model query overhead across geometric interventions on frozen action models.}
\end{table}

\begin{figure}[!htbp]
  \centering
  \includegraphics[width=\linewidth]{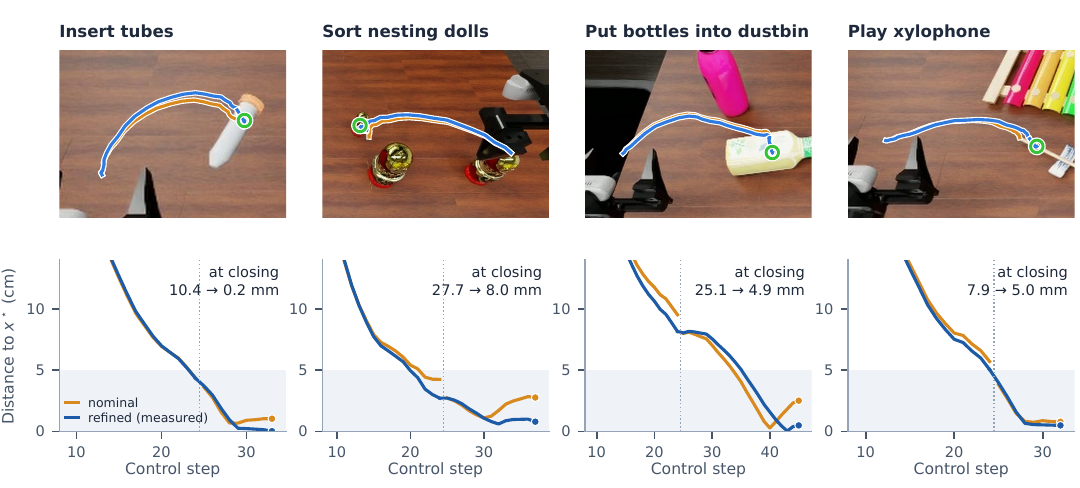}
  \caption{\textbf{Recorded refinements on RoboDojo.}
  \emph{Top:} nominal chunks (orange) and refined chunks (blue) up to the closing row, projected into the head camera at the start of the delegation, with the green ring marking $\xstar$.
  \emph{Bottom:} finger-center distance to $\xstar$ as predicted nominally versus measured during refined execution.
  The dotted line marks replanning, the shaded band marks the gate, and numerical labels compare both curves at closure.}
  \label{fig:refiner-rollouts}
\end{figure}

\paragraph{Trust-region sensitivity and 16-task standard-layout benchmark.}
\Cref{tab:refiner-ablation} reports the full 60-layout sensitivity sweep on the six-task atomic grasp suite (two rounds per setting) supporting the bounded-authority analysis in \cref{sec:refiner-results}, and \cref{tab:refiner-benchmark} reports single-round grounded refinement on the 80 standard layouts (\texttt{l0}--\texttt{l4}) of the 16-task RoboDojo benchmark.
Two factors explain why a large reduction in grasp placement error moves aggregate task success modestly: the planner supplies $\xstar$ sparingly across episodes, and the Refiner adjusts translation only—inheriting errors in $\xstar$ without correcting wrong approach axes, wrong objects, or post-grasp slip. Extending the metric channel from grasps to placements is a natural next step.

\begin{table}[!htbp]
  \centering
  \footnotesize
  \caption{\textbf{Grounded refinement on the 16-task RoboDojo benchmark (standard layouts \texttt{l0}--\texttt{l4}, 80 episodes, one round per setting).}}
  \label{tab:refiner-benchmark}
  \setlength{\tabcolsep}{9pt}
  \renewcommand{\arraystretch}{1.10}
  \fitwidth{%
\begin{tabular}{lccccc}
    \toprule
    Setting & Solved & Score & Tokens & gained / lost & $p$ \\
    \midrule
    Coupled baseline & 35 (43.8\%) & 0.505 & 2.67M & & \\
    \quad + Grounded refinement & 41 (51.3\%) & 0.570 & 2.40M & 13 / 7 & 0.26 \\
    \bottomrule
  \end{tabular}}
  \par\vspace{3pt}\noindent
  \parbox{\linewidth}{\footnotesize\textit{Note.} Score is the mean normalized score (0--1) over all 80 episodes. Tokens are planner tokens per episode. Gained and lost count episodes solved by only one setting, with $p$ from a two-sided sign test.}
\end{table}

\begin{table}[!htbp]
  \centering
  \footnotesize
  \caption{\textbf{Trust region and gate sensitivity on the six-task atomic grasp suite (60 layouts, two rounds per setting).}}
  \label{tab:refiner-ablation}
  \setlength{\tabcolsep}{7.5pt}
  \renewcommand{\arraystretch}{1.08}
  \fitwidth{%
\begin{tabular}{llcccccc}
    \toprule
    & & \multicolumn{2}{c}{First grasp (\%)} & \multicolumn{4}{c}{Task success} \\
    \cmidrule(lr){3-4}\cmidrule(lr){5-8}
    $\rho$ & $\varepsilon$ & control & refined & control & refined & gained / lost & $p$ \\
    \midrule
    10\,cm & none & 87.3 & 76.7 & 72/119 & 70/119 & 12 / 14 & 0.85 \\
    3\,cm & 5\,cm & 86.5 & 85.8 & 72/114 & 63/109 & 9 / 14 & 0.41 \\
    2\,cm & 5\,cm & 87.1 & 86.3 & 74/120 & 83/120 & 16 / 7 & 0.09 \\
    2\,cm, replication & 5\,cm & 86.5 & 86.3 & 72/114 & 73/113 & 13 / 13 & 1.00 \\
    \bottomrule
  \end{tabular}}
  \par\vspace{3pt}\noindent
  \parbox{\linewidth}{\footnotesize\textit{Note.} Each setting is compared with a concurrent control in which contact points are supplied but not applied (rows 2 and 4 share one control). First grasp is the share of delegations with a contact point in which the action model completes the first closing. Gained and lost count layouts solved by only one arm, with $p$ from a two-sided sign test.}
\end{table}

\FloatBarrier
\subsection{Confidence Judge Datasets, Training Recipes, and Wire Protocol}
\label{app:confidence_impl}

{\sloppy
\paragraph{Rollout collection and dataset splits.}
Closed-loop training rollouts use \atom checkpoint \texttt{\small 118\_100000} without the refiner, executing at most 16 rows per decision with all model, sampling, and simulation seeds fixed to zero.
Across the 3{,}400 collection slots (34 native RoboDojo task families $\times$ 100 fixed layouts), 3{,}180 episodes were archived, 143 were excluded, and 77 ended in errors.
The Monte Carlo (MC) manifest keeps L2 attempts with a complete binary verdict.
The \emph{Clean~v2} manifest additionally recovers 772 timeouts and 98 failures from native termination records, adding 870 negative attempts for temporal training.
The dedicated test set uses the official RoboDojo seed-1 layouts (50 per task family); \cref{tab:conf:data} reports both all labeled attempts and the subset disjoint by content hash from training and validation layouts.
Successful and failed attempts differ sharply in length: in the MC training split, a successful attempt averages 7.57 decisions compared with 32.00 decisions for a failed attempt (near the 500-step cap).
\par}

\begin{table}[t]
  \centering
  \footnotesize
  \caption{\textbf{Closed-loop Judge datasets across training, validation, and seed-1 test splits.}}
  \label{tab:conf:data}
  \setlength{\tabcolsep}{10pt}
  \renewcommand{\arraystretch}{1.08}
  \fitwidth{%
\begin{tabular}{lrrrr}
    \toprule
    Split & Episodes & L2 attempts & Successful & Decisions \\
    \midrule
    MC train & 2,721 & 5,378 & 3,808 & 79,068 \\
    MC validation & 55 & 105 & 74 & 1,573 \\
    Clean v2 train & 2,951 & 6,229 & 3,808 & 95,145 \\
    Clean v2 validation & 60 & 124 & 74 & 1,936 \\
    Test, all labelled & 1,459 & 2,899 & 2,059 & 42,045 \\
    Test, disjoint layouts & 1,338 & 2,604 & 1,846 & 38,178 \\
    \bottomrule
  \end{tabular}}
  \par\vspace{3pt}\noindent
  \parbox{\linewidth}{\footnotesize\textit{Note.} A decision denotes one action-model inference whose action prefix was executed.}
\end{table}

\paragraph{Training recipes.}
For the action-explicit MC Judge (\cref{eq:conf:mc}), we train for 5 epochs (12{,}355 updates) with a global batch size of 32 decisions on six GPUs using AdamW~\cite{loshchilov2019decoupled}, a 50-step linear warm-up to peak learning rate $10^{-3}$, cosine decay to $5\times10^{-5}$, zero weight decay, and gradient-norm clipping at 1, validating every 1{,}000 updates and at epoch end.
Cross-fitted temporal training follows JiL's two-fold TD($\lambda$) recipe~\cite{jil} ($\lambda=0.8$, folds partitioned by layout hash) on the Clean~v2 manifest.
The full-depth variant (\cref{tab:conf:variants}) is trained with the same MC loss on a separate corpus of labeled L1 and L2 segments from the same \atom checkpoint (each inference inherits its segment label) for two epochs (760 updates) with a global batch of 32 inferences on eight GPUs, the same peak learning rate, 50-step warm-up, zero weight decay, and exponential moving average (EMA) weights with decay 0.99.

\paragraph{Stored keys and values, and replay without them.}
The Judge trainer reads both stored-feature and replay records through one interface.
Early experiments stored captured keys and values of the eight layers alongside the condition, candidate chunk, and budget for direct training.
Because storing per-layer keys and values is prohibitive across the full corpus, large-scale runs use last-step replay: we store each request and the latent entering the final Euler interval, recomputing only that interval through frozen \atom during training.
Batched replay reproduces single-request replay: across 622 paired decisions at 32 requests per GPU, the mean absolute difference in $q_t$ is $4.1\times10^{-4}$, the maximum is $5.6\times10^{-3}$, and no prediction crosses $0.5$.
The full-depth variant retains the stored form by caching replayed keys and values once to local disk before optimization.

\paragraph{Scoring interface and prompt modes.}
Scoring is opt-in per request.
The action-model client adds \texttt{atom\_l2\_mc\_v1} (carrying \texttt{remaining\_steps} and an optional \texttt{prompt}) to the observation sent to the \atom server.
Server hooks capture keys, values, time condition, and candidate chunk on the last Euler evaluation, evaluate the Judge in-process, and return \texttt{q\_l2} alongside native actions and memory.
Non-finite logits are rejected before the sigmoid, and when scoring is enabled any missing score, invalid probability, or unknown budget aborts with an action-model error rather than executing an unscored chunk.
The server also returns \texttt{ode\_vel\_cv}, the flow-velocity coefficient of variation logged from the same Euler solve.
Two prompt modes are supported: \texttt{l2\_only} rewrites the request to the training protocol (current L2 subtask alone, omitting the L3 episode task), whereas \texttt{as\_sent} (used by the deployed Synergy~v5 preset) scores the request verbatim with L1, L2, and L3 levels while extracting the L2 subtask from the single-element list.

\Cref{tab:conf:variants,tab:conf:params} contrast the two read-only Judge variants and list the trainable parameter breakdown of the deployed action-explicit Judge (\cref{sec:confidence:arch}).

\begin{table}[!htbp]
  \centering
  \footnotesize
  \caption{\textbf{Architectural comparison of the two read-only Judge variants.}}
  \label{tab:conf:variants}
  \setlength{\tabcolsep}{8pt}
  \renewcommand{\arraystretch}{1.08}
  \fitwidth{%
\begin{tabular}{lll}
    \toprule
    & Action-explicit (Fig.~\ref{fig:conf:arch}) & Full-depth \\
    \midrule
    Layers traversed by the token & 8 & 32 \\
    Layers whose $K_\ell,V_\ell$ are read & 8 (layers $3,7,\dots,31$) & 8 (layers $3,7,\dots,31$) \\
    Feed-forward sublayers & 8 & 32 \\
    LoRA rank and scale & $r=16$, $\alpha=32$ & $r=16$, $\alpha=32$ \\
    Time condition $c_t$ & yes & yes \\
    Candidate chunk $A_t$ in the readout & yes ($32\times26$) & no \\
    Remaining budget $b_t$ in the readout & yes ($\log(1+b_t)$) & no \\
    Readout MLP & $2113\to1280\to1$ & $1280\to1024\to1$ \\
    Trainable parameters & 8.15M & 9.05M \\
    \bottomrule
  \end{tabular}}
  \par\vspace{3pt}\noindent
  \parbox{\linewidth}{\footnotesize\textit{Note.} Both variants attach to the same frozen \atom checkpoint and output one score per candidate chunk.}
\end{table}

\begin{table}[t]
  \centering
  \footnotesize
  \caption{\textbf{Trainable parameters of the deployed action-explicit Judge.}}
  \label{tab:conf:params}
  \setlength{\tabcolsep}{10pt}
  \renewcommand{\arraystretch}{1.08}
  \fitwidth{%
\begin{tabular}{lr}
    \toprule
    Component & Parameters \\
    \midrule
    Judgment token $j_0$ & 1,280 \\
    LoRA on eight layers (query, key, value, output, feed-forward) & 3,801,088 \\
    Token feature transform and scalar readout & 4,349,441 \\
    \midrule
    Total & 8,151,809 \\
    \bottomrule
  \end{tabular}}
  \par\vspace{3pt}\noindent
  \parbox{\linewidth}{\footnotesize\textit{Note.} The \atom action expert and all exported projections remain frozen.}
\end{table}

\FloatBarrier
\subsection{Runtime Constants and Hazard Specification}
\label{app:confidence_specs}

\Cref{tab:conf:preset} lists the deployed runtime constants (\cref{sec:confidence:online}), followed by the constants of alternate Judges and the seven-feature hazard estimate (\cref{tab:conf:hazardspec}).

\begin{table}[t]
  \centering
  \footnotesize
  \caption{\textbf{Confidence-related settings of the Synergy~v5 preset (\texttt{configs/\allowbreak atom-\allowbreak synergy-\allowbreak v5-\allowbreak mc3000.json}).}}
  \label{tab:conf:preset}
  \setlength{\tabcolsep}{5pt}
  \renewcommand{\arraystretch}{1.08}
  \fitwidth{%
\begin{tabular}{llp{0.40\linewidth}}
    \toprule
    Option (\texttt{wall\_oss.*}) & Value & Effect \\
    \midrule
    \texttt{atom\_mc\_min\_probability} & 0.28 & Admission threshold $\tau$ on the calibrated score \\
    \texttt{atom\_mc\_gate\_inferences} & 1 & Only the first inference of a call can be rejected \\
    \texttt{atom\_mc\_soft\_warn\_probability} & 0.48 & Upper edge of the soft-warning band \\
    \texttt{atom\_mc\_prompt} & \texttt{as\_sent} & Score the request with the levels it carries \\
    \texttt{atom\_mc\_remaining\_steps\_mode} & \texttt{call\_budget\_capped} & Budget of Eq.~\eqref{eq:conf:cap} \\
    \texttt{atom\_mc\_remaining\_steps\_cap} & 500 & Cap in Eq.~\eqref{eq:conf:cap} \\
    \texttt{atom\_mc\_calibration\_temperature} & 3.171 & $T$ in Eq.~\eqref{eq:conf:cal} \\
    \texttt{atom\_mc\_calibration\_bias} & $-1.7285$ & $\beta$ in Eq.~\eqref{eq:conf:cal} \\
    \texttt{atom\_mc\_hazard\_logit\_mean}, \texttt{\_std} & $-1.241$, 8.4904 & Standardization of the score logit in the hazard estimate \\
    \texttt{atom\_mc\_hazard\_drop\_mean}, \texttt{\_std} & 0.0969, 0.1583 & Standardization of the score drop in the hazard estimate \\
    \texttt{replan\_steps} & 24 & Executed prefix when $p_t\ge0.48$ \\
    \texttt{atom\_dynamic\_replan\_min\_steps} & 14 & Executed prefix under a warning \\
    \texttt{call\_budget\_max\_steps} & 144 & Base step budget of a call \\
    \texttt{atom\_adaptive\_budget\_multiplier} & 1.5 & One extension to 216 steps \\
    \texttt{atom\_adaptive\_budget\_use\_calibrated} & true & Extension tests $p_t$ against 0.48 \\
    \bottomrule
  \end{tabular}}
\end{table}

\paragraph{Other Judges.}
Each Judge in \cref{tab:conf:ablation20,tab:harness_ablation} runs with its own fitted constants.
As $(T,\beta)$ and admission and soft-warning thresholds, the MC Judge at 1{,}000 updates uses $(1.377,-0.4494)$, 0.22, and 0.40, the full-depth Judge with two-fold TD uses $(2.913,-0.2202)$, 0.24, and 0.38, and the earlier Judge uses $(5.30,0)$, 0.25, and 0.45.
The earlier Judge was trained with MC targets for 2{,}000 updates on 5{,}585 L2 attempts of a previous \atom checkpoint, and the full-depth Judge with two-fold TD uses a $1280\to256\to1$ readout.
The 1{,}380 unseen-layout decisions of \cref{tab:conf:judges} come from 95 L2 attempts (28 failures), and the 190 first inferences are the first decision of those attempts under both prompts.

\paragraph{Hazard estimate.}
After every executed chunk, the harness computes $\eta_t = \sigma(z^{\mathrm{h}}_t)$ from seven features of the active arm (\cref{tab:conf:hazardspec}),
\begin{equation}
  z^{\mathrm{h}}_t = -1.9835 + \sum_{i=1}^{7} w_i\,\frac{x_{i,t}-\mu_i}{\sigma_i},
  \label{eq:conf:hazard}
\end{equation}
and wakes the visual supervisor whenever $\eta_t \ge 0.22$.

\begin{table}[t]
  \centering
  \footnotesize
  \caption{\textbf{Features and logistic weights of the per-chunk hazard estimate (\cref{eq:conf:hazard}).}}
  \label{tab:conf:hazardspec}
  \setlength{\tabcolsep}{5pt}
  \renewcommand{\arraystretch}{1.08}
  \fitwidth{%
\begin{tabular}{lp{0.55\linewidth}rrr}
    \toprule
    Feature $x_i$ & Definition & $\mu_i$ & $\sigma_i$ & $w_i$ \\
    \midrule
    Score logit & $\operatorname{logit}(q_t)$ & \multicolumn{2}{c}{per Judge} & $-0.4163$ \\
    Score drop & $\max(0,\,q_{\mathrm{start}}-q_t)$ since the first inference of the call & \multicolumn{2}{c}{per Judge} & $-0.1242$ \\
    Path curvature & One minus net displacement over path length in the chunk & 0.3703 & 0.2569 & $0.1660$ \\
    Velocity reversal & Cosine below $-0.20$ between the velocities at the end of the previous chunk and the start of this one & 0.1613 & 0.3678 & $0.2682$ \\
    Stall & Net displacement below 3\,cm over at least 16 rows without gripper motion & 0.1035 & 0.3046 & $0.2717$ \\
    Gripper anomaly & Commanded closing that ends fully closed (slip or empty grasp) & 0.0605 & 0.2384 & $0.0772$ \\
    Tracking residual & Commanded minus measured end position, in metres & 0.0091 & 0.0052 & $0.2928$ \\
    \bottomrule
  \end{tabular}}
  \par\vspace{3pt}\noindent
  \parbox{\linewidth}{\footnotesize\textit{Note.} Standardization constants of the two score features belong to each Judge checkpoint (\cref{tab:conf:preset}).}
\end{table}

\FloatBarrier

\subsection{Extended Offline Diagnostics}
\label{app:confidence_offline_ext}

\Cref{tab:conf:test} tabulates the full subtask-level confusion counts and recall metrics underlying \cref{fig:conf:offline} (\cref{sec:confidence:eval}).

\begin{table}[!htbp]
  \centering
  \footnotesize
  \caption{\textbf{Offline subtask-level discrimination on the dedicated test set (2{,}899 L2 attempts).}}
  \label{tab:conf:test}
  \setlength{\tabcolsep}{5.8pt}
  \renewcommand{\arraystretch}{1.08}
  \fitwidth{%
\begin{tabular}{lrrrrrrrr}
    \toprule
            & \multicolumn{2}{c}{Successful} & \multicolumn{2}{c}{Failed} & & \multicolumn{2}{c}{Recall} & \\
    \cmidrule(lr){2-3}\cmidrule(lr){4-5}\cmidrule(lr){7-8}
    Judge & Released & Triggered & Triggered & Released & Accuracy & Success & Failure & AUROC \\
    \midrule
    MC, 1,000 & 1,815 & 244 & 814 & 26 & 90.69\% & 88.15\% & 96.90\% & 0.9801 \\
    MC, 3,000 & 1,675 & 384 & 825 & 15 & 86.24\% & 81.35\% & 98.21\% & 0.9784 \\
    MC, 6,000 & 1,703 & 356 & 818 & 22 & 86.96\% & 82.71\% & 97.38\% & 0.9732 \\
    Cross-fitted TD & 1,603 & 456 & 823 & 17 & 83.68\% & 77.85\% & 97.98\% & 0.9782 \\
    \midrule
    Full-depth, 380 & 925 & 1,134 & 797 & 43 & 59.40\% & 44.92\% & 94.88\% & 0.8392 \\
    \bottomrule
  \end{tabular}}
  \par\vspace{3pt}\noindent
  \parbox{\linewidth}{\footnotesize\textit{Note.} Scored by minimum raw score $m_s$ (\cref{eq:conf:min}) at $\tau=0.30$ across identical frozen \atom rollouts (2{,}059 successful, 840 failed). MC rows list optimizer steps, cross-fitted TD uses averaged weights (11{,}896 steps), and full-depth uses averaged weights after one epoch (380 steps).}
\end{table}

{\sloppy
\paragraph{Per-task behavior.}
At 1{,}000 updates, subtask-level accuracy is 100\% on 11 of the 33 task families with labeled attempts.
Errors concentrate in a few families and are mostly false triggers: \tname{imitate_sorting_sequence} (35.3\% on 17 attempts), \tname{stack_bowls} (67.7\%), \tname{stack_blocks} (74.3\%), and \tname{arrange_largest_number} (75.6\%, with 49 of 205 attempts falsely triggered).
Of the 26 failures that are released, 17 come from \tname{make_toast} (8), \tname{hang_mugs} (5), and \tname{pour_balls_into_vase} (4).
\par}

\paragraph{Cross-fitted temporal training.}
On its own validation split (124 attempts of Clean~v2), the cross-fitted student reaches a best subtask-level accuracy of 91.13\% (113 of 124) after the second student epoch and 88.71\% at the end of training.
On the dedicated test set, the final student ranks attempts as well as the MC Judge (AUROC 0.9782, against 0.9801 and 0.9784 for the MC Judge at 1{,}000 and 3{,}000 updates) and triggers on 823 of the 840 failures.
At $\tau=0.30$, however, it also triggers on 456 successful attempts (22.15\%), against 244 for the MC reference, which lowers accuracy to 83.68\% (82.60\% on the disjoint layouts).
The gap is not removed by moving the threshold (\cref{fig:conf:offline}b): at a matched false-trigger rate of 10\%, the MC reference triggers on 95.95\% of the failures and the cross-fitted student on 93.10\%, and the MC reference stays ahead for false-trigger rates between 5\% and 30\%.
Only below about 4\% is the cross-fitted student better (80.60\% against 74.52\% at a false-trigger rate of 2\%).
In its present form, temporal supervision therefore does not improve the subtask-level statistic over early-stopped MC training, and the MC Judge at 1{,}000 updates remains the offline reference.

\paragraph{Full-depth variant.}
On the same attempts, the full-depth variant is clearly weaker than the action-explicit Judge (\cref{tab:conf:test}, last row).
Its best checkpoint, the averaged weights after the first epoch, triggers on 797 of the 840 failures (94.88\%) but also on 1{,}134 of the 2{,}059 successful attempts, yielding 59.40\% accuracy and 0.8392 AUROC versus 90.69\% and 0.9801 for the MC reference.
A second epoch does not help: the averaged and online weights reach 53.98\% and 53.05\% (AUROC 0.8026 and 0.8029).
Because the two variants were trained on different data and update counts, this comparison does not isolate the architecture alone, but it establishes that the action-explicit Judge trained on closed-loop L2 attempts is the stronger detector on this test set.

\FloatBarrier
\subsection{Online Calibration, Distribution Shift, and Developmental Ablations}
\label{sec:confidence:shift}

\begin{figure}[t]
  \centering
  \includegraphics[width=\linewidth]{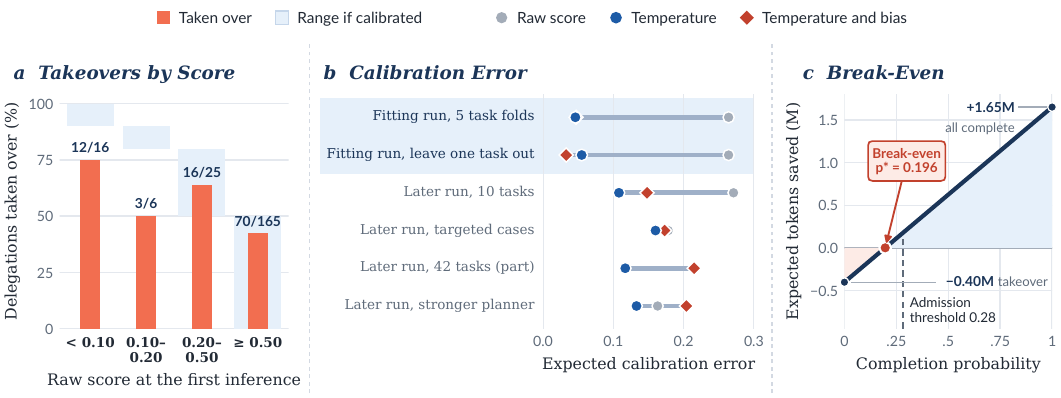}
  \caption{\textbf{First-inference calibration and token break-even (earlier \atom checkpoint and Judge).}
  (a)~Share of delegations ending in takeover by raw first-inference score across 212 delegations of the logged 210-episode run; shaded bands indicate calibrated expectations.
  (b)~ECE of raw scores, single-temperature scaling ($T=5.30$), and temperature-plus-bias scaling on held-out folds of the fitting run and four subsequent runs without refitting.
  (c)~Expected tokens saved per delegation versus completion probability from the paired estimate (1.65M saved on completion, 0.40M lost on takeover); break-even is 0.196 and the v5 preset rejects below 0.28.}
  \label{fig:conf:online}
\end{figure}

\paragraph{Rejection on the raw score.}
The calibrated interface of \cref{sec:confidence:online} emerged from earlier closed-loop experiments using a previous \atom checkpoint and its action-explicit Judge (0.909 per-decision validation AUROC; earlier Judge in \cref{tab:conf:judges}).
The initial design applied a fixed threshold directly to the raw first-inference score, rejecting delegations below $\tau$ at zero steps.
\Cref{tab:conf:gate} compares each gated run against an identical run that only logs the score: no threshold improves over logging.
A threshold of 0.10 rejects few calls and leaves the 210 episodes unchanged, while $\tau=0.50$ on the 39 affected cases lowers pass rate by 9.0 points and adds 0.41M tokens per episode; offline stitching finds no raw threshold in $[0.05, 0.50]$ that beats logging.
Three effects explain this failure.
First, inside the full system the raw first score barely predicts delegation outcomes: across 206 delegations with known outcomes its AUROC is 0.612, matching a task-prior baseline (0.613), and takeover rates remain high even for scores above 0.50 (12/16 below 0.10, 16/25 in $[0.20, 0.50]$, and 70/165 above 0.50; \cref{fig:conf:online}a), while the 8 of 31 task families absent from Judge training yield 0.550 AUROC and 0.343 ECE.
Second, a false rejection saves 15k--35k supervisor tokens while forcing the planner to spend 10--40 extra turns on the same step.
Third, 76 of 101 takeovers arise in the second or later segments after grasping, where a first-inference check cannot foresee them.

\begin{table}[t]
  \centering
  \footnotesize
  \caption{\textbf{Raw-score first-inference rejection versus score-only logging (earlier \atom checkpoint and Judge).}}
  \label{tab:conf:gate}
  \setlength{\tabcolsep}{5.2pt}
  \renewcommand{\arraystretch}{1.08}
  \fitwidth{%
\begin{tabular}{lrrrrrrrrr}
    \toprule
          & & & \multicolumn{3}{c}{Score logged} & \multicolumn{3}{c}{Rejection below $\tau$} & \\
    \cmidrule(lr){4-6}\cmidrule(lr){7-9}
    Episodes & $n$ & $\tau$ & Passed & Score & Tokens & Passed & Score & Tokens & Rejected \\
    \midrule
    10 tasks, 5 layouts & 50 & 0.10 & 26 & 0.654 & 6.12M & 20 & 0.589 & 6.53M & 6/71 \\
    10 targeted cases, 3 runs & 30 & 0.10 & 11 & 0.752 & 7.19M & 11 & 0.753 & 7.49M & 28/52 \\
    42 tasks, 5 layouts & 210 & 0.10 & 123.0 & 0.648 & 4.18M & 122.5 & 0.647 & 4.15M & 16/212 \\
    Affected cases of the above & 39 & 0.50 & 25.0 & 0.740 & 4.68M & 21.5 & 0.671 & 5.09M & 29/62 \\
    \bottomrule
  \end{tabular}}
  \par\vspace{3pt}\noindent
  \parbox{\linewidth}{\footnotesize\textit{Note.} Tokens are total LLM tokens per episode. Rejected counts delegations; for the 210-episode row, it reports delegations below $\tau$ in the logged run.}
\end{table}

\paragraph{Online calibration and cost-based break-even.}
\Cref{fig:conf:online} documents the calibration and cost analysis summarized in \cref{sec:confidence:online}.
Under task-grouped cross-validation on the 206 logged delegations, a single temperature $T=5.30$ lowers held-out ECE from 0.264 to 0.046 (Brier score 0.307 to 0.240) and transfers to four subsequent runs at 0.11--0.16 ECE (versus 0.16--0.27 raw).
Adding a bias ($T=4.00$, $\beta=-1.04$) matches single-temperature ECE on the fitting run (0.047 across five task folds, 0.033 leave-one-task-out versus 0.055 for single $T$) before degrading to 0.15--0.22 across all four later runs, including one with a stronger planner.
Unconstrained temperature fitting can also degenerate: replaying 307 earlier episodes through two full-depth Judges yields per-segment takeover AUROCs of 0.657 and 0.628 (versus 0.666 for the earlier Judge), and for the second Judge (49\% of segments below 0.10) unconstrained fitting produces $T=57.37$, collapsing scores toward 0.5 and disabling rejection.
In the paired cost estimate of \cref{fig:conf:online}c (removing batch drift via the 88 episodes where neither run calls \atom), episodes where all delegations complete save 1.65M tokens ($+24.6$ pass-rate points, 24 episodes) whereas episodes with a takeover cost 0.40M tokens ($-4.3$ points, 98 episodes), setting break-even at 0.196 in tokens (0.148 in pass rate).
Accordingly, the earlier Judge rejected below 0.25 and Synergy~v5 rejects below 0.28, returning only the rejected step and score to the planner rather than disabling \atom for the rest of the episode.

\paragraph{Signals during execution.}
Because most takeovers occur after the first inference, we evaluated label-free runtime signals.
First, the coefficient of variation of the flow-velocity norm across the ten Euler integration steps (\texttt{ode\_vel\_cv}) is free, whereas sampling eight chunks from distinct noise with a shared prefix costs 3.5\,s serially.
On a balanced set of 70 logged decisions (35 pre-takeover, 35 pre-completion; 25 each with raw score above 0.50), where the Judge alone is at chance (AUROC 0.490 overall, 0.478 on first inferences), velocity variation reaches 0.564 (0.576 on first inferences) and reaches 0.620 when combined with active-arm kinematics versus 0.628 with eight-sample spread, so the system keeps the free signal.
Second, the per-chunk hazard logistic regression (\cref{eq:conf:hazard}, \cref{tab:conf:hazardspec}), fitted on 2{,}158 executed chunks from 422 logged delegations, complements the score (\cref{tab:conf:hazard}): the score alone catches 0 of 53 high-score takeovers ($\ge 0.50$ throughout), kinematics alone catch 18 at a 20\% per-chunk false-alarm rate, and the deployed 7-feature active-arm model achieves 0.704 AUROC on four later runs (versus 0.684 for score alone), with tracking residual carrying the largest weight.
The same chunks motivate two-gear execution (\cref{tab:conf:shift}): for free-space chunks with raw score below 0.50, tracking error over rows 16--23 is 39\% higher than over rows 0--15 (9.21 versus 6.62\,mm), and every non-aborting inverse-kinematics failure occurs below 0.27.
Skipping blocking supervisor checks while hazard remains low removes 54.4\% of checks in a 744-check replay and 23.8\% in an 840-episode run.
Bundling calibration, break-even rejection, velocity variation, hazard gating, and two-gear execution in Synergy~v3 passed 129 of 210 episodes versus 121 with logging alone, using 43.8\% fewer total tokens (bundle comparison).

\begin{table}[t]
  \centering
  \footnotesize
  \caption{\textbf{Per-chunk takeover detection AUROC on fitting and held-out runs (earlier Judge).}}
  \label{tab:conf:hazard}
  \setlength{\tabcolsep}{6.0pt}
  \renewcommand{\arraystretch}{1.08}
  \fitwidth{%
\begin{tabular}{lrrrrr}
    \toprule
             & \multicolumn{2}{c}{Cross-validated} & \multicolumn{2}{c}{Later runs} & \\
    \cmidrule(lr){2-3}\cmidrule(lr){4-5}
    Detector & All & High score & All & High score & Caught \\
    \midrule
    Judge score only & 0.619 & 0.592 & 0.684 & 0.533 & 0/53 \\
    Kinematics only, both arms (6 features) & 0.623 & 0.665 & 0.670 & 0.616 & 18/53 \\
    Kinematics only, active arm (5 features) & 0.597 & 0.614 & 0.659 & 0.606 & 15/53 \\
    Score and kinematics, both arms (8 features) & 0.663 & 0.686 & 0.712 & 0.619 & 10/53 \\
    Score and kinematics, active arm (7 features, deployed) & 0.640 & 0.643 & 0.704 & 0.616 & 10/53 \\
    \bottomrule
  \end{tabular}}
  \par\vspace{3pt}\noindent
  \parbox{\linewidth}{\footnotesize\textit{Note.} ``High score'' restricts to chunks with raw score $\ge 0.50$. Cross-validated columns use five task folds on the fitting run (744 chunks); later columns pool four unseen runs (750 chunks, 485 high score). Caught reports how many of 53 high-score takeovers are flagged at 20\% per-chunk false-alarm rate.}
\end{table}

\FloatBarrier
\paragraph{Deployed Judge and distribution shift.}
Synergy~v5 deploys the action-explicit MC Judge at 3{,}000 updates from a parallel closed-loop batch trained with the recipe of \cref{app:confidence_impl}, paired with the same \atom checkpoint.
Deployment differs from training collection across every conditioning input (\cref{tab:conf:shift}): \atom enters mid-episode after harness motions, receives L1 and L3 context alongside L2, and executes a longer chunk prefix.

\begin{table}[t]
  \centering
  \footnotesize
  \caption{\textbf{Conditioning shift between closed-loop collection and Synergy~v5 deployment.}}
  \label{tab:conf:shift}
  \setlength{\tabcolsep}{8pt}
  \renewcommand{\arraystretch}{1.08}
  \fitwidth{%
\begin{tabular}{lll}
    \toprule
    & Collection and training & Synergy~v5 deployment \\
    \midrule
    Controller & \atom alone from the L2 start & \atom invoked mid-episode by \method \\
    Prompt & Current L2 only & As sent: L2 with current L1 and L3 \\
    Executed prefix & 16 rows & 24 rows (14 under a warning) \\
    Budget input & Eq.~\eqref{eq:conf:budget} & Eq.~\eqref{eq:conf:cap} \\
    Score used & Raw $q_t$ & Calibrated $p_t$, $T=3.171$, $\beta=-1.7285$ \\
    \bottomrule
  \end{tabular}}
\end{table}

\paragraph{Judge selection under the deployed prompt.}
Before deployment, candidate Judges were scored in the same forward pass on 1{,}755 validation decisions (1{,}380 from unseen layouts) and across 95 unseen entry states evaluated under both \texttt{l2\_only} and \texttt{as\_sent} prompts (190 first-inference evaluations; \cref{tab:conf:judges}).
These per-decision and first-inference metrics complement the subtask-level minimum $m_s$ of \cref{sec:confidence:offline}.
Action-explicit MC Judges maintain $\approx 0.90$ AUROC on unseen layouts, and the 3{,}000-update checkpoint retains 0.8817 first-inference AUROC under \texttt{as\_sent}, rejecting 19 of 28 bad entries at 10\% rejected good entries.
Weight averaging (EMA) improves unseen-layout calibration (0.039 versus 0.084 ECE) but degrades under prompt shift (logit correlation drops to 0.71, first-inference AUROC to 0.7665).
All four full-depth checkpoints remain at 0.60--0.62 unseen-layout AUROC and below 0.58 on first inferences (catching 2--5 of 28 bad entries).
An earlier action-explicit Judge trained for a previous \atom checkpoint drops to 0.50 first-inference AUROC under \texttt{l2\_only} on the current \atom (versus 0.85 on its own checkpoint), confirming that Judges do not transfer across action-model checkpoints.
In the first readout layer of the earlier Judge, mean column norm is 0.488 for the 832 chunk inputs versus 0.474 for the 1{,}280 token-feature inputs, confirming balanced reliance on the explicit action chunk.

\begin{table}[t]
  \centering
  \footnotesize
  \caption{\textbf{Candidate Judge comparison under unseen layouts and the deployed \texttt{as\_sent} prompt.}}
  \label{tab:conf:judges}
  \setlength{\tabcolsep}{5.5pt}
  \renewcommand{\arraystretch}{1.08}
  \fitwidth{%
\begin{tabular}{lrrrrrr}
    \toprule
          & Unseen-layout & \multicolumn{2}{c}{First inference, \texttt{as\_sent}} & Bad entries & \multicolumn{2}{c}{20 episodes} \\
    \cmidrule(lr){3-4}\cmidrule(lr){6-7}
    Judge & AUROC & AUROC & Logit shift & rejected & Passed & Score \\
    \midrule
    Action-explicit MC, 3,000 & 0.9024 & 0.8817 & $+1.7285$ & 19/28 & 12 & 0.7350 \\
    Action-explicit MC, 1,000 & 0.9005 & 0.8545 & $+0.4494$ & 18/28 & 7 & 0.5050 \\
    Action-explicit MC, EMA, 1,000 & 0.9053 & 0.7665 & $+0.6563$ & 13/28 & -- & -- \\
    Earlier action-explicit Judge & 0.7022 & 0.5922 & $+0.5207$ & 5/28 & 11 & 0.6650 \\
    Full-depth, MC (380) & 0.6246 & 0.5586 & $+0.1394$ & 4/28 & -- & -- \\
    Full-depth, MC (760) & 0.6003 & 0.5720 & $-0.1956$ & 5/28 & -- & -- \\
    Full-depth, two-fold TD & 0.6128 & 0.5688 & $+0.2202$ & 2/28 & 8 & 0.5600 \\
    Full-depth, two-fold TD, EMA (200) & 0.6176 & 0.5181 & $-0.1190$ & 2/28 & -- & -- \\
    \bottomrule
  \end{tabular}}
  \par\vspace{3pt}\noindent
  \parbox{\linewidth}{\footnotesize\textit{Note.} Unseen-layout AUROC uses \texttt{l2\_only}; bad-entry rejection is evaluated at 10\% rejected good entries; 20-episode columns report closed-loop passes and mean score (dashes mark untested entries).}
\end{table}

\begin{figure}[!htbp]
  \centering
  \includegraphics[width=\linewidth]{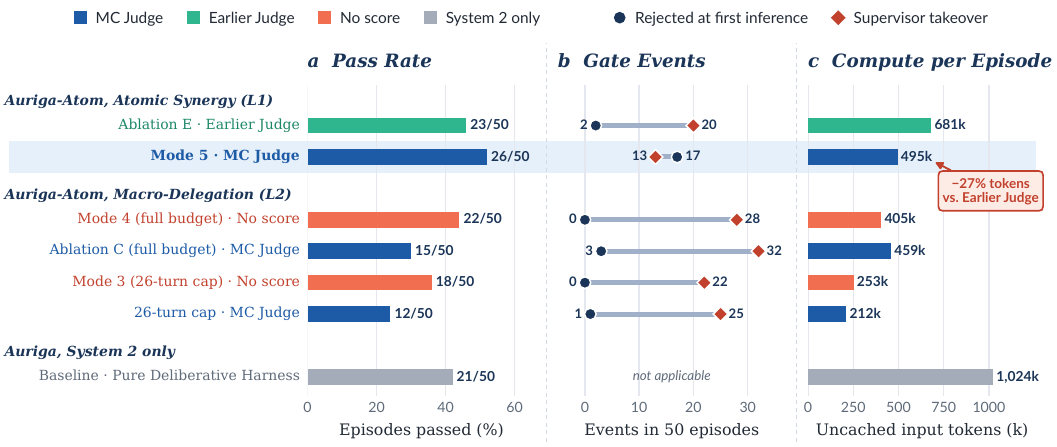}
  \caption{\textbf{Developmental system-level confidence comparisons across 50 aligned RoboDojo episodes.}
  Drawn from \cref{tab:harness_ablation} (\cref{app:subset}) alongside the earlier developmental baseline, showing (a)~episode pass rate, (b)~zero-step rejections versus supervisor takeovers, and (c)~uncached LLM input tokens per episode.
  In atomic synergy mode, the calibrated 3{,}000-update MC Judge shifts interception from mid-rollout takeovers to zero-step rejections while lowering uncached token cost; macro rows do not isolate the score due to rare gate firing and concurrent memory/horizon changes.}
  \label{fig:conf:hybrid}
\end{figure}

\FloatBarrier
\paragraph{Developmental 20-episode ablations and preset progression.}
\Cref{tab:conf:ablation20} provides the 20-episode aligned RoboDojo ablation matrix (ten tasks $\times$ two layouts), and \cref{fig:conf:hybrid} visualizes the 50-episode developmental confidence progression alongside \cref{tab:harness_ablation} (\cref{app:subset}).

Two developmental transitions supplement the main comparison in \cref{sec:confidence:eval}.
First, moving from Synergy~v3 to v4.1 added calibrated score gating to the single budget extension and to zero-step active-arm swaps: across 50 episodes, passes rose from 21 to 23, takeovers dropped from 55 to 20, and uncached tokens fell from 773.5k to 681.1k (with one versus two rejections).
Second, v5 execution changes alone do not explain the v5 gain: keeping the earlier Judge while enabling v5 execution shifts 20-episode passes only from 10 to 11.
In the soft-warning sweep, an edge of 0.48 routes 67 of 100 executed chunks to the 14-row short horizon versus 55 of 113 chunks at edge 0.35 (where cloth folding drops from 1.00 to 0.20).
Stopping dynamics also contribute: across 48 cases with the earlier Judge, adding linear deceleration over unexecuted rows together with gated grasp alignment raised passed episodes from 21 to 26 and mean score from 0.557 to 0.648.

\begin{table}[t]
  \centering
  \footnotesize
  \caption{\textbf{Developmental confidence ablations on 20 aligned RoboDojo episodes.}}
  \label{tab:conf:ablation20}
  \setlength{\tabcolsep}{6.2pt}
  \renewcommand{\arraystretch}{1.08}
  \fitwidth{%
\begin{tabular}{llrrrrr}
    \toprule
    Delegation & Confidence & Passed & Score & Uncached & Rejected & Takeovers \\
    \midrule
    \multicolumn{7}{l}{\emph{How the score is added (Synergy)}} \\
    Synergy v4.1 & Earlier Judge & 10/20 & 0.660 & 648.4k & 0 & 8 \\
    Synergy, v5 execution & Earlier Judge & 11/20 & 0.665 & 656.5k & 1 & 9 \\
    Synergy v5 & MC 3,000, edge 0.48 & 12/20 & 0.735 & 572.0k & 6 & 5 \\
    Synergy v5 & MC 3,000, edge 0.35 & 10/20 & 0.630 & 520.4k & 5 & 6 \\
    Synergy v5 & Full-depth, two-fold TD & 8/20 & 0.560 & 556.6k & 1 & 9 \\
    Synergy, 26 turns & Earlier Judge & 3/20 & 0.300 & 277.3k & 0 & 18 \\
    Synergy, 26 turns & MC 3,000, edge 0.35 & 3/20 & 0.290 & 251.1k & 9 & 3 \\
    \midrule
    \multicolumn{7}{l}{\emph{With and without the score (Macro)}} \\
    Macro, unlimited turns & None & 9/20 & 0.688 & 395.1k & 0 & 9 \\
    Macro, unlimited turns & MC 3,000, edge 0.35 & 9/20 & 0.640 & 466.3k & 1 & 9 \\
    Macro, 26 turns & None & 5/20 & 0.490 & 257.6k & 0 & 10 \\
    Macro, 26 turns & MC 3,000, edge 0.35 & 5/20 & 0.458 & 212.8k & 1 & 14 \\
    \midrule
    No delegation (pure harness) & -- & 6/20 & 0.503 & 929.1k & -- & -- \\
    \bottomrule
  \end{tabular}}
  \par\vspace{3pt}\noindent
  \parbox{\linewidth}{\footnotesize\textit{Note.} ``Synergy'' delegates single motions (L1) and ``Macro'' whole subtasks (L3/L2). Each Judge uses its own fitted calibration and thresholds, with the soft-warning edge noted where varied.}
\end{table}

\paragraph{Extended macro-mode notes and 210-episode baselines.}
Under macro delegation with a 26-turn cap on 50 episodes, the scored configuration passes 12 episodes versus 18 without the Judge (0.440 score at 212.2k uncached tokens), paralleling the unlimited-turn gap (15 versus 22, Variant~C versus R4 in \cref{tab:harness_ablation}).
Two confounders prevent attributing this gap to the Judge: the admission gate fires only one to three times per macro run, and the scored macro runs concurrently alter execution settings (retaining two rather than ten long-term memory frames, using a 0.35 soft-warning edge with a 12-row horizon on 20 episodes, and enabling autonomous continuation after the 26-turn cap on 50 episodes).
For Synergy mode, where the gate acts most frequently, no no-score control exists yet for the v5 preset with gate and soft-warning disabled.
On the full 210-episode suite, only earlier presets have been evaluated: Synergy~v3 and v4.1 score 0.681 and 0.655 against 0.675 for the pure harness, with v4.1 using about 13\% fewer total tokens.

\FloatBarrier
\providecommand{\tname}[1]{\texttt{\small\detokenize{#1}}}   
\providecommand{\best}[1]{\textbf{#1}}
\section{Extended System Results}
\label{app:subset}

\subsection{Composition of the Evaluation Suites and Operating Presets}
\label{app:suites}

\Cref{tab:subset-tasks} lists the 16 contact-rich tasks of the active RoboDojo suite (\cref{sec:harness-eval,sec:exp-main,sec:exp-pareto}) by capability dimension (preset configurations appear in \cref{tab:mode_specs}, \cref{sec:exp-pareto}).

\begin{table}[!htbp]
\centering
\footnotesize
\caption{\textbf{The 16 tasks of the active RoboDojo manipulation suite by capability dimension.}}
\label{tab:subset-tasks}
\setlength{\tabcolsep}{4.5pt}
\renewcommand{\arraystretch}{1.06}
\fitwidth{%
\begin{tabular}{@{}lc>{\raggedright\arraybackslash}p{12.6cm}@{}}
\toprule
Dimension & Tasks & Task identifiers \\
\midrule
Generalization & 7 & \tname{stack_bowls}, \tname{sweep_blocks}, \tname{pour_liquid_into_cup}, \tname{make_toast}, \tname{arrange_largest_number}, \tname{sort_nesting_dolls_by_size}, \tname{store_laptop_and_headphones} \\
Precision & 3 & \tname{fasten_screws}, \tname{insert_tubes}, \tname{deposit_coin} \\
Long-Horizon & 4 & \tname{put_bottles_into_dustbin}, \tname{fill_pen_holder}, \tname{classify_objects}, \tname{fill_egg_holder} \\
Open & 2 & \tname{store_tools_in_toolbox}, \tname{pour_by_language} \\
\bottomrule
\end{tabular}}
\end{table}

{\sloppy
The 10-task controlled preset sweep of \cref{sec:exp-ablation} uses the five standard layouts \texttt{l0}--\texttt{l4} of each task.
It comprises four tasks of the 16-task subset (\tname{fasten_screws}, \tname{fill_pen_holder}, \tname{make_toast}, and \tname{sweep_blocks}) and six further tasks (\tname{build_tower}, \tname{play_stacking_toy}, \tname{hang_mugs}, \tname{fold_clothes}, \tname{organize_table}, and \tname{pack_objects_into_box}).
Layouts \texttt{l0}--\texttt{l1} form the validation slice used for Judge checkpoint and threshold selection (\cref{sec:confidence}), and layouts \texttt{l2}--\texttt{l4} are held out.
\par}

\subsection{Per-Task 16-Task Breakdown}
\label{app:pertask}

\Cref{tab:pareto_pertask} disaggregates completed 800-episode \method + \atom (\texttt{v6.3}) performance against paired \method (System~2 only) across every task of the 16-task suite, alongside Clean-API $16{\times}5$ ($N=80$) pass counts for operating presets M1, M2, and M4 (\cref{sec:exp-pareto}).

\begin{table}[!htbp]
  \centering
  \footnotesize
  \caption{\textbf{Per-task breakdown across all 16 active RoboDojo manipulation tasks ($N = 800$ large-scale and $N = 80$ preset sweep).}}
  \label{tab:pareto_pertask}
  \setlength{\tabcolsep}{3.5pt}
  \renewcommand{\arraystretch}{1.08}
  \fitwidth{%
\begin{tabular}{@{}llrrrrrrrrr@{}}
    \toprule
    & & \multicolumn{5}{c}{Large-Scale Aligned ($n{=}50$/task, $N{=}800$)} & \multicolumn{3}{c}{Clean-API Presets ($n{=}5$)} \\
    \cmidrule(lr){3-7}\cmidrule(l){8-10}
    Task & Dim. & \texttt{v6.3} SR & S2 SR & $\Delta$ (pp) & S1 Duty & Unc.\ (\texttt{v6.3}/S2) & M1 & M2 & M4 \\
    \midrule
    \tname{stack_bowls} & Gen. & 84\% & 90\% & $-$6 & 50.2\% & 214k / 311k & 1/5 & 2/5 & 5/5 \\
    \tname{sweep_blocks} & Gen. & \best{84\%} & 82\% & $+$2 & 23.0\% & 324k / 411k & 0/5 & 1/5 & 4/5 \\
    \tname{pour_liquid_into_cup} & Gen. & \best{34\%} & 30\% & $+$4 & 0.0\% & 295k / 361k & 2/5 & 3/5 & 2/5 \\
    \tname{make_toast} & Gen. & \best{30\%} & 22\% & $+$8 & 19.6\% & 850k / 924k & 3/5 & 4/5 & 0/5 \\
    \tname{arrange_largest_number} & Gen. & \best{86\%} & 84\% & $+$2 & 0.0\% & 208k / 230k & 0/5 & 5/5 & 4/5 \\
    \tname{sort_nesting_dolls_by_size} & Gen. & \best{90\%} & 86\% & $+$4 & 0.0\% & 292k / 291k & 1/5 & 3/5 & 3/5 \\
    \tname{store_laptop_and_headphones} & Gen. & 0\% & 0\% & 0 & 1.1\% & 604k / 654k & 0/5 & 3/5 & 0/5 \\
    \tname{fasten_screws} & Prec. & 80\% & 86\% & $-$6 & 0.1\% & 371k / 523k & 0/5 & 2/5 & 4/5 \\
    \tname{insert_tubes} & Prec. & \best{60\%} & 54\% & $+$6 & 1.1\% & 353k / 387k & 1/5 & 0/5 & 3/5 \\
    \tname{deposit_coin} & Prec. & \best{62\%} & 48\% & $+$14 & 0.7\% & 322k / 407k & 0/5 & 0/5 & 1/5 \\
    \tname{put_bottles_into_dustbin} & Long. & 88\% & 90\% & $-$2 & 64.0\% & 141k / 247k & 5/5 & 5/5 & 5/5 \\
    \tname{fill_pen_holder} & Long. & 0\% & 0\% & 0 & 0.0\% & 526k / 679k & 0/5 & 0/5 & 0/5 \\
    \tname{classify_objects} & Long. & \best{100\%} & 98\% & $+$2 & 51.9\% & 169k / 226k & 2/5 & 5/5 & 4/5 \\
    \tname{fill_egg_holder} & Long. & 0\% & 2\% & $-$2 & 0.2\% & 395k / 436k & 0/5 & 0/5 & 0/5 \\
    \tname{store_tools_in_toolbox} & Open & 0\% & 0\% & 0 & 0.2\% & 461k / 552k & 0/5 & 0/5 & 0/5 \\
    \tname{pour_by_language} & Open & \best{38\%} & 20\% & $+$18 & 0.0\% & 245k / 304k & 0/5 & 0/5 & 3/5 \\
    \midrule
    \textbf{Aggregate (16 active tasks)} & All & \best{52.2\%} & 49.5\% & $+$2.8 & 12.8\% & \best{360k} / 434k & 15/80 & 33/80 & 38/80 \\
    \bottomrule
  \end{tabular}}
  \par\vspace{3pt}\noindent
  \parbox{\linewidth}{\footnotesize\textit{Note.} Left block compares completed 800-episode \method + \atom (\texttt{v6.3}) against paired \method (System~2 only) across all 16 active tasks (50 layouts/task; bold highlights tasks where \texttt{v6.3} exceeds System~2 only; per-task Unc.\ reports uncached input plus output billed tokens, averaging 360k vs.\ 434k, $-17\%$). Right block lists Clean-API $16{\times}5$ ($N{=}80$) pass counts for zero-LLM M1 (\texttt{P5}), 14-turn macro M2 (\texttt{P3}), and 34-turn synergy M4 (\texttt{P1.5}); on the same 80 episodes, M5 (\texttt{v6.3}) reaches 42/80 (52.5\% at 360.2k).}
\end{table}

\FloatBarrier
\subsection{Complete 16-Task Operating Table, Controlled Comparisons, and Planner Probe}
\label{app:pareto_full}

\Cref{tab:pareto_all} collects all 20 evaluated configurations across the 16 active RoboDojo tasks (including Clean-API controls, earlier \texttt{v5}, all four external action models, and all five prior single-loop harnesses underlying \cref{fig:pareto_frontier,tab:pareto_main}), \cref{tab:harness_ablation} details the 10-task controlled preset comparisons (A--E; \cref{fig:ablations_scaling}a), and \cref{tab:planner_scaling} reports full telemetry for the 45-episode planner substitution probe (\cref{fig:ablations_scaling}b).

\begin{table}[!htbp]
  \centering
  \footnotesize
  \caption{\textbf{Exhaustive 16-task operating frontier, external action models, and prior single-loop harnesses.}}
  \label{tab:pareto_all}
  \setlength{\tabcolsep}{5.0pt}
  \renewcommand{\arraystretch}{1.08}
  \fitwidth{%
\begin{tabular}{@{}llrrrrrr@{}}
    \toprule
    Configuration & Suite ($N$) & SR (\%) & Passes & Uncached (k) & $\Delta$ Unc. & Total (M) & Reqs \\
    \midrule
    \multicolumn{8}{@{}l}{\textit{\method + \atom Operating Presets (Frozen \atom)}} \\
    M1$^{\dagger}$ (\texttt{P5}): Autonomous L3 (0-LLM) & $16{\times}50$ (800) & 22.50 & 180/800 & 0.0 & $-100.0\%$ & 0.00 & 0.0 \\
    M2$^{\dagger}$ (\texttt{P3}): 14-turn Macro + L3 fb & $16{\times}5$ (80) & 41.25 & 33/80 & 120.3 & $-71.2\%$ & 0.45 & 11.5 \\
    M3 (\texttt{P2}): 26-turn Macro (large-scale) & $16{\times}50$ (800) & 36.25 & 290/800 & 208.0 & $-50.2\%$ & 0.85 & 19.7 \\
    M3 (\texttt{P2}): 26-turn Macro (full mem.) & $16{\times}5$ (80) & 40.00 & 32/80 & 190.0 & $-54.5\%$ & 0.86 & 18.8 \\
    M4$^{\dagger}$ (\texttt{P1.5}): 34-turn \texttt{v6.3} + L3 fb & $16{\times}5$ (80) & 47.50 & 38/80 & 250.9 & $-39.9\%$ & 1.44 & 26.3 \\
    Full Macro (L2, $K{=}10$) & $16{\times}5$ (80) & 46.25 & 37/80 & 316.7 & $-24.2\%$ & 1.79 & 33.1 \\
    \rowcolor{RowOurs}
    \textbf{M5$^{\dagger}$ (\texttt{v6.3}): Atomic Synergy (large-scale)} & $16{\times}50$ (800) & \best{52.25} & \best{418/800} & 353.1 & $-15.5\%$ & 2.37 & 39.5 \\
    M5 (\texttt{v6.3}): Atomic Synergy (Clean-API) & $16{\times}5$ (80) & 52.50 & 42/80 & 360.2 & $-13.8\%$ & 2.56 & 39.6 \\
    Earlier \texttt{v5} Synergy (MC-3k) & $16{\times}50$ (800) & 50.12 & 401/800 & 383.0 & $-8.3\%$ & 2.52 & 41.0 \\
    \midrule
    \multicolumn{8}{@{}l}{\textit{System~2 Only \& Four External Action Models under Unified \method Harness (\cref{tab:exp-main})}} \\
    \method (System~2 only, \texttt{gpt-6.2-sol}) & $16{\times}50$ (800) & 49.50 & 396/800 & 417.8 & 0.0\% & 2.76 & 45.6 \\
    \method (System~2 only, Clean-API) & $16{\times}5$ (80) & 47.50 & 38/80 & 451.6 & $+8.1\%$ & 3.07 & 49.7 \\
    \method + WALL-OSS-1.0-lite & $16{\times}50$ (800) & 48.88 & 391/800 & 372.4 & $-10.9\%$ & 2.50 & 41.5 \\
    \method + WorldScape & $16{\times}50$ (800) & 49.00 & 392/800 & 393.5 & $-5.8\%$ & 2.57 & 43.5 \\
    \method + Era0 & $16{\times}50$ (800) & 49.12 & 393/800 & 398.2 & $-4.7\%$ & 2.58 & 43.2 \\
    \method + GigaBrain & $16{\times}50$ (800) & 47.25 & 378/800 & 407.2 & $-2.5\%$ & 2.65 & 44.1 \\
    \midrule
    \multicolumn{8}{@{}l}{\textit{Prior Single-Loop Harnesses on Exact Same 16 Tasks~\cite{auriga2026report}}} \\
    \method~v1 (\texttt{GPT-6-Astra}, high) & $16{\times}150$ & 41.33 & -- & 925.1 & $+121.4\%$ & 6.26 & 51.8 \\
    PyRUA-Lean (\texttt{GPT-6-Astra}, high) & $16{\times}150$ & 38.25 & -- & 750.0$^{\ast}$ & -- & 0.75 & 25.7 \\
    HexaShell-Preview (\texttt{GPT-6-Astra}) & $16{\times}150$ & 22.62 & -- & -- & -- & -- & -- \\
    EmbodiedEvo (\texttt{GPT-6-Astra}, xhigh) & $16{\times}150$ & 18.62 & -- & 90.0$^{\ast}$ & -- & 3.94 & -- \\
    RoboProbe (\texttt{GPT-6-Astra}, med.) & $16{\times}150$ & 14.50 & -- & -- & -- & -- & 36.6 \\
    \bottomrule
  \end{tabular}}
  \par\vspace{3pt}\noindent
  \parbox{\linewidth}{\footnotesize\textit{Note.} All rows align to the exact 16 active RoboDojo tasks (\cref{tab:subset-tasks}). $^{\dagger}$Non-dominated presets forming the observed upper Pareto envelope; the shaded row highlights our flagship full-budget preset (M5). Uncached counts include auxiliary supervisor tokens; $\Delta$ Unc.\ is relative to 800-episode System~2 only (417.8k). $^{\ast}$PyRUA-Lean reports total input tokens; EmbodiedEvo's 90k excludes pre-evaluation trials~\cite{auriga2026report}.}
\end{table}

\begin{table}[!htbp]
  \centering
  \footnotesize
  \caption{\textbf{Gate-disabled planner substitution probe on 45 matched RoboDojo episodes with frozen \atom.}}
  \label{tab:planner_scaling}
  \label{tab:llm_scaling}
  \setlength{\tabcolsep}{7.5pt}
  \renewcommand{\arraystretch}{1.10}
  \fitwidth{%
\begin{tabular}{@{}lrrrrr@{}}
    \toprule
    Configuration & Pass ($N{=}45$) & Mean Score & Total Tok.\ (M) & Low-Conf.\ Calls & Risk AUROC \\
    \midrule
    \texttt{gpt-6.2-sol} + \atom & 24/45 (53.3\%) & 0.634 & 4.41 & 19.0\% & 0.658 \\
    \texttt{gpt-6.3-astra} (System~2 only) & 36/45 (80.0\%) & 0.842 & \best{2.22} & -- & -- \\
    \rowcolor{RowOurs}
    \textbf{\texttt{gpt-6.3-astra} + \atom} & \best{40/45 (88.9\%)} & \best{0.907} & 2.44 & \best{12.7\%} & \best{0.775} \\
    \bottomrule
  \end{tabular}}
  \par\vspace{3pt}\noindent
  \parbox{\linewidth}{\footnotesize\textit{Note.} Evaluated on 45 matched episodes with frozen \atom weights and logging-only confidence (no active admission rejections or hand-back braking). Low-Conf.\ Calls gives the share of delegations with initial raw confidence $q_0 < 0.5$ (11/58 vs.\ 7/55), and Risk AUROC measures first-score takeover discrimination.}
\end{table}

\begin{table}[!htbp]
  \centering
  \footnotesize
  \caption{\textbf{Controlled preset comparisons (A--E) against matched reference points on the 10-task sweep ($N = 50$).}}
  \label{tab:harness_ablation}
  \label{tab:conf:ablation50}
  \setlength{\tabcolsep}{4.0pt}
  \renewcommand{\arraystretch}{1.10}
  \fitwidth{%
\begin{tabular}{@{}lrrrrrrrr@{}}
    \toprule
    Configuration & Pass ($N{=}50$) & Score & Total (M) & Uncached (k) & KV Hit & Duty & Req/Rej/TO & Wall (s) \\
    \midrule
    \multicolumn{9}{@{}l}{\textit{Historical Reference Presets (10-Task Sweep, Frozen \atom; distinct from 16-Task M1--M5)}} \\
    R1: Autonomous (L3) & 11/50 (22.0\%) & 0.400 & 0.000 & 0.0 & -- & 100.0\% & 55/0/0 & 451.5 \\
    R2: Fallback (L2$\to$L3, 14t) & 17/50 (34.0\%) & 0.496 & 0.415 & 102.8 & 75.1\% & 91.1\% & 86/1/26 & 642.7 \\
    R3: Capped macro (L2, 26t) & 18/50 (36.0\%) & 0.550 & 0.823 & 252.6 & 69.1\% & 60.0\% & 52/0/22 & 658.4 \\
    R4: Full macro (L2, $K{=}10$) & 22/50 (44.0\%) & 0.635 & 2.424 & 404.7 & 83.2\% & 55.6\% & 52/0/28 & 1,118.5 \\
    \rowcolor{RowOurs}
    \textbf{R5: \texttt{v5} Atomic synergy (L1, MC-3k)} & \best{26/50 (52.0\%)} & 0.645 & 3.456 & 494.9 & 85.6\% & 13.1\% & 54/17/13 & 1,487.8 \\
    \midrule
    \multicolumn{9}{@{}l}{\textit{Multi-Factor Preset Variants (vs.\ Matched Reference)}} \\
    A: 10t hard stop (vs.\ R2) & 9/50 (18.0\%) & 0.353 & 0.289 & 124.2 & 56.8\% & 64.9\% & 68/0/42 & 507.0 \\
    B: 26t L1 pkg (vs.\ R3) & 10/50 (20.0\%) & 0.377 & 1.080 & 259.8 & 75.8\% & 29.7\% & 67/0/41 & 686.0 \\
    C: $K{=}2$ gated L2 (vs.\ R4) & 15/50 (30.0\%) & 0.536 & 2.889 & 458.8 & 84.0\% & 51.4\% & 49/3/32 & 1,285.8 \\
    D: Med.\ effort, $-$brief (vs.\ R5) & 14/50 (28.0\%) & 0.480 & 2.792 & 448.1 & 83.9\% & 14.4\% & 59/17/21 & 1,194.9 \\
    E: Earlier \texttt{v4.1} preset (vs.\ R5) & 23/50 (46.0\%) & 0.649 & 3.508 & 681.1 & 80.5\% & 21.4\% & 54/2/20 & 1,147.3 \\
    \bottomrule
  \end{tabular}}
  \par\vspace{3pt}\noindent
  \parbox{\linewidth}{\footnotesize\textit{Note.} Aligned episodes across 10 multi-stage bimanual RoboDojo tasks (5 official layouts each, \texttt{gpt-6.2-sol} planner). Duty gives System~1's share of executed physical steps; Req/Rej/TO counts total delegation calls, zero-step admission rejections, and supervisor takeovers across the 50 episodes. Out-of-slice validation on held-out layouts \texttt{l2}--\texttt{l4} ($N=30$) confirms that \texttt{v6.3} retains its compute and latency advantage beyond the \texttt{l0}--\texttt{l1} Judge calibration slice, reaching 15/30 (50.0\%) vs.\ 13/30 (43.3\%) for Clean-API System~2 only at 16.2\% lower uncached tokens (444.1k vs.\ 530.0k) and 21.1\% shorter runtime (1,322\,s vs.\ 1,676\,s).}
\end{table}

\end{document}